\pdfoutput=1
\documentclass{article}
\usepackage{iclr2027_conference,times}

\usepackage{amsmath,amsfonts,bm}

\def\eqref#1{equation~\ref{#1}}
\def\1{\bm{1}}

\DeclareMathAlphabet{\mathsfit}{\encodingdefault}{\sfdefault}{m}{sl}
\SetMathAlphabet{\mathsfit}{bold}{\encodingdefault}{\sfdefault}{bx}{n}

\DeclareMathOperator*{\argmax}{arg\,max}

\usepackage{hyperref}
\usepackage{url}
\usepackage{mathtools}
\usepackage{amssymb}
\usepackage{amsthm}
\usepackage{bbm}
\usepackage{booktabs}
\usepackage{longtable}
\usepackage{multirow}
\usepackage{fontawesome5}

\usepackage{tcolorbox}
\tcbuselibrary{skins,breakable}

\definecolor{boxnotation}{HTML}{55606E}
\definecolor{boxdefinition}{HTML}{1F6FA8}
\definecolor{boxlemma}{HTML}{6A51A3}
\definecolor{boxtheorem}{HTML}{2E7D4F}
\definecolor{boxexample}{HTML}{B5651D}
\definecolor{boxremark}{HTML}{1B7F7A}
\definecolor{boxconstruction}{HTML}{A8385D}
\tcbset{
  thmbox/.style={
    enhanced,
    colback=#1!6!white, colframe=#1,
    boxrule=0pt, leftrule=2.5pt,
    arc=0pt, outer arc=0pt,
    left=8pt, right=8pt, top=6pt, bottom=6pt,
    before skip=10pt, after skip=10pt,
    parbox=false,
    before upper={\csname @minipagefalse\endcsname\hrule height0pt},
  }
}
\newcommand{\newboxedtheorem}[5]{%
  \newtheoremstyle{boxed#1}{0pt}{0pt}{#4}{}{\bfseries\color{#3}}{.}{.5em}%
    {\thmname{##1}\thmnumber{ ##2}\thmnote{ (##3)}}%
  \theoremstyle{boxed#1}%
  \newtheorem{#1}{#2}%
  \tcolorboxenvironment{#1}{thmbox=#3,#5}%
}
\newboxedtheorem{definition}{Definition}{boxdefinition}{\itshape}{}
\newboxedtheorem{lemma}{Lemma}{boxlemma}{\itshape}{}
\newboxedtheorem{theorem}{Theorem}{boxtheorem}{\itshape}{}
\newboxedtheorem{corollary}{Corollary}{boxtheorem}{\itshape}{}
\newboxedtheorem{construction}{Construction}{boxconstruction}{\normalfont}{}
\newboxedtheorem{example}{Example}{boxexample}{\normalfont}{}
\newboxedtheorem{remark}{Remark}{boxremark}{\normalfont}{breakable}
\usepackage{alltt}
\definecolor{tasktarget}{HTML}{2E7D4F}
\newcommand{\tasktgt}{\color{tasktarget}}
\newtcolorbox{taskbox}[1]{thmbox=boxnotation, breakable,
  before upper={\textbf{\color{boxnotation}#1}\par\smallskip}}
\newtcolorbox{notation}{thmbox=boxnotation,
  before upper={\renewcommand{\arraystretch}{1.2}%
    \textbf{\color{boxnotation}Notation.}\hspace{.5em}\ignorespaces}}

\title{Implicit Neural Tokenizers}

\author{\hspace{-\tabcolsep}Benjamin Minixhofer$^{1}$\hspace{0.25em}Clara Meister$^{2}$\hspace{0.25em}Omer Goldman$^{1}$\hspace{0.25em}Anna Korhonen$^{1}$\hspace{0.25em}Edoardo M. Ponti$^{3}$\hspace{-\tabcolsep} \\
\hspace{-\tabcolsep}$^{1}$University of Cambridge\hspace{1.2em}$^{2}$EPFL\hspace{1.2em}$^{3}$Imperial College London \\
\hspace{-\tabcolsep}\texttt{bm644@cam.ac.uk}
}

\newcommand{\tabchar}{\ensuremath{\rightarrowtail}}

\newcommand{\oolongsynth}{\textsc{Oolong}-synth}
\newcommand{\oolongsynthnoise}{\textsc{Oolong}-synth-noise}
\newcommand{\circn}[1]{\textbf{\textcircled{\scriptsize{#1}}}}

\newcommand{\str}{\bm{x}}
\newcommand{\alphabet}{\mathcal{B}}
\newcommand{\tok}{\bm{t}}
\newcommand{\vocab}{\mathcal{V}}
\newcommand{\seq}{\bm{\tau}}
\newcommand{\segs}{S_{\vocab}}

\newcommand{\intF}{F_\theta}
\newcommand{\intG}{G_\theta}
\newcommand{\Nref}{N_{\mathrm{Ref}}}
\newcommand{\embs}{\bm{E}}
\newcommand{\emb}{\bm{e}}
\newcommand{\node}{\bm{u}}
\DeclareMathOperator{\pref}{Pref}
\definecolor{intvocab}{HTML}{2F7C77}
\definecolor{inttokfun}{HTML}{A9571F}
\newcommand{\Fedge}{{\color{intvocab}F_\theta^{\text{Edge}}}}
\newcommand{\Ftoken}{{\color{intvocab}F_\theta^{\text{Token}}}}
\newcommand{\Fnorm}{F_\theta^{\text{Normaliser}}}
\newcommand{\backbone}{H_\theta}
\newcommand{\ktok}{k_1}
\newcommand{\kctx}{k_2}
\newcommand{\sint}{{\color{inttokfun}s}}
\newcommand{\ktokI}{{\color{inttokfun}k_1}}
\newcommand{\kctxI}{{\color{inttokfun}k_2}}

\newcommand{\Lint}{\mathcal{L}^{\text{INT}}}
\newcommand{\Lvocab}{\mathcal{L}^{\text{Vocab}}}
\newcommand{\Ltok}{\mathcal{L}^{\text{Tok Fun.}}}
\newcommand{\muref}{\bm{\mu}^{\mathrm{Ref}}}
\newcommand{\tauref}{\seq^{\mathrm{Ref}}}
\newcommand{\vocabref}{\vocab^{\mathrm{Ref}}}
\newcommand{\Llm}{\mathcal{L}_{\text{LM}}}

\iclrfinalcopy
\begin{document}

\maketitle

\begin{abstract}

We introduce Implicit Neural Tokenizers (INTs), neural surrogates for subword tokenizers. While training the tokenizer end-to-end alongside the language model has so far required a dedicated architecture (e.g., via latent tokenization as in DTP and H-Net), INTs are compatible with the architecture of existing subword LLMs and can act as a trainable drop-in replacement for their tokenizer. We find that end-to-end training of the tokenizer via reinforcement learning from a language modelling loss can mitigate many of the problems that arise from fixed subword tokenization. In particular, adapting the subword tokenizer of existing language models yields improvements on character understanding, long context, maths, and coding tasks when the original tokenizer is suboptimal for the domain. INTs can also subsume manual tokenizer transfer, as popularly used to improve on the LLM efficiency--capabilities Pareto front for a particular domain, by instead training the tokenizer with a combination of a language modelling loss and a compression reward. Overall, INTs provide an alternative to latent tokenization that retains the well-established advantages of subword-level LLMs in architectural homogeneity, scalability and efficiency, while nevertheless being fully neural, end-to-end trainable systems from bytes to bytes.

\end{abstract}

\vspace{-1em}
\begin{center}
\small
\faGithub\;\href{https://github.com/bminixhofer/implicit-neural-tokenizers}{bminixhofer/implicit-neural-tokenizers}\qquad
\raisebox{-0.18em}{\includegraphics[height=1.05em]{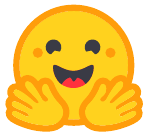}}\;\href{https://huggingface.co/collections/benjamin/implicit-neural-tokenizers}{benjamin/implicit-neural-tokenizers}
\end{center}

\vspace{1em}
\begin{figure}[h]
    \centering
    \includegraphics[width=\linewidth]{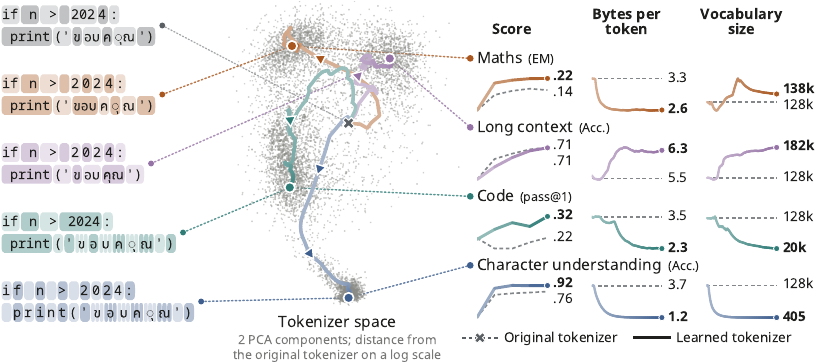}
    \caption{Converting existing subword tokenizers to INTs populates a continuous tokenizer space with useful tokenizers. We use reinforcement learning (RL) to find points in this space which improve on some reward. Combined with any off-the-shelf LLM, this enables end-to-end training of the subword tokenizer and the LLM through a language modelling loss. Results shown are for Llama-3.2-1B; Table~\ref{tab:results} shows three-seed means across Llama-3.2-1B and Qwen3-1.7B.}
    \label{fig:tokenizer_space}
\end{figure}
\vspace{0.5em}

\section{Introduction}

Subword tokenization~\citep{sennrich-etal-2016-neural,kudo-2018-subword} is still the predominant approach to tokenization in LLMs, with every frontier LLM using some variant of it. However, subword tokenization has been linked to numerous problems, such as efficiency disparities across languages, suboptimal understanding of the information below token granularity (e.g., characters) and potentially underperformance on code, biological sequences, and in certain scripts~\citep{rust_how_2021,ahia-etal-2023-languages,edman-etal-2024-cute,hwang2026dynamic,minixhofer2026bolmobyteifyinggenerationlanguage}. For these reasons, a long line of research has tried to remove subword tokenization from the modelling pipeline and instead learn directly from bytes~\citep{clark-etal-2022-canine,xue-etal-2022-byt5,tay2022charformer} in line with the `Bitter Lesson' on the eventual effectiveness of learning from raw data~\citep{sutton2019bitter}. Most recently, \textit{Latent Tokenization Language Model (LTLM)} architectures, as originally introduced by DTP~\citep{nawrot-etal-2023-efficient} and later adopted by BLT~\citep{pagnoni-etal-2025-byte}, H-Net~\citep{hwang2026dynamic} and Bolmo~\citep{minixhofer2026bolmobyteifyinggenerationlanguage}, have emerged as a promising alternative to models relying on subword tokenizers, and in the case of DTP and H-Net allow learning the latent tokenization end-to-end from bytes. However, these architectures come with their own set of limitations, including serving overhead from maintaining multiple variable-length sequences and potential performance degradation relative to their subword-based counterparts (see Section~\ref{sec:related}). Consequently, subword tokenization-based models remain the predominant approach.

We conjecture that the source of the problems with subword tokenizers is in fact their lack of adaptability: they are a non-neural component in an otherwise neural system, and the resulting need to use the same fixed tokenizer across pretraining, post-training and inference is what makes them problematic. LTLMs are not the only solution to this problem. We introduce \textit{Implicit Neural Tokenizers} (INTs) as an alternative solution. INTs are neural surrogates for subword tokenizers: they have the same API as subword tokenizers, but while conventional subword tokenizers are defined by algorithm-specific, non-neural procedures, INTs are parametrised by a neural network with parameters $\theta$ and an input \textit{tokenizer embedding} $\emb \in \mathbb{R}^{k}$. Given $(\theta, \emb)$, an INT reconstructs the tokenizer vocabulary (which tokens exist) via a prefix trie with neural-network-predicted edge scores and the tokenization function (how text is segmented into these tokens) via a new algorithm we call Uni-context-gram (Section~\ref{ssec:representation}). In practice, to obtain a strong prior over useful tokenizers, we train an INT to jointly mimic many existing subword tokenizers: $\theta$ learns the shared structure across tokenizers while each tokenizer embedding $\emb$ captures a particular tokenizer, giving rise to a continuous space of subword tokenizers that can be optimised with policy-gradient RL~\citep{williams1992simple}.

A trained INT then allows optimising over this space of subword tokenizers jointly with the LLM parameters, as shown in Figure~\ref{fig:tokenizer_space}: replacing the original tokenizer in a reference LLM with an INT and fine-tuning the resulting tokenizer end-to-end alongside the LLM via RL based on a next-token prediction reward improves performance on character understanding, long context processing, maths, and coding tasks where the original tokenizer is suboptimal (Section~\ref{ssec:e2e_results}). Additionally, we find that end-to-end training via INTs can subsume the typical procedure used to specialise LLMs to a particular domain --- here, conventionally, one would (i) train a new subword tokenizer for the target domain(s), (ii) heuristically obtain embeddings for the tokenizer vocabulary~\citep{tran2020english,minixhofer-etal-2022-wechsel,dobler-de-melo-2023-focus}, (iii) continue training on the target domain data. INTs allow replacing this procedure with a single step where we continue training on the target domain with a combination of a language modelling loss and a compression reward to improve on the Pareto front (Section~\ref{ssec:subsuming_tokenizer_transfer}).

Overall, our findings show that replacing a conventional subword tokenizer with an INT can make an LLM a fully neural, end-to-end trainable system from bytes to bytes without sacrificing the advantages of subword tokenization in architectural homogeneity, scalability and inference efficiency.

\section{Background}
\label{sec:bg}

\paragraph{Tokenization.} Tokenization is the process of converting a string to a discrete sequence of \textit{tokens} from a finite vocabulary. Each token corresponds to an index in that vocabulary, which is what the language model takes as input, typically mapping it to a real-valued vector. To formalise this process, we start by denoting strings as sequences $\str \in \alphabet^\star$ over an alphabet $\alphabet$. Without loss of generality, throughout this work, we take $\alphabet \coloneqq \{0, \dots, 255\}$ to be bytes in UTF-8~\citep{rfc3629}.  A \textit{vocabulary}   $\vocab \subseteq \alphabet^+$ is then a finite set of \textit{tokens} $\tok \in \alphabet^+$, which are typically subwords, but can also be individual bytes, characters, whitespace-separated words, or entire phrases.
For any string $\str$ and vocabulary $\vocab$, there are potentially many different ways to segment it into items in the vocabulary. We refer to $\segs(\str)$ as this set of possible segmentations, i.e. all token sequences where $\str = \seq_0 \oplus \dots \oplus \seq_{N-1}$ holds for $\seq_0, \dots, \seq_{N-1} \in \vocab$.
A tokenizer specifies which of these sequences an input $\str$ gets mapped to. Formally, we define a tokenizer as a tuple $(\vocab, T)$, where $T: \alphabet^\star \to \vocab^\star$ is the tokenization function. We assume that $T$ is lossless, i.e., for a string $\str$ and a corresponding token sequence $\seq = T(\str)$, it is always the case that $\str = \seq_0 \oplus \dots \oplus \seq_{N-1}$. We refer to $T(\str)$ as the \textit{canonical} tokenization of $\str$. Appendix~\ref{appendix:notation} summarises the notation used throughout this paper.

\paragraph{Subword tokenizers.} A typical contemporary subword tokenizer uses a vocabulary with $|\vocab|$ of the order of 100k, where algorithms such as Unigram~\citep{kudo-2018-subword} or BPE~\citep{sennrich-etal-2016-neural} learn the vocabulary and specify the tokenization function. Unigram, on which our tokenization function builds (Section~\ref{ssec:representation}), learns a score $s(\tok)$ for every token $\tok \in \vocab$ and tokenizes a string by finding its highest scoring segmentation 
\begin{equation}
\tag{Unigram}
\label{eq:unigram}
T(\str) = \underset{\seq \in \segs(\str)}\argmax \sum_{\tok \in \seq} s(\tok),
\end{equation}
which can be computed efficiently with the Viterbi algorithm~\citep{viterbi1967error}. Notably, subword tokenizers have a \textit{static} vocabulary: $\vocab$ is fixed independently of the input, in contrast to the \textit{dynamic} vocabularies of latent tokenization language models (LTLMs), where the tokens arise from boundaries predicted on the input (Section~\ref{sec:related}).

\paragraph{Problems arising from subword tokenization.} The tokenizer of an LLM is typically trained separately from the model, before it, and then kept fixed throughout the model's lifetime. Its trade-offs are thus baked in, although the right tokenization trade-off differs across different use cases. This causes a range of problems. \textbf{Problem \circn{1}}: models underperform at understanding the information below token granularity, for example leading to poor understanding of the characters within a word~\citep{edman-etal-2024-cute}. \textbf{Problem \circn{2}}: domains which are underrepresented in the tokenizer training corpus are split into many more tokens, which increases cost, reduces the effective context length and may degrade performance; this problem is pervasive in non-English languages, and especially in those with non-Latin scripts~\citep{rust_how_2021,ahia-etal-2023-languages}. \textbf{Problem \circn{3}}: the implicit reliance of subword tokenizers on the future contents of the text --- called the Prompt Boundary Problem (PBP) --- can cause unintuitive behaviour at inference time through biases in generation whenever the prompt does not end at a token boundary~\citep{phan2025exact,vieira2025from,hayase2025samplinglanguagemodelbyte}. Although this can often be worked around, some specialised tasks like fill-in-the-middle code completion can be highly sensitive to this problem. \textbf{Problem \circn{4}}: tokenization in contemporary subword-level LLMs is tied to compute allocation, and fixed tokenization means a fixed amount of compute spent on every predetermined unit. However, some use cases may benefit from more dynamic compute allocation, for example when certain content spans are irrelevant to the task (such as in needle-in-the-haystack settings) or when certain content spans are especially relevant (such as individual digits in arithmetic-intensive tasks). We hypothesise that the root cause of problems \circn{1}--\circn{4} is the requirement to use the same fixed subword tokenizer across pretraining, post-training and inference, which existing work has shown to be suboptimal~\citep{shao2025beyond,geng2025zipzip,geng2026zip2zipinferencetimetokencompression}. If we could instead train the entire system end-to-end, it could learn to adjust the tokenization based on the specific use case: this includes learning to increase the granularity when character understanding is important (\circn{1}), to adapt to specialised domains by increasing compression (\circn{2}), to make changes to the tokenizer to reduce the practical impact of the PBP when necessary (\circn{3}), and to allocate compute to the most relevant content (\circn{4}). In this work, we show that end-to-end training of the tokenizer and the LLM via INTs can indeed address these problems through experiments on character understanding, long context, maths and coding tasks as well as specialisation to non-English languages (Section~\ref{sec:results}).

\section{Implicit Neural Tokenizers}
\label{sec:ints}

\begin{figure}[t]
    \centering
    \includegraphics[width=\linewidth]{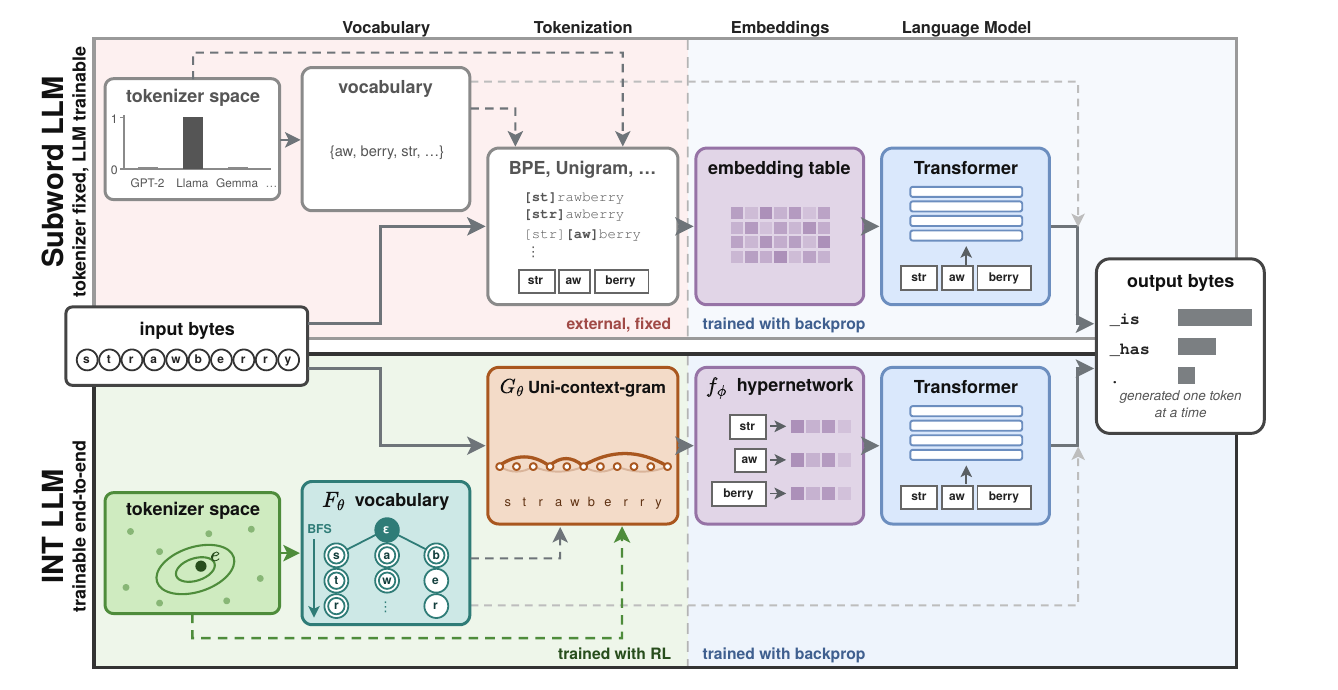}
    \caption{A subword LLM (\textit{top}) uses an external, fixed tokenizer and an embedding table over its vocabulary. An INT LLM (\textit{bottom}) instead reconstructs the vocabulary $\intF(\emb)$ and the tokenization function $\intG(\emb)$ from a tokenizer embedding $\emb$, and predicts the embeddings of the resulting tokens with a hypernetwork $f_\phi$. The tokenizer is trained with RL, the hypernetwork and the LLM with backpropagation, making the system trainable end-to-end from bytes to bytes.}
    \label{fig:int_method}
\end{figure}

To learn a subword tokenizer end-to-end, we cannot use backpropagation~\citep{rumelhart1986learning} since the tokenization step is discrete: a token is either in the vocabulary $\vocab$ or is not, and the tokenization function $T$ either places a boundary at some position in the text or does not. LTLMs that learn tokenization end-to-end sidestep this problem by removing the explicit vocabulary and typically relying on differentiable relaxations or straight-through estimators to obtain gradients for the tokenization function. This, however, leads to new problems from maintaining both sequences over bytes and sequences over tokens (Section~\ref{sec:related}). We instead look towards policy-gradient RL methods~\citep{williams1992simple}: if we can define a stochastic policy over tokenizers that we can sample from and tractably compute likelihoods under, we can iteratively increase the likelihood of tokenizers attaining a high reward (low LLM loss) and decrease the likelihood of those attaining a low reward (high LLM loss). With existing subword tokenizers, however, it is unclear how to define a smooth, tractable policy over useful tokenizers: they are parametrised differently across algorithms --- a score for every token in Unigram~\citep{kudo-2018-subword}, a merge list in BPE~\citep{sennrich-etal-2016-neural} --- often with manual normalisation and pre-tokenization steps~\citep{mielke2021between}, and while Unigram induces a distribution over segmentations for a fixed vocabulary, conventional tokenizers provide no unified continuous representation or tractable distribution over mutually consistent vocabularies and tokenization functions.

To solve this problem, we introduce \textit{Implicit Neural Tokenizers} (INTs): a pair of functions $(\intF, \intG)$ parametrised by a neural network with weights $\theta$ and a \textit{tokenizer embedding} $\emb \in \mathbb{R}^k$ that reconstruct a vocabulary $\vocab = \intF(\emb)$ and a tokenization function $T = \intG(\emb)$ from continuous parameters. INTs support stochastic policies with tractable likelihoods both directly over the discrete reconstruction decisions via $\theta$ and over the continuous embedding space $\emb$. To obtain a strong prior over useful tokenizers for RL, we first train an INT to mimic $\Nref$ existing subword tokenizers, learning an embedding $\emb$ for each alongside the shared parameters $\theta$ such that
\begin{equation}
\tag{INT Approximation}
\label{eq:goal}
\intF(\emb) \approx \vocab,\qquad \intG(\emb) \approx T;
\end{equation}
we call INTs \textit{implicit} since $\vocab$ and $T$ are reconstructed from knowledge implicit in $\theta$ and $\emb$, where $\theta$ captures shared structure across tokenizers while $\emb$ encodes tokenizer-specific information.

Figure~\ref{fig:int_method} shows how an INT replaces the subword tokenizer of an LLM. We first introduce the neural representations $\intF$ (via breadth-first search over a prefix trie) and $\intG$ (via Uni-context-gram; Section~\ref{ssec:representation}) and describe training the INT on $\Nref$ existing subword tokenizers to populate the continuous embedding space with useful tokenizers (Section~\ref{ssec:int_conversion}). Starting from an existing LLM, we then train the tokenizer with RL over this space alongside the LLM and an embedding prediction hypernetwork $f_\phi$~\citep{minixhofer2024zeroshot} (Section~\ref{ssec:e2e}): since the vocabulary $\vocab = \intF(\emb)$ changes with $\emb$, the LLM cannot use a fixed embedding table, so $f_\phi$ predicts the embedding of every token in $\vocab$ (used both to embed the input tokens and to predict the next token) and is trained jointly with the LLM by backpropagation. Once a final tokenizer is chosen, its vocabulary and predicted embeddings can be stored, so neither the INT backbone nor the hypernetwork is needed at inference time.

\subsection{Representing Vocabularies and Tokenization Functions}
\label{ssec:representation}

$\intF$ reconstructs the vocabulary by breadth-first search (BFS) over its prefix trie, and $\intG$ tokenizes with Uni-context-gram, an extension of Unigram. Both are built from a few quantities which a single neural network, the \textit{backbone}, computes from the tokenizer embedding $\emb$. We colour these quantities: \textcolor{intvocab}{teal} for the vocabulary and \textcolor{inttokfun}{orange} for the tokenization function.

\paragraph{Vocabulary.} The nodes of the vocabulary's prefix trie are $\pref(\vocab) = \{\node \in \alphabet^\star : \node \preceq \tok \text{ for some } \tok \in \vocab\}$, with $\preceq$ denoting `is a prefix of or equal to'. Akin to neural representations of formal languages via next-symbol prediction~\citep{firoiu1998learning,gers2001lstm}, $\Fedge(\node, \emb) \in [0,1]^{|\alphabet|}$ and $\Ftoken(\node, \emb) \in [0,1]$ predict, for a node $\node$ and each byte $a \in \alphabet$, whether the outgoing edge $\node a$ exists and whether $\node$ itself is a token,\footnote{In practice, $\Ftoken$ only labels \textit{interior} nodes, since leaves are always tokens. This makes the mapping from $(\Fedge, \Ftoken)$ to vocabularies one-to-one; see Appendix~\ref{appendix:reconstruction}.}
\begin{equation*}
\Fedge(\node, \emb)_a \approx \mathbbm{1}[\node a \in \pref(\vocab)],
\qquad
\Ftoken(\node, \emb) \approx \mathbbm{1}[\node \in \vocab].
\end{equation*}
Starting from the 256 single bytes, BFS queries $\Fedge(\node, \emb)$ at each visited node $\node$ to expand its predicted outgoing edges until none remain, and returns the resulting vocabulary (all leaves and all visited interior nodes marked as tokens by $\Ftoken(\node, \emb)$; Appendix~\ref{appendix:reconstruction}):
\begin{equation*}
\intF(\emb) = \operatorname{BFS}\big(\node \mapsto \Fedge(\node, \emb),\; \node \mapsto \Ftoken(\node, \emb)\big).
\end{equation*}
Membership in $\vocab$ is thus decided by scores which vary continuously with $\theta$ and $\emb$.

\paragraph{Tokenization function.} Unigram (Section~\ref{sec:bg}) stores a score $s(\tok)$ for every token and adds up the scores of the tokens in a segmentation, regardless of where they occur. $\intG$ is \textit{Uni-context-gram}, which keeps this form but adds a bilinear term between a token feature $\ktokI(\tok, \emb) \in \mathbb{R}^c$ and a context feature $\kctxI(\str_{<j}, \emb) \in \mathbb{R}^c$ of the bytes $\str_{<j}$ before the token's start position $j$ to the score. Here, the hyperparameter $c$ controls the token feature's and context feature's expressivity. The segmentation scores (called \textit{potentials} $\psi_\theta$) are then no longer the same in every context (as in Unigram), but can instead depend on the text contents preceding the candidate segmentation span. Writing $(\tok, j) \in \seq$ for a token $\tok$ of $\seq$ which starts at position $j$,
\begin{align}
\psi_\theta(\tok, j \mid \str, \emb) &:= \sint(\tok, \emb) + \ktokI(\tok, \emb)^\top \kctxI(\str_{<j}, \emb),\tag{Uni-context-gram}\label{eq:unicontextgram}\\
\intG(\emb)(\str) &= \underset{\seq \in S_{\intF(\emb)}(\str)}{\arg\max} \sum_{(\tok, j) \in \seq} \psi_\theta(\tok, j \mid \str, \emb), \nonumber
\end{align}
where $S_{\intF(\emb)}(\str)$ is the set of all possible segmentations of the text $\str$ under the current vocabulary. Unlike Unigram, Uni-context-gram can express any \textit{prefix-consistent} tokenization function, which includes all tokenization functions in common use such as BPE, Unigram and WordPiece~\citep{devlin-etal-2019-bert} (we prove this in Appendix~\ref{appendix:prefix_consistent_approx}). Pre-tokenization is folded into $\intG$ (Appendix~\ref{appendix:reconstruction}).\footnote{In practice, some tokenizers are not fully prefix-consistent since they pre-tokenize with a regular expression with lookahead. INTs then cannot exactly mimic their tokenization in some cases (Appendix~\ref{ssec:dropin_limitations}).}
The potentials $\psi_\theta$ also define a distribution over tokenizations,
\begin{equation*}
p_\theta(\seq \mid \str, \emb) \propto \exp\sum_{(\tok, j) \in \seq} \psi_\theta(\tok, j \mid \str, \emb), \qquad \seq \in S_{\intF(\emb)}(\str),
\end{equation*}
a semi-Markov conditional random field whose mode is $\intG(\emb)(\str)$.

\paragraph{Shared backbone.} The vocabulary and tokenization function representations are based on predictions for $\Fedge(\bm{u}, \bm{e})$, $\Ftoken(\bm{u}, \bm{e})$, $\sint(\tok, \emb)$, $\ktokI(\tok, \emb)$ and $\kctxI(\str_{<j}, \emb)$. We base all of these predictions on a single backbone network $\backbone$ conditioned on the string $\bm{u}$ and the tokenizer embedding $\bm{e}$. Concretely, $\backbone$ is a small (${\approx}$95M-parameter) causal byte-level network that processes $\node$ one byte at a time, taking at each position the sum of a byte embedding, a learned position embedding and a linear projection of $\emb$. Each residual layer pairs a GRU~\citep{cho2014learning} operating in a low-dimensional projected state space ($d_{\mathrm{State}} \ll d$) with a SwiGLU MLP~\citep{shazeer2020glu} and shared Per-Layer Embeddings~\citep{sanseviero2025gemma3n} that reinforce conditioning on the byte, position and $\emb$ (Figure~\ref{fig:backbone_arch}; details in Appendix~\ref{appendix:int_backbone}). Using a small recurrent state instead of attention keeps BFS fast: each trie node extends its parent's state by a single byte without copying a growing KV cache. We use $h_\theta(\node, \emb) \in \mathbb{R}^{d}$ to denote the backbone's hidden state at the last byte of $\node$. Every coloured quantity is then an output head on $h_\theta(\node, \emb)$,
\begin{gather*}
\Fedge(\node, \emb) = \operatorname{sigmoid}\bigl({\color{intvocab}\bm{W}^{\text{Edge}}}\, h_\theta(\node, \emb)\bigr),
\qquad
\Ftoken(\node, \emb) = \operatorname{sigmoid}\bigl({\color{intvocab}\bm{W}^{\text{Token}}}\, h_\theta(\node, \emb)\bigr),\\
\sint(\tok, \emb) = {\color{inttokfun}\bm{W}^{s}}\, h_\theta(\tok, \emb),
\qquad
\ktokI(\tok, \emb) = {\color{inttokfun}\bm{W}^{k_1}}\, h_\theta(\tok, \emb),
\qquad
\kctxI(\str_{<j}, \emb) = {\color{inttokfun}\bm{W}^{k_2}}\, h_\theta(\node^\star_j, \emb),
\end{gather*}
where $\bm{W}^{\{\text{Edge}, \text{Token}, s, k_1, k_2\}}$ are learned matrices (part of $\theta$) acting as prediction heads on the backbone features, and $\node^\star_j$ is the longest suffix of $\str_{<j}$ that is in the vocabulary. All these quantities can thus be obtained from one BFS over the vocabulary prefix trie nodes. This is convenient since after one reconstruction pass, we only need to cache the scores $\sint(\tok, \emb)$, $\ktokI(\tok, \emb)$, $\kctxI(\str_{<j}, \emb)$ to tokenize a text, so we need no neural network to tokenize texts after the tokenizer has been reconstructed;  tokenizing then only requires Viterbi decoding~\citep{viterbi1967error}. In practice, we forgo the formal expressivity guarantee (Appendix~\ref{appendix:prefix_consistent_approx}) of Uni-context-gram through two restrictions: $\kctxI$ is based on $\node^\star_j$ (the longest suffix of $\str_{<j}$ that is in the vocabulary), instead of the entire context $\str_{<j}$ so that it can be cached and computed from the same BFS as the other quantities, and we use $c \ll |\vocab|$ (whereas our expressivity results only hold for $c =  |\vocab|$). Nevertheless, INTs approximate existing tokenizers well in practice (Appendix~\ref{appendix:drop_in}).

\subsection{Training on Existing Subword Tokenizers}
\label{ssec:int_conversion}

We learn an embedding table $\embs \in \mathbb{R}^{\Nref \times k}$ jointly with $\theta$ such that $\intF(\embs_i) \approx \vocab_i$ and $\intG(\embs_i) \approx T_i$ for $\Nref$ reference tokenizers $(\vocab_i, T_i)$, by teacher forcing on each of them: the vocabulary heads are trained with binary cross-entropy against the edge and token labels of the reference trie, and the tokenization function by maximising the likelihood $p_\theta(T_i(\str) \mid \str, \embs_i)$ of the reference tokenization.\footnote{Since many tokenizers normalise the text before tokenizing it~\citep[e.g., using NFKC;][]{unicode-normalization}, we additionally train a head to classify the normaliser from $\emb$, so that $\emb$ fully characterises a tokenizer (Appendix~\ref{appendix:int_objective}).} Two further details are needed for stable training: off-trie `dead state' nodes, so that a single wrong edge prediction does not grow a spurious subtree, and a small $\ell_2$ penalty on $\psi_\theta$ which removes an invariance to length-proportional shifts. Appendix~\ref{appendix:int_objective} gives the full objective. We denote the resulting INT parameters by $\theta_0$.

\paragraph{Tokenizer space.} Every pair $(\theta, \emb)$ defines a tokenizer $(\intF(\emb), \intG(\emb))$; we call the set of all such pairs the \textit{tokenizer space}. Training on existing tokenizers places us at a point in this space where the \textit{embedding space}, the $k$-dimensional slice $\{(\theta_0, \emb) : \emb \in \mathbb{R}^k\}$, is populated with useful tokenizers: it contains the $\Nref$ reference tokenizers at the anchor points $\embs_i$, and permits interpolation between them and some degree of generalisation beyond them (Appendix~\ref{appendix:intrinsic}). A distribution over the tokenizer space around this point can thus be seen as a prior over what constitutes a useful tokenizer.

\subsection{End-to-End Training of the Language Model and the Tokenizer}
\label{ssec:e2e}

\paragraph{Setup.} We learn tokenization \textit{end-to-end} for a given task by searching the tokenizer space, aiming to address the problems arising from fixed subword tokenizers (Section~\ref{sec:bg}). As the testbed, we choose the challenging setting of adapting the tokenizer of an existing LLM, trained with a fixed subword tokenizer, through continued training on task data $\mathcal{D}$. We start from the point $(\theta_0, \muref)$, where $\muref$ is the embedding of the INT tokenizer closest to the LLM's tokenizer (if the tokenizer is in the INT training set, we simply look up its embedding in $\embs$). The INT turns a tokenizer embedding $\emb$ into a vocabulary $\vocab$ and a tokenization $\seq$ of the text $\str$; the hypernetwork $f_\phi$ predicts embeddings for the tokens in $\vocab$ by adding a lightweight hash-embedding MLP residual, gated by $\emb$, to the mean of each token's original constituent embeddings (Appendix~\ref{appendix:ephn}), and the LLM reads $\seq$. We write $\Llm(\seq, \vocab) = -\log p_\text{LM}(\str \mid \seq, \vocab)$ for the LLM's resulting negative log-likelihood of $\str$.

\paragraph{Objective.} Since reconstructing the tokenizer is discrete in both $\theta$ and $\emb$, we cannot backpropagate through it; instead, we treat the tokenizer as a stochastic policy and estimate gradients via the policy gradient~\citep{williams1992simple}. To this end, we place a Gaussian $\mathcal{N}(\bm{\mu}, \Sigma)$ with $\bm{\mu} \gets \muref$ over the embedding space and make the reconstruction stochastic at temperature $\beta > 0$: replacing thresholding during BFS with Bernoulli sampling of edges and token labels (Appendix~\ref{appendix:reconstruction}) gives a distribution $\intF^\beta(\emb)$ over vocabularies, and the potentials give a distribution over tokenizations under a vocabulary $\vocab$,
\begin{equation*}
p_\theta^\beta(\seq \mid \str, \emb, \vocab) \propto \exp\Big(\frac{1}{\beta}\sum_{(\tok, j) \in \seq} \psi_\theta(\tok, j \mid \str, \emb)\Big), \qquad \seq \in \segs(\str);
\end{equation*}
both concentrate on the deterministic reconstruction $(\intF(\emb), \intG(\emb))$ as $\beta \to 0$. Rollouts are then sampled as
\begin{equation*}
\str \sim \mathcal{D}, \qquad
\emb \sim \mathcal{N}(\bm{\mu}, \Sigma), \qquad
\vocab \sim \intF^\beta(\emb), \qquad
\seq \sim p_\theta^\beta(\cdot \mid \str, \emb, \vocab),
\end{equation*}
and we maximise the expected reward
\begin{equation*}
J(\bm{\mu}, \Sigma, \theta) = \mathop{\mathbb{E}}_{\str, \emb, \vocab, \seq}\big[R(\seq, \vocab)\big],
\qquad
R(\seq, \vocab) = \log \frac{\Llm(\tauref, \vocabref)}{\Llm(\seq, \vocab)},
\end{equation*}
where the loss under the original tokenizer, with vocabulary $\vocabref = F_{\theta_0}(\muref)$ and tokenization $\tauref = G_{\theta_0}(\muref)(\str)$, serves as a baseline.\footnote{Since the baseline is computed on the same text, the number of bytes cancels in the ratio, so conversion to bits-per-byte is unnecessary. We found the log-ratio to give more stable training than the difference $\Llm(\tauref, \vocabref) - \Llm(\seq, \vocab)$, presumably since it is invariant to multiplicative rescaling of the loss, which varies widely across texts due to differences in length and difficulty.} Writing $\pi_{\bm{\mu},\Sigma,\theta}$ for the joint density of the last three sampling steps, the policy gradient
\begin{equation*}
\nabla J = \mathop{\mathbb{E}}_{\str, \emb, \vocab, \seq}\big[R(\seq, \vocab)\, \nabla \log \pi_{\bm{\mu},\Sigma,\theta}(\emb, \vocab, \seq \mid \str)\big]
\end{equation*}
updates both the distribution over embeddings and the INT parameters $\theta$. Jointly, we train the LLM and the hypernetwork by backpropagating $\Llm(\seq, \vocab)$.

\paragraph{In practice.} In our experiments, we take $\beta \to 0$, i.e., we reconstruct the vocabulary and the tokenization function deterministically, which reduces gradient variance (see Appendix~\ref{appendix:pg_ablation} for an ablation with $\beta = 1$ updating $\theta$ directly).\footnote{During reconstruction, we limit tokens to at most 128 bytes and vocabularies to at most 262144 tokens.}
The gradient with respect to $\theta$ then vanishes since $\pi$ reduces to the Gaussian density, so $\theta$ stays at $\theta_0$, and learning the tokenizer amounts to searching the embedding space for a better tokenizer embedding. Although $\theta$ is held fixed here, Appendix~\ref{appendix:intrinsic} shows that this $k$-dimensional embedding space generalises well beyond both the $\Nref$ reference tokenizers and their pairwise interpolations. Moreover, Appendix~\ref{appendix:pg_ablation} shows that direct policy-gradient updates to $\theta$ at $\beta = 1$ also improve tokenization performance, while explaining why $\beta \to 0$ is more stable for vocabulary adaptation. We update $(\bm{\mu}, \Sigma)$ with the natural policy gradient~\citep{kakade2001natural} as in xNES~\citep{glasmachers2010exponential}, using rewards z-scored over the tokenizers sampled in a step. Since distances in the embedding space need not correspond to changes in the task's tokenization, we initialise and rescale $\Sigma$ such that sampled tokenizers change the task's tokenization by a target amount (Appendix~\ref{appendix:latent_to_task_space}). Besides the tokenizer update, the only overhead over standard fine-tuning with a fixed tokenizer is an extra forward pass under the original tokenizer to compute the baseline, so training takes approx.\ $4/3$ of the LLM compute. At test time, we reconstruct the single tokenizer $(\intF(\bm{\mu}), \intG(\bm{\mu}))$ at the final mean $\bm{\mu}$ and predict its token embeddings once with $f_\phi$, so inference has no overhead over a standard subword LLM.

\section{Results}
\label{sec:results}

We train INTs to mimic 1000 out of 7624 tokenizers on the HuggingFace hub (after filtering and deduplication, details in Appendix~\ref{appendix:int_data}); see Appendix~\ref{appendix:hparams} for training hyperparameters.

These INTs serve as an effective drop-in replacement for the original non-neural subword tokenizers, achieving an average boundary F1 of 99.6\% and 0.6\% higher bits-per-byte across Llama-3.2-1B and Qwen3-1.7B (Appendix~\ref{appendix:drop_in}).

\subsection{Implicit Neural Tokenizers Enable Effective End-to-End Training}
\label{ssec:e2e_results}

\begin{table}[t]
\centering
\small
\caption{Runs with fixed (original) tokenizer, no-reward baseline (tokenizer exploration without updating the search distribution), and learned tokenizers after training on the same task data. Equivalent hyperparameters across runs (Appendix~\ref{appendix:hparams}). Scores are mean $\pm$ standard error of the mean across three seeds; the best score is in bold where it is ahead of every other arm by more than two standard errors of the difference.}
\label{tab:results}
\begin{tabular}{llrrrrrr}
\toprule
 & & \multicolumn{3}{c}{Llama-3.2-1B} & \multicolumn{3}{c}{Qwen3-1.7B} \\
\cmidrule(lr){3-5}\cmidrule(lr){6-8}
Task & Tokenizer & Score & Bytes/tok. & $|\vocab|$ & Score & Bytes/tok. & $|\vocab|$ \\
\midrule
\multirow{3}{*}{\shortstack[l]{Char.\ understanding\\[-1pt]\footnotesize Acc.}} & Fixed & 76.3\,{\scriptsize$\pm$0.2} & 3.7 & 128k & 81.2\,{\scriptsize$\pm$0.5} & 3.6 & 152k \\
 & No-reward & 74.8\,{\scriptsize$\pm$0.3} & 3.7 & 128k & 79.0\,{\scriptsize$\pm$0.2} & 3.6 & 152k \\
 & Learned & \textbf{92.1}\,{\scriptsize$\pm$0.2} & 1.2 & 379 & \textbf{92.3}\,{\scriptsize$\pm$0.9} & 1.2 & 596 \\
\midrule
\multirow{3}{*}{\shortstack[l]{Long context\\[-1pt]\footnotesize Acc.}} & Fixed & 70.8\,{\scriptsize$\pm$0.4} & 5.5 & 128k & 75.9\,{\scriptsize$\pm$0.7} & 4.7 & 152k \\
 & No-reward & 70.6\,{\scriptsize$\pm$0.3} & 5.5 & 128k & 74.2\,{\scriptsize$\pm$0.4} & 4.7 & 152k \\
 & Learned & 70.6\,{\scriptsize$\pm$0.7} & 5.7 & 169k & \textbf{78.0}\,{\scriptsize$\pm$0.4} & 5.7 & 161k \\
\midrule
\multirow{3}{*}{\shortstack[l]{Maths\\[-1pt]\footnotesize EM}} & Fixed & 14.0\,{\scriptsize$\pm$0.3} & 3.3 & 128k & \textbf{44.6}\,{\scriptsize$\pm$0.2} & 2.6 & 152k \\
 & No-reward & 15.5\,{\scriptsize$\pm$0.6} & 3.3 & 128k & 42.7\,{\scriptsize$\pm$0.2} & 2.6 & 152k \\
 & Learned & \textbf{22.6}\,{\scriptsize$\pm$0.7} & 2.6 & 129k & 42.4\,{\scriptsize$\pm$0.5} & 2.4 & 86k \\
\midrule
\multirow{3}{*}{\shortstack[l]{Code\\[-1pt]\footnotesize pass@1}} & Fixed & 20.3\,{\scriptsize$\pm$0.9} & 3.5 & 128k & 26.1\,{\scriptsize$\pm$0.7} & 3.4 & 152k \\
 & No-reward & 27.9\,{\scriptsize$\pm$1.3} & 3.5 & 128k & 34.3\,{\scriptsize$\pm$0.1} & 3.4 & 152k \\
 & Learned & \textbf{32.5}\,{\scriptsize$\pm$0.4} & 2.3 & 19k & \textbf{41.2}\,{\scriptsize$\pm$1.8} & 2.9 & 63k \\
\bottomrule
\end{tabular}
\end{table}

We construct a set of four benchmark tasks with training and evaluation sets that we believe any single fixed tokenizer is incapable of addressing; instead, it is necessary to adapt the tokenization to the task, which existing LLMs using subword tokenization cannot expressively do. Appendix~\ref{appendix:task_examples} shows an example of each task.

\paragraph{Character Understanding.} We use a range of synthetic tasks sourced from CUTE~\citep{edman-etal-2024-cute} where understanding the characters within a word is important (such as `How many r's are there in strawberry?') to test whether the model can adapt to cases where the information within a word is crucial. We use the Bolmo character-understanding data~\citep{minixhofer2026bolmobyteifyinggenerationlanguage} as training set and the original CUTE evaluation set formatted in the same style and without few-shot examples as the evaluation set.

\paragraph{Long Context.} We use \oolongsynth{}~\citep{bertsch2026oolong} filled to up to 64k bytes per example; this results in on average 30 instances per example, which the model is then tasked to answer aggregate questions over (e.g. `In the above data, how many data points should be classified as label `spam'?'). To test whether the model can learn to compress irrelevant information when exposed to long contexts, we inject the examples with noise: every constituent instance is split into up to eight spans of approximately equal word counts, and distractor spans (in practice, approx. 256 bytes of Thai web text) are inserted between consecutive content spans. We train on all ten \oolongsynth{} datasets and evaluate on the two validation datasets (spam and TREC); the train and evaluation splits share neither source instances nor distractor text. We refer to the resulting dataset as \oolongsynthnoise{}.

\paragraph{Maths.} We use GSM-Hard~\citep{gao2022pal} for evaluating maths performance in a scenario where we expect how multi-digit numbers are tokenized to make a substantial difference. The model is trained to emit a terse chain-of-thought containing the individual answer steps in addition to the final answer. To create the training set, we replace one question number with a random 1-8 digit integer for every example in the GSM8K~\citep{cobbe2021gsm8k} training split; this ensures no overlap with the GSM-Hard evaluation set, which is derived from the GSM8K \textit{test} split.

\paragraph{Code.} We evaluate fill-in-the-middle (FIM) on Python code via the random-span split of HumanEval-FIM~\citep{bavarian2022efficient}: given a prefix and a suffix, the model generates the middle between them. Since the spans are cut at arbitrary characters, the prompt often ends inside what would otherwise be a single token (e.g., it ends in \texttt{for idx, e} and the middle continues with \texttt{lem}; Appendix~\ref{appendix:task_examples}), exposing the model to the PBP (Problem~\circn{3}). The LLM can learn to handle such cuts by training on them~\citep{bavarian2022efficient}, but this comes at a cost: the prefix and middle are then tokenized separately, so the LLM is trained on non-canonical tokenizations. It thus learns to spread probability across different tokenizations of the same text, and the likelihood of the canonical tokenization no longer reflects the likelihood of the text~\citep[see][]{vieira2025language}. If the cuts instead fall on pre-token boundaries, where the original tokenizer places a token boundary anyway, the prefix and middle form the canonical tokenization of a contiguous span, and FIM training reduces to ordinary language modelling with the suffix as additional context. We therefore train the LLM only on such cuts, and test whether changing the tokenizer can alleviate the PBP instead. To this end, we transform examples from the Educational-Instruct subset of the OpenCoder data~\citep{huang-etal-2025-opencoder} into FIM examples, half with both cuts on pre-token boundaries and half with cuts at arbitrary characters, as at evaluation. In both the fixed and the learned setting, the LLM and the hypernetwork are trained only on the pre-token-aligned half, and the reward is computed only on the arbitrary half. The two settings thus train the LLM on the same data, and only the tokenizer is exposed to the PBP.

\paragraph{Results.} Table~\ref{tab:results} shows the results, comparing runs with fixed tokenizer (conventional fine-tuning) with end-to-end training of the tokenizer and the LLM. As an additional baseline, we report results from applying our end-to-end training procedure \textit{with zero reward for the tokenizer} (i.e., just sampling different tokenizers around the reference) to isolate the impact of hill-climbing on the reward over training from the impact of sampling tokenizers around the reference tokenizer.

The end-to-end trained runs significantly outperform both baselines in 6/8 cases, with no significant difference on Llama-3.2-1B long context and a small drop on Qwen3-1.7B maths (where Qwen3's original tokenizer already splits digits individually; Appendix~\ref{ssec:dropin_limitations}), and learn interesting patterns: on character understanding, the tokenizer becomes near-byte-level early in training, presumably due to the importance of the contents of individual characters/bytes on this task. On the long context \oolongsynthnoise{} data, the tokenizer learns to increase compression of the Thai noise tokens throughout training, resulting in higher bytes per token overall (both models converge to 5.7 bytes/token, though Llama-3.2-1B starts higher at 5.5 vs.\ 4.7 for Qwen3-1.7B, leaving less room to gain). On maths, Llama-3.2-1B (whose original tokenizer groups digits into chunks of three) learns to split digits individually and gains $+8.6$ EM, whereas Qwen3-1.7B already uses single-digit tokenization and loses $2.2$ EM (similar to the no-reward baseline, $-1.9$ EM), suggesting the drop stems from tokenizer-sampling noise when the original tokenizer is already well suited to the task. On code, even sampling tokenizers around the reference without reward yields a substantial jump over fixed-tokenizer training ($+7.6$ pass@1 on Llama-3.2-1B and $+8.2$ on Qwen3-1.7B), since training the LLM under varied tokenizations acts as subword regularisation~\citep{kudo-2018-subword}, improving robustness to the non-canonical segmentations induced by arbitrary cuts at test time. Learning the tokenizer adds a further $+4.6$ and $+6.9$ pass@1 on top: in this case, the tokenizer learns to decrease its vocabulary size and compression, while remaining well above the byte level. A cut causes the PBP when it falls inside a token, so shorter tokens make this less frequent; a byte-level tokenizer would remove the PBP entirely, but would move the LLM far from its pretrained tokenization. The learned tokenizer strikes a trade-off between the two. In aggregate, these nontrivial changes to the tokenizer across tasks verify the effectiveness and expressivity of our learning procedure.

\subsection{Implicit Neural Tokenizers Can Subsume Manual Tokenizer Transfer}
\label{ssec:subsuming_tokenizer_transfer}

\begin{figure}
    \centering
    \includegraphics[width=\linewidth]{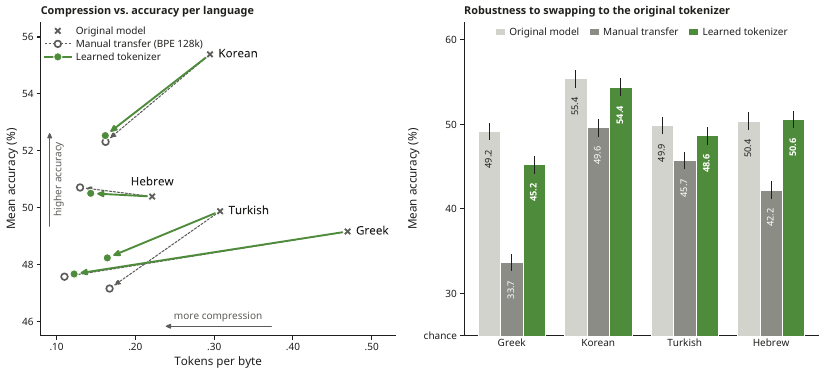}
    \caption{Tokenizer transfer of Qwen3-1.7B to Greek, Korean, Turkish and Hebrew. \textit{Left:} Compression (tokens per byte on held-out text) and accuracy (mean over Belebele, Global-MMLU and INCLUDE) of the original model, of manual tokenizer transfer to a purpose-trained BPE tokenizer with 128k vocab. size, and of end-to-end training of the LLM and the tokenizer with an INT; arrows lead from the original model to the two trained models. \textit{Right:} Accuracy of the original model, and of the trained models when the original tokenizer is swapped back in after training. Error bars in the right panel show standard error of the mean; in the left panel, it is approx.\ 1 point.}
    \label{fig:transfer}
\end{figure}

Tokenizer transfer has become an established methodology to achieve a better trade-off on the efficiency--capabilities Pareto front for any particular language or domain~\citep{tran2020english,minixhofer-etal-2022-wechsel,gee-etal-2022-fast,dobler-de-melo-2023-focus}. This consists of three steps: (i) obtaining a tokenizer for the target language, for example training a new tokenizer on a corpus of the language, (ii) initialising embeddings for the tokens in the new tokenizer using a heuristic~\citep{tran2020english,minixhofer-etal-2022-wechsel,dobler-de-melo-2023-focus} or a pre-trained hypernetwork~\citep{minixhofer2024zeroshot,minixhofer2025universal}, (iii) training the embeddings and (parts of) the LLM on a language corpus to let the LLM adapt to the new tokenizer and to the language.

INTs can replace this procedure with a single step where we train the LLM and the INT end-to-end by adjusting the reward to contain a term incentivising compression in addition to the language modelling loss,

\begin{equation*}
R'(\seq, \vocab) =
\underbrace{\log \frac{\Llm(\tauref, \vocabref)}{\Llm(\seq, \vocab)}}_{\text{language modelling}}
+ \lambda \underbrace{\log \frac{|\tauref|}{|\seq|}}_{\text{compression}}.
\end{equation*}

We can then train the LLM and the tokenizer end-to-end on the target domain with this combined reward to achieve potential improvements on the efficiency--capabilities Pareto front.

We test the suitability of INTs for this purpose by comparing them against manual tokenizer transfer for Greek, Turkish, Korean and Hebrew. We use FineWeb-2~\citep{penedo2025fineweb2pipelinescale} as the source of the training data and train a BPE tokenizer with 128k vocabulary size for every language on a sample of the corresponding FineWeb-2 set as the manual reference point.

\paragraph{Manual tokenizer transfer baseline.} For the baseline, we replace the original LLM tokenizer with the fixed 128k BPE tokenizer for the language and continue training on the language corpus, the typical tokenizer transfer procedure. However, we still use a hypernetwork as described in Appendix~\ref{appendix:ephn} to ensure the only difference between the fixed baseline and the learned run is the choice of tokenizers. This generally improves performance over training the embeddings directly.

\paragraph{Evaluation.} We evaluate on the Belebele~\citep{bandarkar-etal-2024-belebele}, Global-MMLU~\citep{singh-etal-2025-global} and INCLUDE~\citep{romanou2025include} benchmarks and measure compression as tokens per byte on held-out text of every language.

We compare the manual tokenizer transfer baseline to a setting where we train the LLM and the tokenizer end-to-end with the aforementioned reward with $\lambda = 2$ (chosen based on preliminary experiments), starting from the original tokenizer and without constraining the vocabulary size beyond the maximum of 262k tokens. We use Qwen3-1.7B for these runs, training with LoRA~\citep{hu2022lora} with $r =  64$. In both settings, instead of backpropagating $\Llm$, we train the LLM and the hypernetwork by pure distillation from the original model with its original tokenizer via Approximate Likelihood Matching~\citep[ALM;][]{minixhofer2025universal}, since this has been shown to better preserve the model's capabilities; full hyperparameters in Appendix~\ref{appendix:hparams}.

\paragraph{Results.} Figure~\ref{fig:transfer} (left) shows the language specialisation results. End-to-end training with an INT more than halves the average number of tokens per byte of the original tokenizer, coming close to manual tokenizer transfer without a separate language-specific tokenizer training step, and matches manual tokenizer transfer in accuracy (49.7 vs.\ 49.4 on average). We also evaluate both trained models with the original Qwen3 tokenizer swapped back in (Figure~\ref{fig:transfer}, right). The end-to-end trained model largely retains its accuracy, whereas the model trained with manual tokenizer transfer loses 8 points on average relative to the original model, and up to 15 points on Greek. This is likely the case since end-to-end training starts from the original tokenizer and moves away from it gradually, exposing the model to a range of tokenizations along the way, whereas manual tokenizer transfer immediately replaces the original tokenizer with a single target tokenizer.

\section{Related Work}
\label{sec:related}

\paragraph{Neural tokenizers.} Neural tokenizers are tokenizers where $\vocab$ or $T$ are parametrised by a neural network. They can be grouped into having a \textit{static vocabulary}, like subword tokenizers, or a \textit{dynamic vocabulary}. In the static vocabulary case, Factorizer~\citep{samuel-ovrelid-2023-tokenization} and GQ-VAE~\citep{datta2025gqvaegatedquantizedvae} use vector quantisation~\citep{gray1984vector} to learn a vocabulary of a fixed size via a reconstruction objective. In Factorizer, the tokenization function is given by the shortest path through token space for the given string, where path scores are derived from the vocabulary neural network likelihoods. In GQ-VAE, the neural network directly acts as the tokenization function. In the dynamic vocabulary case, no fixed vocabulary exists. Instead, for an input string $\str$, a neural network (typically called the \textit{boundary predictor}) predicts a sequence $\bm{b} \in \{0,1\}^{|\str|}$ marking the last byte of every token, and the tokens are the byte spans between consecutive boundaries. The realised vocabulary thus arises from the boundaries and depends on the input string. This is the structure of latent tokenization language models (LTLMs) such as DTP~\citep{nawrot-etal-2023-efficient}, BLT~\citep{pagnoni-etal-2025-byte}, H-Net~\citep{hwang2026dynamic} and Bolmo~\citep{minixhofer2026bolmobyteifyinggenerationlanguage}, which consist of a \textit{local encoder} over bytes, a boundary predictor, a \textit{global model} over \textit{patches} (the byte spans between consecutive boundaries), and a \textit{local decoder} that converts the contextualised patch representations back to the byte level and predicts the next byte. The arguably biggest problem with current LTLMs is efficient inference: although they can achieve competitive tokens-per-second at a batch size of 1~\citep{minixhofer2026bolmobyteifyinggenerationlanguage}, achieving competitive speeds at larger batch sizes is highly nontrivial due to the two concurrently generated sequences (bytes and latent tokens) for every item in the batch; if we, for example, decide to batch the local encoder and local decoder invocations (generating the byte sequence), there is a variable number of passes through the global model (generating the latent token sequence) that we need per step (and the other way around if we batch the global model invocations). The current serving stack would need substantial adjustments to solve this problem, and it is possible that there are also still changes to the LTLM architecture and serving hardware that would be necessary to serve them efficiently. Beyond efficient inference, there is also still uncertainty about the scaling behaviour and general task performance of LTLMs~\citep{minixhofer2026bolmobyteifyinggenerationlanguage,pagnoni-etal-2025-byte}. Although we believe LTLMs are promising, we aim to reveal a different route: while INTs also make the tokenizer a neural module, they do so while retaining a static vocabulary, which completely retains the serving efficiency of subword LLMs, and is likely to also retain its scaling and capability properties since the LLM backbone remains unchanged. In contrast to prior neural tokenizers with static vocabularies, INTs are designed to be trained with supervision from existing tokenizers on the vocabulary and the tokenization function, allowing the creation of a prior based on existing (non-neural) subword tokenizers.

\paragraph{Learning tokenization end-to-end.} Tokenization has long been seen as a `hacky' external preprocessing step in neural networks which can otherwise do largely without manually engineered priors. Naturally, a substantial amount of research aims to learn tokenization end-to-end through a language modelling objective over bytes, typically using a dynamic vocabulary. Here, the main difficulty is learning the sequence of discrete boundaries $\bm{b}$ end-to-end. To this end, MANTa~\citep{godey-etal-2022-manta} uses a differentiable sliding-window boundary predictor to softly pool byte representations into dynamic blocks, and DTP~\citep{nawrot-etal-2023-efficient} uses stochastic reparametrisation via Gumbel-Sigmoid~\citep{jang2017categorical,maddison2017the} to backpropagate through the boundary predictor. H-Net~\citep{hwang2026dynamic} incorporates continuous boundary scores into a differentiable smoothing module, allowing gradients to propagate to the boundary predictor parameters. \citet{dauncey2026you} use the policy gradient~\citep{williams1992simple} to learn boundaries via RL. Compared to LTLMs, static vocabularies permit a simpler architecture (no local encoder or local decoder), have proven scalability to large parameter counts~\citep{deepseek2024v3,kimi2025k2} and are viable to serve efficiently, whereas it is still highly unclear whether the same is possible for LTLMs. However, there is little research on learning static vocabularies end-to-end. Presumably, this is the case since it is a substantially harder problem: while it suffices to learn the tokenization function in the dynamic vocabulary case since the vocabulary arises from it, learning a static vocabulary end-to-end appears to require learning an explicit representation of both the tokenization function and the vocabulary, where the latter has a phenomenally large space of possibilities. For example, for a string $\str$ with $|\str| = 10000$, there are around $10^{3010}$ possible tokenizations, while even for a static vocabulary of modest size ($|\vocab| = 32000$ with $|\tok| \leq 4$) there are around $10^{178039}$ possibilities.\footnote{There are $2^{10000-1} = 1.0 \times 10^{3010}$ possible boundary assignments in this example (since the last boundary is forced to one), and $\binom{256 + 256^2 + 256^3 + 256^4}{32000} = 1.07 \times 10^{178039}$ possible vocabularies.} Prior work therefore avoids learning the vocabulary itself: \citet{hiraoka-etal-2021-joint} jointly optimise a Unigram tokenization function alongside a downstream model while keeping the vocabulary fixed, and \citet{ding2025you} restrict the search space to selecting among a small set of pre-defined tokenizers (in practice, 13 different tokenizers). INTs instead explore end-to-end learning of both the vocabulary and the tokenization function in the space between the 13 possibilities of prior work and the ${>}10^{100000}$ possibilities of naive enumeration (Section~\ref{ssec:e2e}).

\paragraph{Tokenizer transfer.} Changing the tokenizer of a pretrained LLM requires new embeddings for the tokens of the new vocabulary. These are typically initialised heuristically~\citep{tran2020english,minixhofer-etal-2022-wechsel,dobler-de-melo-2023-focus,gee-etal-2022-fast} before continued training on the target domain, or predicted by a hypernetwork, which can enable Zero-Shot Tokenizer Transfer~\citep{minixhofer2024zeroshot,minixhofer2025universal}. These methods take the new tokenizer as given. We use a hypernetwork to let the LLM handle the changing vocabularies of an INT, which allows learning the new tokenizer itself alongside the LLM (Section~\ref{ssec:subsuming_tokenizer_transfer}).

\section{Conclusion}
\label{sec:conclusion}

We have introduced Implicit Neural Tokenizers (INTs), neural surrogates for subword tokenizers. INTs let us train the tokenizer of standard subword-level LLMs end-to-end by acting as a neural trainable drop-in replacement for conventional (non-neural) subword tokenizers. End-to-end training of the tokenizer and the LLM improves performance across coding, maths, long context and character understanding tasks when the original tokenizer is poorly suited to the task. It can also enable improvements on the efficiency--capabilities Pareto front by training the tokenizer and the LLM with a joint language modelling and compression reward. As such, INTs provide an alternative to LTLMs to create fully neural, end-to-end trainable systems from bytes to bytes.

\paragraph{Limitations \& future directions.} INTs in their current form provide the first investigation into expressively learning subword tokenizers end-to-end. Naturally, this leads to limitations and, in our view, opens a range of options to improve and leverage INTs in future work. We train on relatively few tokens (up to approx. 1B), and on tasks which are designed specifically to exhibit difficulty differences depending on the tokenization (Section~\ref{ssec:e2e_results}); future work could investigate larger-scale training regimes and pretraining models with INTs. We also apply INTs exclusively to text, although we believe they may also benefit other modalities where a heterogeneous landscape of external tokenizers is the status quo (e.g., audio). Furthermore, there are opportunities to improve the INT backbone and the way it is connected to the LLM: in particular, the INT prior could likely be made more expressive (e.g., by moving from a fixed set of $\Nref{}$ reference subword tokenizers to an unbounded set) and the tokenizer in the INT LLM could be trained with denser rewards instead of a single language modelling loss scalar per sequence. Finally, we also believe that the unified representation of subword tokenizers that INTs provide could aid methods interacting with the currently highly heterogeneous tokenizer ecosystem; this includes for example cross-tokenizer distillation and tokenizer transfer methods.

\subsubsection*{Acknowledgements}

We thank Philip Whittington and Monica Sekoyan for helpful feedback on a draft of this work. This work has been supported by the UK EPSRC grant \verb|EP/T02450X/1| and by the ERC Starting Grant AToM-FM awarded to EMP (grant agreement 101222956). Research supported with Cloud TPUs from Google's TPU Research Cloud (TRC). Omer Goldman was supported by the Blavatnik Family Foundation.

\bibliography{iclr2027_conference}

\begin{thebibliography}{81}
\providecommand{\natexlab}[1]{#1}
\providecommand{\url}[1]{\texttt{#1}}
\expandafter\ifx\csname urlstyle\endcsname\relax
  \providecommand{\doi}[1]{doi: #1}\else
  \providecommand{\doi}{doi: \begingroup \urlstyle{rm}\Url}\fi

\bibitem[Ahia et~al.(2023)Ahia, Kumar, Gonen, Kasai, Mortensen, Smith, and
  Tsvetkov]{ahia-etal-2023-languages}
Orevaoghene Ahia, Sachin Kumar, Hila Gonen, Jungo Kasai, David Mortensen, Noah
  Smith, and Yulia Tsvetkov.
\newblock Do all languages cost the same? {T}okenization in the era of
  commercial language models.
\newblock In Houda Bouamor, Juan Pino, and Kalika Bali (eds.),
  \emph{Proceedings of the 2023 Conference on Empirical Methods in Natural
  Language Processing}, pp.\  9904--9923, Singapore, December 2023. Association
  for Computational Linguistics.
\newblock \doi{10.18653/v1/2023.emnlp-main.614}.
\newblock URL \url{https://aclanthology.org/2023.emnlp-main.614/}.

\bibitem[Bandarkar et~al.(2024)Bandarkar, Liang, Muller, Artetxe, Shukla, Husa,
  Goyal, Krishnan, Zettlemoyer, and Khabsa]{bandarkar-etal-2024-belebele}
Lucas Bandarkar, Davis Liang, Benjamin Muller, Mikel Artetxe, Satya~Narayan
  Shukla, Donald Husa, Naman Goyal, Abhinandan Krishnan, Luke Zettlemoyer, and
  Madian Khabsa.
\newblock The {B}elebele benchmark: a parallel reading comprehension dataset in
  122 language variants.
\newblock In Lun-Wei Ku, Andre Martins, and Vivek Srikumar (eds.),
  \emph{Proceedings of the 62nd Annual Meeting of the {A}ssociation for
  {C}omputational {L}inguistics (Volume 1: Long Papers)}, pp.\  749--775,
  Bangkok, Thailand, August 2024. Association for Computational Linguistics.
\newblock \doi{10.18653/v1/2024.acl-long.44}.
\newblock URL \url{https://aclanthology.org/2024.acl-long.44/}.

\bibitem[Bavarian et~al.(2022)Bavarian, Jun, Tezak, Schulman, McLeavey, Tworek,
  and Chen]{bavarian2022efficient}
Mohammad Bavarian, Heewoo Jun, Nikolas Tezak, John Schulman, Christine
  McLeavey, Jerry Tworek, and Mark Chen.
\newblock Efficient training of language models to fill in the middle.
\newblock \emph{arXiv preprint arXiv:2207.14255}, 2022.

\bibitem[Berglund \& van~der Merwe(2023)Berglund and van~der
  Merwe]{berglund2023formalizing}
Martin Berglund and Brink van~der Merwe.
\newblock Formalizing {BPE} tokenization.
\newblock In \emph{Proceedings of the 13th International Workshop on
  Non-Classical Models of Automata and Applications (NCMA 2023)}, volume 388 of
  \emph{Electronic Proceedings in Theoretical Computer Science}, pp.\  16--27,
  2023.
\newblock \doi{10.4204/EPTCS.388.4}.

\bibitem[Bertsch et~al.(2026)Bertsch, Pratapa, Mitamura, Neubig, and
  Gormley]{bertsch2026oolong}
Amanda Bertsch, Adithya Pratapa, Teruko Mitamura, Graham Neubig, and Matthew~R.
  Gormley.
\newblock Oolong: Evaluating long context reasoning and aggregation
  capabilities.
\newblock In \emph{Third Conference on Language Modeling}, 2026.
\newblock URL \url{https://openreview.net/forum?id=HmhG2Hl8G8}.

\bibitem[Chang et~al.(2026)Chang, Arnett, Tu, and
  Bergen]{chang-etal-2026-goldfish}
Tyler~A. Chang, Catherine Arnett, Zhuowen Tu, and Benjamin~K. Bergen.
\newblock Goldfish: Monolingual language models for 350 languages.
\newblock In \emph{Proceedings of the 15th Language Resources and Evaluation
  Conference (LREC)}, 2026.
\newblock URL \url{https://www.arxiv.org/abs/2408.10441}.

\bibitem[Cheng et~al.(2026)Cheng, Zeng, Dai, Chen, Wang, Xie, Huang, Yu, Hao,
  Zhang, Li, Zhang, Zhao, and Liang]{cheng-etal-2026-conditional}
Xin Cheng, Wangding Zeng, Damai Dai, Qinyu Chen, Bingxuan Wang, Zhenda Xie,
  Kezhao Huang, Xingkai Yu, Zhewen Hao, Han Zhang, Yu-Kun Li, Huishuai Zhang,
  Dongyan Zhao, and Wenfeng Liang.
\newblock Conditional memory via scalable lookup: A new axis of sparsity for
  large language models.
\newblock In Maria Liakata, Viviane~P. Moreira, Jiajun Zhang, and David Jurgens
  (eds.), \emph{Proceedings of the 64th Annual Meeting of the {A}ssociation for
  {C}omputational {L}inguistics (Volume 1: Long Papers)}, pp.\  4968--4990, San
  Diego, California, United States, July 2026. Association for Computational
  Linguistics.
\newblock ISBN 979-8-89176-390-6.
\newblock \doi{10.18653/v1/2026.acl-long.226}.
\newblock URL \url{https://aclanthology.org/2026.acl-long.226/}.

\bibitem[Cho et~al.(2014)Cho, Van~Merri{\"e}nboer, Gul{\c{c}}ehre, Bahdanau,
  Bougares, Schwenk, and Bengio]{cho2014learning}
Kyunghyun Cho, Bart Van~Merri{\"e}nboer, {\c{C}}a{\u{g}}lar Gul{\c{c}}ehre,
  Dzmitry Bahdanau, Fethi Bougares, Holger Schwenk, and Yoshua Bengio.
\newblock Learning phrase representations using {RNN} encoder--decoder for
  statistical machine translation.
\newblock In \emph{Proceedings of the 2014 Conference on Empirical Methods in
  Natural Language Processing (EMNLP)}, pp.\  1724--1734, 2014.

\bibitem[Clark et~al.(2022)Clark, Garrette, Turc, and
  Wieting]{clark-etal-2022-canine}
Jonathan~H. Clark, Dan Garrette, Iulia Turc, and John Wieting.
\newblock Canine: Pre-training an efficient tokenization-free encoder for
  language representation.
\newblock \emph{Transactions of the Association for Computational Linguistics},
  10:\penalty0 73--91, 2022.
\newblock \doi{10.1162/tacl_a_00448}.
\newblock URL \url{https://aclanthology.org/2022.tacl-1.5/}.

\bibitem[Cobbe et~al.(2021)Cobbe, Kosaraju, Bavarian, Chen, Jun, Kaiser,
  Plappert, Tworek, Hilton, Nakano, Hesse, and Schulman]{cobbe2021gsm8k}
Karl Cobbe, Vineet Kosaraju, Mohammad Bavarian, Mark Chen, Heewoo Jun, Lukasz
  Kaiser, Matthias Plappert, Jerry Tworek, Jacob Hilton, Reiichiro Nakano,
  Christopher Hesse, and John Schulman.
\newblock Training verifiers to solve math word problems.
\newblock \emph{arXiv preprint arXiv:2110.14168}, 2021.

\bibitem[Conneau et~al.(2020)Conneau, Khandelwal, Goyal, Chaudhary, Wenzek,
  Guzm{\'a}n, Grave, Ott, Zettlemoyer, and
  Stoyanov]{conneau-etal-2020-unsupervised}
Alexis Conneau, Kartikay Khandelwal, Naman Goyal, Vishrav Chaudhary, Guillaume
  Wenzek, Francisco Guzm{\'a}n, Edouard Grave, Myle Ott, Luke Zettlemoyer, and
  Veselin Stoyanov.
\newblock Unsupervised cross-lingual representation learning at scale.
\newblock In Dan Jurafsky, Joyce Chai, Natalie Schluter, and Joel Tetreault
  (eds.), \emph{Proceedings of the 58th Annual Meeting of the Association for
  Computational Linguistics}, pp.\  8440--8451, Online, July 2020. Association
  for Computational Linguistics.
\newblock \doi{10.18653/v1/2020.acl-main.747}.
\newblock URL \url{https://aclanthology.org/2020.acl-main.747/}.

\bibitem[Datta et~al.(2025)Datta, Huang, Kakade, and
  Brandfonbrener]{datta2025gqvaegatedquantizedvae}
Theo Datta, Kayla Huang, Sham Kakade, and David Brandfonbrener.
\newblock {GQ-VAE}: {A} gated quantized {VAE} for learning variable length
  tokens, 2025.
\newblock URL \url{https://arxiv.org/abs/2512.21913}.

\bibitem[Dauncey \& Wattenhofer(2026)Dauncey and Wattenhofer]{dauncey2026you}
Sam Dauncey and Roger Wattenhofer.
\newblock You can learn tokenization end-to-end with reinforcement learning.
\newblock In \emph{Forty-third International Conference on Machine Learning},
  2026.
\newblock URL \url{https://openreview.net/forum?id=0rXBwsTWDB}.

\bibitem[De et~al.(2024)De, Smith, Fernando, Botev, Cristian-Muraru, Gu,
  Haroun, Berrada, Chen, Srinivasan, Desjardins, Doucet, Budden, Teh, Pascanu,
  De~Freitas, and Gulcehre]{de2024griffin}
Soham De, Samuel~L. Smith, Anushan Fernando, Aleksandar Botev, George
  Cristian-Muraru, Albert Gu, Ruba Haroun, Leonard Berrada, Yutian Chen,
  Srivatsan Srinivasan, Guillaume Desjardins, Arnaud Doucet, David Budden,
  Yee~Whye Teh, Razvan Pascanu, Nando De~Freitas, and Caglar Gulcehre.
\newblock Griffin: Mixing gated linear recurrences with local attention for
  efficient language models.
\newblock \emph{arXiv preprint arXiv:2402.19427}, 2024.

\bibitem[{DeepSeek-AI}(2024)]{deepseek2024v3}
{DeepSeek-AI}.
\newblock {DeepSeek-V3} technical report, 2024.
\newblock URL \url{https://arxiv.org/abs/2412.19437}.

\bibitem[Devlin et~al.(2019)Devlin, Chang, Lee, and
  Toutanova]{devlin-etal-2019-bert}
Jacob Devlin, Ming-Wei Chang, Kenton Lee, and Kristina Toutanova.
\newblock {BERT}: Pre-training of deep bidirectional transformers for language
  understanding.
\newblock In Jill Burstein, Christy Doran, and Thamar Solorio (eds.),
  \emph{Proceedings of the 2019 Conference of the North {A}merican Chapter of
  the Association for Computational Linguistics: Human Language Technologies,
  Volume 1 (Long and Short Papers)}, pp.\  4171--4186, Minneapolis, Minnesota,
  June 2019. Association for Computational Linguistics.
\newblock \doi{10.18653/v1/N19-1423}.
\newblock URL \url{https://aclanthology.org/N19-1423/}.

\bibitem[Ding et~al.(2025)Ding, McLeish, Meidani, Melnyk, Nguyen, Bruss, and
  Huang]{ding2025you}
Mucong Ding, Sean~Michael McLeish, Kazem Meidani, Igor Melnyk, Nam~H Nguyen,
  C.~Bayan Bruss, and Furong Huang.
\newblock You only train once: Efficient tokenizer selection for arithmetic in
  language models.
\newblock In \emph{Tokenization Workshop}, 2025.
\newblock URL \url{https://openreview.net/forum?id=syvdPYbdTI}.

\bibitem[Dobler \& de~Melo(2023)Dobler and de~Melo]{dobler-de-melo-2023-focus}
Konstantin Dobler and Gerard de~Melo.
\newblock {FOCUS}: Effective embedding initialization for monolingual
  specialization of multilingual models.
\newblock In Houda Bouamor, Juan Pino, and Kalika Bali (eds.),
  \emph{Proceedings of the 2023 Conference on Empirical Methods in Natural
  Language Processing}, pp.\  13440--13454, Singapore, December 2023.
  Association for Computational Linguistics.
\newblock \doi{10.18653/v1/2023.emnlp-main.829}.
\newblock URL \url{https://aclanthology.org/2023.emnlp-main.829/}.

\bibitem[Dozat(2016)]{dozat2016incorporating}
Timothy Dozat.
\newblock Incorporating {N}esterov momentum into {A}dam.
\newblock In \emph{International Conference on Learning Representations
  Workshop}, 2016.

\bibitem[Edman et~al.(2024)Edman, Schmid, and Fraser]{edman-etal-2024-cute}
Lukas Edman, Helmut Schmid, and Alexander Fraser.
\newblock {CUTE}: Measuring {LLM}s' understanding of their tokens.
\newblock In Yaser Al-Onaizan, Mohit Bansal, and Yun-Nung Chen (eds.),
  \emph{Proceedings of the 2024 Conference on Empirical Methods in Natural
  Language Processing}, pp.\  3017--3026, Miami, Florida, USA, November 2024.
  Association for Computational Linguistics.
\newblock \doi{10.18653/v1/2024.emnlp-main.177}.
\newblock URL \url{https://aclanthology.org/2024.emnlp-main.177/}.

\bibitem[Firoiu et~al.(1998)Firoiu, Oates, and Cohen]{firoiu1998learning}
Laura Firoiu, Tim Oates, and Paul~R. Cohen.
\newblock Learning a deterministic finite automaton with a recurrent neural
  network.
\newblock In Vasant Honavar and Giora Slutzki (eds.), \emph{Grammatical
  Inference (ICGI 1998)}, volume 1433 of \emph{Lecture Notes in Computer
  Science}, pp.\  90--101. Springer, 1998.
\newblock \doi{10.1007/BFb0054067}.

\bibitem[Gao et~al.(2022)Gao, Madaan, Zhou, Alon, Liu, Yang, Callan, and
  Neubig]{gao2022pal}
Luyu Gao, Aman Madaan, Shuyan Zhou, Uri Alon, Pengfei Liu, Yiming Yang, Jamie
  Callan, and Graham Neubig.
\newblock {PAL}: Program-aided language models.
\newblock \emph{arXiv preprint arXiv:2211.10435}, 2022.

\bibitem[Gee et~al.(2022)Gee, Zugarini, Rigutini, and
  Torroni]{gee-etal-2022-fast}
Leonidas Gee, Andrea Zugarini, Leonardo Rigutini, and Paolo Torroni.
\newblock Fast vocabulary transfer for language model compression.
\newblock In Yunyao Li and Angeliki Lazaridou (eds.), \emph{Proceedings of the
  2022 Conference on Empirical Methods in Natural Language Processing: Industry
  Track}, pp.\  409--416, Abu Dhabi, UAE, December 2022. Association for
  Computational Linguistics.
\newblock \doi{10.18653/v1/2022.emnlp-industry.41}.
\newblock URL \url{https://aclanthology.org/2022.emnlp-industry.41/}.

\bibitem[Geng et~al.(2025)Geng, Ranchin, Yao, Peyrard, Wendler, Gastpar, and
  West]{geng2025zipzip}
Saibo Geng, Nathan Ranchin, Yunzhen Yao, Maxime Peyrard, Chris Wendler, Michael
  Gastpar, and Robert West.
\newblock zip2zip: Inference-time adaptive vocabularies for language models via
  token compression.
\newblock In \emph{Tokenization Workshop}, 2025.
\newblock URL \url{https://openreview.net/forum?id=Jzpjg2hrha}.

\bibitem[Geng et~al.(2026)Geng, Gentilini, Ma, Ranchin, Yao, and
  West]{geng2026zip2zipinferencetimetokencompression}
Saibo Geng, Andrea Gentilini, Xinxian Ma, Nathan Ranchin, Yunzhen Yao, and
  Robert West.
\newblock zip2zip++: Towards inference-time token compression with minimal
  quality loss, 2026.
\newblock URL \url{https://arxiv.org/abs/2610.13605}.

\bibitem[Gers \& Schmidhuber(2001)Gers and Schmidhuber]{gers2001lstm}
Felix~A Gers and J{\"u}rgen Schmidhuber.
\newblock {LSTM} recurrent networks learn simple context-free and
  context-sensitive languages.
\newblock \emph{IEEE Transactions on Neural Networks}, 12\penalty0
  (6):\penalty0 1333--1340, 2001.

\bibitem[Glasmachers et~al.(2010)Glasmachers, Schaul, Yi, Wierstra, and
  Schmidhuber]{glasmachers2010exponential}
Tobias Glasmachers, Tom Schaul, Sun Yi, Daan Wierstra, and J{\"u}rgen
  Schmidhuber.
\newblock Exponential natural evolution strategies.
\newblock In \emph{Proceedings of the 12th Annual Conference on Genetic and
  Evolutionary Computation}, pp.\  393--400, 2010.

\bibitem[Godey et~al.(2022)Godey, Castagn{\'e}, de~la Clergerie, and
  Sagot]{godey-etal-2022-manta}
Nathan Godey, Roman Castagn{\'e}, {\'E}ric de~la Clergerie, and Beno{\^\i}t
  Sagot.
\newblock {MANT}a: Efficient gradient-based tokenization for end-to-end robust
  language modeling.
\newblock In \emph{Findings of the Association for Computational Linguistics:
  EMNLP 2022}, pp.\  2859--2870, Abu Dhabi, United Arab Emirates, December
  2022. Association for Computational Linguistics.
\newblock URL \url{https://aclanthology.org/2022.findings-emnlp.207}.

\bibitem[Gray(1984)]{gray1984vector}
Robert Gray.
\newblock Vector quantization.
\newblock \emph{{IEEE} {ASSP} Magazine}, 1\penalty0 (2):\penalty0 4--29, 1984.

\bibitem[Hansen \& Ostermeier(2001)Hansen and Ostermeier]{hansen2001completely}
Nikolaus Hansen and Andreas Ostermeier.
\newblock Completely derandomized self-adaptation in evolution strategies.
\newblock \emph{Evolutionary Computation}, 9\penalty0 (2):\penalty0 159--195,
  2001.

\bibitem[Hayase et~al.(2025)Hayase, Liu, Smith, and
  Oh]{hayase2025samplinglanguagemodelbyte}
Jonathan Hayase, Alisa Liu, Noah~A. Smith, and Sewoong Oh.
\newblock Sampling from your language model one byte at a time, 2025.
\newblock URL \url{https://arxiv.org/abs/2506.14123}.

\bibitem[Hiraoka et~al.(2021)Hiraoka, Takase, Uchiumi, Keyaki, and
  Okazaki]{hiraoka-etal-2021-joint}
Tatsuya Hiraoka, Sho Takase, Kei Uchiumi, Atsushi Keyaki, and Naoaki Okazaki.
\newblock Joint optimization of tokenization and downstream model.
\newblock In Chengqing Zong, Fei Xia, Wenjie Li, and Roberto Navigli (eds.),
  \emph{Findings of the Association for Computational Linguistics: ACL-IJCNLP
  2021}, pp.\  244--255, Online, August 2021. Association for Computational
  Linguistics.
\newblock \doi{10.18653/v1/2021.findings-acl.21}.
\newblock URL \url{https://aclanthology.org/2021.findings-acl.21/}.

\bibitem[Hu et~al.(2022)Hu, Shen, Wallis, Allen-Zhu, Li, Wang, Wang, and
  Chen]{hu2022lora}
Edward~J Hu, Yelong Shen, Phillip Wallis, Zeyuan Allen-Zhu, Yuanzhi Li, Shean
  Wang, Lu~Wang, and Weizhu Chen.
\newblock Lo{RA}: Low-rank adaptation of large language models.
\newblock In \emph{International Conference on Learning Representations}, 2022.
\newblock URL \url{https://openreview.net/forum?id=nZeVKeeFYf9}.

\bibitem[Huang et~al.(2025)Huang, Cheng, Liu, Xu, Hao, Song, Xu, Yang, Liu,
  Zhang, Chai, Yuan, Luo, Wang, Fan, Zhu, Zhang, Gao, Fu, Liu, Li, Zhang, Qi,
  Yinghui, Chu, and Wang]{huang-etal-2025-opencoder}
Siming Huang, Tianhao Cheng, Jason~Klein Liu, Weidi Xu, Jiaran Hao, Liuyihan
  Song, Yang Xu, Jian Yang, Jiaheng Liu, Chenchen Zhang, Linzheng Chai, Ruifeng
  Yuan, Xianzhen Luo, Qiufeng Wang, YuanTao Fan, Qingfu Zhu, Zhaoxiang Zhang,
  Yang Gao, Jie Fu, Qian Liu, Houyi Li, Ge~Zhang, Yuan Qi, Xu~Yinghui, Wei Chu,
  and Zili Wang.
\newblock {O}pen{C}oder: The open cookbook for top-tier code large language
  models.
\newblock In Wanxiang Che, Joyce Nabende, Ekaterina Shutova, and Mohammad~Taher
  Pilehvar (eds.), \emph{Proceedings of the 63rd Annual Meeting of the
  {A}ssociation for {C}omputational {L}inguistics (Volume 1: Long Papers)},
  pp.\  33167--33193, Vienna, Austria, July 2025. Association for Computational
  Linguistics.
\newblock ISBN 979-8-89176-251-0.
\newblock \doi{10.18653/v1/2025.acl-long.1591}.
\newblock URL \url{https://aclanthology.org/2025.acl-long.1591/}.

\bibitem[Hwang et~al.(2026)Hwang, Wang, and Gu]{hwang2026dynamic}
Sukjun Hwang, Brandon Wang, and Albert Gu.
\newblock Dynamic chunking for end-to-end hierarchical sequence modeling.
\newblock In \emph{The Fourteenth International Conference on Learning
  Representations}, 2026.
\newblock URL \url{https://openreview.net/forum?id=ZbfLR9NbNF}.

\bibitem[Jang et~al.(2017)Jang, Gu, and Poole]{jang2017categorical}
Eric Jang, Shixiang Gu, and Ben Poole.
\newblock Categorical reparameterization with {G}umbel-softmax.
\newblock In \emph{International Conference on Learning Representations}, 2017.
\newblock URL \url{https://openreview.net/forum?id=rkE3y85ee}.

\bibitem[Jiang \& Gong(2026)Jiang and
  Gong]{jiang2026incrementalbpetokenization}
Shenghu Jiang and Ruihao Gong.
\newblock Incremental {BPE} tokenization, 2026.
\newblock URL \url{https://arxiv.org/abs/2605.30813}.

\bibitem[Jordan et~al.(2024)Jordan, Jin, Boza, You, Cesista, Newhouse, and
  Bernstein]{jordan2024muon}
Keller Jordan, Yuchen Jin, Vlado Boza, Jiacheng You, Franz Cesista, Laker
  Newhouse, and Jeremy Bernstein.
\newblock Muon: An optimizer for hidden layers in neural networks, 2024.
\newblock URL \url{https://kellerjordan.github.io/posts/muon/}.

\bibitem[Kakade(2001)]{kakade2001natural}
Sham~M Kakade.
\newblock A natural policy gradient.
\newblock \emph{Advances in neural information processing systems}, 14, 2001.

\bibitem[{Kimi Team}(2025)]{kimi2025k2}
{Kimi Team}.
\newblock Kimi {K2}: Open agentic intelligence, 2025.
\newblock URL \url{https://arxiv.org/abs/2507.20534}.

\bibitem[Kingma \& Ba(2015)Kingma and Ba]{kingma2015adam}
Diederik~P. Kingma and Jimmy Ba.
\newblock Adam: A method for stochastic optimization.
\newblock In \emph{International Conference on Learning Representations}, 2015.

\bibitem[Kocetkov et~al.(2022)Kocetkov, Li, Ben~Allal, Li, Mou,
  Muñoz~Ferrandis, Jernite, Mitchell, Hughes, Wolf, Bahdanau, von Werra, and
  de~Vries]{Kocetkov2022TheStack}
Denis Kocetkov, Raymond Li, Loubna Ben~Allal, Jia Li, Chenghao Mou, Carlos
  Muñoz~Ferrandis, Yacine Jernite, Margaret Mitchell, Sean Hughes, Thomas
  Wolf, Dzmitry Bahdanau, Leandro von Werra, and Harm de~Vries.
\newblock {The Stack}: 3 {TB} of permissively licensed source code.
\newblock \emph{Preprint}, 2022.

\bibitem[Kudo(2018)]{kudo-2018-subword}
Taku Kudo.
\newblock Subword regularization: Improving neural network translation models
  with multiple subword candidates.
\newblock In Iryna Gurevych and Yusuke Miyao (eds.), \emph{Proceedings of the
  56th Annual Meeting of the Association for Computational Linguistics (Volume
  1: Long Papers)}, pp.\  66--75, Melbourne, Australia, July 2018. Association
  for Computational Linguistics.
\newblock \doi{10.18653/v1/P18-1007}.
\newblock URL \url{https://aclanthology.org/P18-1007/}.

\bibitem[Liu et~al.(2026)Liu, Zhang, Wang, Hu, Lyu, Sun, Yang, Wang, Li, Qian,
  Si, Sun, Li, Pei, Xie, and Cai]{liu2026scalingembeddingsoutperformsscaling}
Hong Liu, Jiaqi Zhang, Chao Wang, Xing Hu, Linkun Lyu, Jiaqi Sun, Xurui Yang,
  Bo~Wang, Fengcun Li, Yulei Qian, Lingtong Si, Yerui Sun, Rumei Li, Peng Pei,
  Yuchen Xie, and Xunliang Cai.
\newblock Scaling embeddings outperforms scaling experts in language models,
  2026.
\newblock URL \url{https://arxiv.org/abs/2601.21204}.

\bibitem[Liu et~al.(2025)Liu, Su, Yao, Jiang, Lai, Du, Qin, Xu, Lu, Yan, Chen,
  Zheng, Liu, Liu, Yin, He, Zhu, Wang, Wang, Dong, Zhang, Kang, Zhang, Xu,
  Zhang, Wu, Zhou, and Yang]{liu2025muon}
Jingyuan Liu, Jianlin Su, Xingcheng Yao, Zhejun Jiang, Guokun Lai, Yulun Du,
  Yidao Qin, Weixin Xu, Enzhe Lu, Junjie Yan, Yanru Chen, Huabin Zheng, Yibo
  Liu, Shaowei Liu, Bohong Yin, Weiran He, Han Zhu, Yuzhi Wang, Jianzhou Wang,
  Mengnan Dong, Zheng Zhang, Yongsheng Kang, Hao Zhang, Xinran Xu, Yutao Zhang,
  Yuxin Wu, Xinyu Zhou, and Zhilin Yang.
\newblock Muon is scalable for {LLM} training.
\newblock \emph{arXiv preprint arXiv:2502.16982}, 2025.

\bibitem[Maddison et~al.(2017)Maddison, Mnih, and Teh]{maddison2017the}
Chris~J. Maddison, Andriy Mnih, and Yee~Whye Teh.
\newblock The concrete distribution: A continuous relaxation of discrete random
  variables.
\newblock In \emph{International Conference on Learning Representations}, 2017.
\newblock URL \url{https://openreview.net/forum?id=S1jE5L5gl}.

\bibitem[Magnusson et~al.(2024)Magnusson, Bhagia, Hofmann, Soldaini, Jha,
  Tafjord, Schwenk, Walsh, Elazar, Lo, Groeneveld, Beltagy, Hajishirzi, Smith,
  Richardson, and Dodge]{paloma}
Ian Magnusson, Akshita Bhagia, Valentin Hofmann, Luca Soldaini, Ananya~Harsh
  Jha, Oyvind Tafjord, Dustin Schwenk, Evan Walsh, Yanai Elazar, Kyle Lo, Dirk
  Groeneveld, Iz~Beltagy, Hannaneh Hajishirzi, Noah~A. Smith, Kyle Richardson,
  and Jesse Dodge.
\newblock Paloma: A benchmark for evaluating language model fit.
\newblock In A.~Globerson, L.~Mackey, D.~Belgrave, A.~Fan, U.~Paquet,
  J.~Tomczak, and C.~Zhang (eds.), \emph{Advances in Neural Information
  Processing Systems}, volume~37, pp.\  64338--64376. Curran Associates, Inc.,
  2024.
\newblock \doi{10.52202/079017-2052}.
\newblock URL
  \url{https://proceedings.neurips.cc/paper_files/paper/2024/file/760b2d94398aa61468aa3bc11506d9ea-Paper-Datasets_and_Benchmarks_Track.pdf}.

\bibitem[Messmer et~al.(2025)Messmer, Sabolčec, and
  Jaggi]{messmer2025multilingdatacomp}
Bettina Messmer, Vinko Sabolčec, and Martin Jaggi.
\newblock Enhancing multilingual {LLM} pretraining with model-based data
  selection.
\newblock \emph{arXiv}, 2025.
\newblock URL \url{https://arxiv.org/abs/2502.10361}.

\bibitem[Mielke et~al.(2021)Mielke, Alyafeai, Salesky, Raffel, Dey, Gall{\'e},
  Raja, Si, Lee, Sagot, et~al.]{mielke2021between}
Sabrina~J Mielke, Zaid Alyafeai, Elizabeth Salesky, Colin Raffel, Manan Dey,
  Matthias Gall{\'e}, Arun Raja, Chenglei Si, Wilson~Y Lee, Beno{\^\i}t Sagot,
  et~al.
\newblock Between words and characters: A brief history of open-vocabulary
  modeling and tokenization in {NLP}.
\newblock \emph{arXiv preprint arXiv:2112.10508}, 2021.

\bibitem[Minixhofer et~al.(2022)Minixhofer, Paischer, and
  Rekabsaz]{minixhofer-etal-2022-wechsel}
Benjamin Minixhofer, Fabian Paischer, and Navid Rekabsaz.
\newblock {WECHSEL}: Effective initialization of subword embeddings for
  cross-lingual transfer of monolingual language models.
\newblock In Marine Carpuat, Marie-Catherine de~Marneffe, and Ivan~Vladimir
  Meza~Ruiz (eds.), \emph{Proceedings of the 2022 Conference of the North
  American Chapter of the Association for Computational Linguistics: Human
  Language Technologies}, pp.\  3992--4006, Seattle, United States, July 2022.
  Association for Computational Linguistics.
\newblock \doi{10.18653/v1/2022.naacl-main.293}.
\newblock URL \url{https://aclanthology.org/2022.naacl-main.293/}.

\bibitem[Minixhofer et~al.(2024)Minixhofer, Ponti, and
  Vuli{\'c}]{minixhofer2024zeroshot}
Benjamin Minixhofer, Edoardo Ponti, and Ivan Vuli{\'c}.
\newblock Zero-shot tokenizer transfer.
\newblock In \emph{The Thirty-eighth Annual Conference on Neural Information
  Processing Systems}, 2024.
\newblock URL \url{https://openreview.net/forum?id=RwBObRsIzC}.

\bibitem[Minixhofer et~al.(2025)Minixhofer, Vuli\'{c}, and
  Ponti]{minixhofer2025universal}
Benjamin Minixhofer, Ivan Vuli\'{c}, and Edoardo~Maria Ponti.
\newblock Universal cross-tokenizer distillation via approximate likelihood
  matching.
\newblock In D.~Belgrave, C.~Zhang, H.~Lin, R.~Pascanu, P.~Koniusz,
  M.~Ghassemi, and N.~Chen (eds.), \emph{Advances in Neural Information
  Processing Systems}, volume 38, Main Conference, pp.\  79297--79326. Curran
  Associates, Inc., 2025.
\newblock \doi{10.52202/085713-2653}.
\newblock URL
  \url{https://proceedings.neurips.cc/paper_files/paper/2025/file/720f9f5dc751eb56952ae4fee2398f73-Paper-Conference.pdf}.

\bibitem[Minixhofer et~al.(2026)Minixhofer, Murray, Limisiewicz, Korhonen,
  Zettlemoyer, Smith, Ponti, Soldaini, and
  Hofmann]{minixhofer2026bolmobyteifyinggenerationlanguage}
Benjamin Minixhofer, Tyler Murray, Tomasz Limisiewicz, Anna Korhonen, Luke
  Zettlemoyer, Noah~A. Smith, Edoardo~M. Ponti, Luca Soldaini, and Valentin
  Hofmann.
\newblock Retrofitting language models to operate over bytes.
\newblock \emph{Nature}, 2026.
\newblock \doi{10.1038/s41586-026-11111-4}.
\newblock URL \url{https://doi.org/10.1038/s41586-026-11111-4}.

\bibitem[Nawrot et~al.(2023)Nawrot, Chorowski, Lancucki, and
  Ponti]{nawrot-etal-2023-efficient}
Piotr Nawrot, Jan Chorowski, Adrian Lancucki, and Edoardo~Maria Ponti.
\newblock Efficient transformers with dynamic token pooling.
\newblock In Anna Rogers, Jordan Boyd-Graber, and Naoaki Okazaki (eds.),
  \emph{Proceedings of the 61st Annual Meeting of the Association for
  Computational Linguistics (Volume 1: Long Papers)}, pp.\  6403--6417,
  Toronto, Canada, July 2023. Association for Computational Linguistics.
\newblock \doi{10.18653/v1/2023.acl-long.353}.
\newblock URL \url{https://aclanthology.org/2023.acl-long.353/}.

\bibitem[Pagnoni et~al.(2025)Pagnoni, Pasunuru, Rodriguez, Nguyen, Muller, Li,
  Zhou, Yu, Weston, Zettlemoyer, Ghosh, Lewis, Holtzman, and
  Iyer]{pagnoni-etal-2025-byte}
Artidoro Pagnoni, Ramakanth Pasunuru, Pedro Rodriguez, John Nguyen, Benjamin
  Muller, Margaret Li, Chunting Zhou, Lili Yu, Jason~E Weston, Luke
  Zettlemoyer, Gargi Ghosh, Mike Lewis, Ari Holtzman, and Srini Iyer.
\newblock Byte latent transformer: Patches scale better than tokens.
\newblock In Wanxiang Che, Joyce Nabende, Ekaterina Shutova, and Mohammad~Taher
  Pilehvar (eds.), \emph{Proceedings of the 63rd Annual Meeting of the
  Association for Computational Linguistics (Volume 1: Long Papers)}, pp.\
  9238--9258, Vienna, Austria, July 2025. Association for Computational
  Linguistics.
\newblock ISBN 979-8-89176-251-0.
\newblock \doi{10.18653/v1/2025.acl-long.453}.
\newblock URL \url{https://aclanthology.org/2025.acl-long.453/}.

\bibitem[Penedo et~al.(2025)Penedo, Kydlíček, Sabolčec, Messmer, Foroutan,
  Kargaran, Raffel, Jaggi, Werra, and Wolf]{penedo2025fineweb2pipelinescale}
Guilherme Penedo, Hynek Kydlíček, Vinko Sabolčec, Bettina Messmer, Negar
  Foroutan, Amir~Hossein Kargaran, Colin Raffel, Martin Jaggi, Leandro~Von
  Werra, and Thomas Wolf.
\newblock {FineWeb2}: One pipeline to scale them all -- adapting pre-training
  data processing to every language, 2025.
\newblock URL \url{https://arxiv.org/abs/2506.20920}.

\bibitem[Phan et~al.(2025)Phan, Amos, Gat, Havasi, Muckley, and
  Ullrich]{phan2025exact}
Buu Phan, Brandon Amos, Itai Gat, Marton Havasi, Matthew~J. Muckley, and Karen
  Ullrich.
\newblock Exact byte-level probabilities from tokenized language models for
  {FIM}-tasks and model ensembles.
\newblock In \emph{The Thirteenth International Conference on Learning
  Representations}, 2025.
\newblock URL \url{https://openreview.net/forum?id=zGej22CBnS}.

\bibitem[Romanou et~al.(2025)Romanou, Foroutan, Sotnikova,
  et~al.]{romanou2025include}
Angelika Romanou, Negar Foroutan, Anna Sotnikova, et~al.
\newblock {INCLUDE}: Evaluating multilingual language understanding with
  regional knowledge.
\newblock In \emph{The Thirteenth International Conference on Learning
  Representations}, 2025.

\bibitem[Rumelhart et~al.(1986)Rumelhart, Hinton, and
  Williams]{rumelhart1986learning}
David~E Rumelhart, Geoffrey~E Hinton, and Ronald~J Williams.
\newblock Learning representations by back-propagating errors.
\newblock \emph{Nature}, 323\penalty0 (6088):\penalty0 533--536, 1986.

\bibitem[Rust et~al.(2021)Rust, Pfeiffer, Vuli{\'c}, Ruder, and
  Gurevych]{rust_how_2021}
Phillip Rust, Jonas Pfeiffer, Ivan Vuli{\'c}, Sebastian Ruder, and Iryna
  Gurevych.
\newblock How good is your tokenizer? {O}n the monolingual performance of
  multilingual language models.
\newblock In Chengqing Zong, Fei Xia, Wenjie Li, and Roberto Navigli (eds.),
  \emph{Proceedings of the 59th Annual Meeting of the Association for
  Computational Linguistics and the 11th International Joint Conference on
  Natural Language Processing (Volume 1: Long Papers)}, pp.\  3118--3135,
  Online, August 2021. Association for Computational Linguistics.
\newblock \doi{10.18653/v1/2021.acl-long.243}.
\newblock URL \url{https://aclanthology.org/2021.acl-long.243}.

\bibitem[Samuel \& {\O}vrelid(2023)Samuel and
  {\O}vrelid]{samuel-ovrelid-2023-tokenization}
David Samuel and Lilja {\O}vrelid.
\newblock Tokenization with factorized subword encoding.
\newblock In Anna Rogers, Jordan Boyd-Graber, and Naoaki Okazaki (eds.),
  \emph{Findings of the Association for Computational Linguistics: ACL 2023},
  pp.\  14143--14161, Toronto, Canada, July 2023. Association for Computational
  Linguistics.
\newblock \doi{10.18653/v1/2023.findings-acl.890}.
\newblock URL \url{https://aclanthology.org/2023.findings-acl.890/}.

\bibitem[Sanseviero \& Ballantyne(2025)Sanseviero and
  Ballantyne]{sanseviero2025gemma3n}
Omar Sanseviero and Ian Ballantyne.
\newblock Introducing {G}emma 3n: The developer guide.
\newblock Google Developers Blog, June 2025.
\newblock URL
  \url{https://developers.googleblog.com/en/introducing-gemma-3n-developer-guide/}.
\newblock Published 26 June 2025.

\bibitem[Scott(2002)]{scott2002bayesian}
Steven~L Scott.
\newblock Bayesian methods for {H}idden {M}arkov {M}odels: Recursive computing
  in the 21st century.
\newblock \emph{Journal of the American Statistical Association}, 97\penalty0
  (457):\penalty0 337--351, 2002.

\bibitem[Sennrich et~al.(2016)Sennrich, Haddow, and
  Birch]{sennrich-etal-2016-neural}
Rico Sennrich, Barry Haddow, and Alexandra Birch.
\newblock Neural machine translation of rare words with subword units.
\newblock In Katrin Erk and Noah~A. Smith (eds.), \emph{Proceedings of the 54th
  Annual Meeting of the Association for Computational Linguistics (Volume 1:
  Long Papers)}, pp.\  1715--1725, Berlin, Germany, August 2016. Association
  for Computational Linguistics.
\newblock \doi{10.18653/v1/P16-1162}.
\newblock URL \url{https://aclanthology.org/P16-1162/}.

\bibitem[Shao et~al.(2025)Shao, Meng, and Zhou]{shao2025beyond}
Chenze Shao, Fandong Meng, and Jie Zhou.
\newblock Beyond next token prediction: Patch-level training for large language
  models.
\newblock In \emph{The Thirteenth International Conference on Learning
  Representations}, 2025.
\newblock URL \url{https://openreview.net/forum?id=dDpB23VbVa}.

\bibitem[Shazeer(2020)]{shazeer2020glu}
Noam Shazeer.
\newblock {GLU} variants improve transformer.
\newblock \emph{arXiv preprint arXiv:2002.05202}, 2020.

\bibitem[Singh et~al.(2025)Singh, Romanou, Fourrier, Adelani, Ngui, Vila-Suero,
  Limkonchotiwat, Marchisio, Leong, Susanto, Ng, Longpre, Ruder, Ko, Bosselut,
  Oh, Martins, Choshen, Ippolito, Ferrante, Fadaee, Ermis, and
  Hooker]{singh-etal-2025-global}
Shivalika Singh, Angelika Romanou, Cl{\'e}mentine Fourrier, David~Ifeoluwa
  Adelani, Jian~Gang Ngui, Daniel Vila-Suero, Peerat Limkonchotiwat, Kelly
  Marchisio, Wei~Qi Leong, Yosephine Susanto, Raymond Ng, Shayne Longpre,
  Sebastian Ruder, Wei-Yin Ko, Antoine Bosselut, Alice Oh, Andre Martins,
  Leshem Choshen, Daphne Ippolito, Enzo Ferrante, Marzieh Fadaee, Beyza Ermis,
  and Sara Hooker.
\newblock Global {MMLU}: Understanding and addressing cultural and linguistic
  biases in multilingual evaluation.
\newblock In Wanxiang Che, Joyce Nabende, Ekaterina Shutova, and Mohammad~Taher
  Pilehvar (eds.), \emph{Proceedings of the 63rd Annual Meeting of the
  {A}ssociation for {C}omputational {L}inguistics (Volume 1: Long Papers)},
  pp.\  18761--18799, Vienna, Austria, July 2025. Association for Computational
  Linguistics.
\newblock ISBN 979-8-89176-251-0.
\newblock \doi{10.18653/v1/2025.acl-long.919}.
\newblock URL \url{https://aclanthology.org/2025.acl-long.919/}.

\bibitem[Sutton(2019)]{sutton2019bitter}
Richard Sutton.
\newblock The bitter lesson.
\newblock \emph{Incomplete Ideas (blog)}, 13\penalty0 (1):\penalty0 38, 2019.

\bibitem[Svenstrup et~al.(2017)Svenstrup, Hansen, and
  Winther]{NIPS2017_f0f6ba4b}
Dan~Tito Svenstrup, Jonas Hansen, and Ole Winther.
\newblock Hash embeddings for efficient word representations.
\newblock In I.~Guyon, U.~Von Luxburg, S.~Bengio, H.~Wallach, R.~Fergus,
  S.~Vishwanathan, and R.~Garnett (eds.), \emph{Advances in Neural Information
  Processing Systems}, volume~30. Curran Associates, Inc., 2017.
\newblock URL
  \url{https://proceedings.neurips.cc/paper_files/paper/2017/file/f0f6ba4b5e0000340312d33c212c3ae8-Paper.pdf}.

\bibitem[Tay et~al.(2022)Tay, Tran, Ruder, Gupta, Chung, Bahri, Qin,
  Baumgartner, Yu, and Metzler]{tay2022charformer}
Yi~Tay, Vinh~Q. Tran, Sebastian Ruder, Jai Gupta, Hyung~Won Chung, Dara Bahri,
  Zhen Qin, Simon Baumgartner, Cong Yu, and Donald Metzler.
\newblock Charformer: Fast character transformers via gradient-based subword
  tokenization.
\newblock In \emph{International Conference on Learning Representations}, 2022.
\newblock URL \url{https://arxiv.org/abs/2106.12672}.

\bibitem[Tran(2020)]{tran2020english}
Ke~Tran.
\newblock From {E}nglish to foreign languages: Transferring pre-trained
  language models.
\newblock \emph{arXiv preprint arXiv:2002.07306}, 2020.

\bibitem[{Unicode Consortium}(2025)]{unicode-normalization}
{Unicode Consortium}.
\newblock Unicode standard annex \#15: Unicode normalization forms.
\newblock \url{https://www.unicode.org/reports/tr15/}, 2025.
\newblock Unicode Standard, Version 17.0.0, Revision 57.

\bibitem[Vieira et~al.(2025{\natexlab{a}})Vieira, LeBrun, Giulianelli,
  Gastaldi, DuSell, Terilla, O'Donnell, and Cotterell]{vieira2025from}
Tim Vieira, Benjamin LeBrun, Mario Giulianelli, Juan~Luis Gastaldi, Brian
  DuSell, John Terilla, Timothy~J. O'Donnell, and Ryan Cotterell.
\newblock From language models over tokens to language models over characters.
\newblock In \emph{Forty-second International Conference on Machine Learning},
  2025{\natexlab{a}}.
\newblock URL \url{https://openreview.net/forum?id=sQS0roNQZR}.

\bibitem[Vieira et~al.(2025{\natexlab{b}})Vieira, Liu, Pasti, Emara, DuSell,
  LeBrun, Giulianelli, Gastaldi, O'Donnell, and Cotterell]{vieira2025language}
Tim Vieira, Tianyu Liu, Clemente Pasti, Yahya Emara, Brian DuSell, Benjamin
  LeBrun, Mario Giulianelli, Juan~Luis Gastaldi, Timothy~J. O'Donnell, and Ryan
  Cotterell.
\newblock Language models over canonical byte-pair encodings.
\newblock In \emph{Forty-second International Conference on Machine Learning},
  2025{\natexlab{b}}.
\newblock URL \url{https://arxiv.org/abs/2506.07956}.

\bibitem[Viterbi(1967)]{viterbi1967error}
Andrew Viterbi.
\newblock Error bounds for convolutional codes and an asymptotically optimum
  decoding algorithm.
\newblock \emph{{IEEE} Transactions on Information Theory}, 13\penalty0
  (2):\penalty0 260--269, 1967.

\bibitem[Williams(1992)]{williams1992simple}
Ronald~J Williams.
\newblock Simple statistical gradient-following algorithms for connectionist
  reinforcement learning.
\newblock \emph{Machine learning}, 8\penalty0 (3):\penalty0 229--256, 1992.

\bibitem[Xiong et~al.(2020)Xiong, Yang, He, Zheng, Zheng, Xing, Zhang, Lan,
  Wang, and Liu]{xiong2020layer}
Ruibin Xiong, Yunchang Yang, Di~He, Kai Zheng, Shuxin Zheng, Chen Xing,
  Huishuai Zhang, Yanyan Lan, Liwei Wang, and Tieyan Liu.
\newblock On layer normalization in the transformer architecture.
\newblock In \emph{International conference on machine learning}, pp.\
  10524--10533. PMLR, 2020.

\bibitem[Xue et~al.(2022)Xue, Barua, Constant, Al-Rfou, Narang, Kale, Roberts,
  and Raffel]{xue-etal-2022-byt5}
Linting Xue, Aditya Barua, Noah Constant, Rami Al-Rfou, Sharan Narang, Mihir
  Kale, Adam Roberts, and Colin Raffel.
\newblock {B}y{T}5: Towards a token-free future with pre-trained byte-to-byte
  models.
\newblock \emph{Transactions of the Association for Computational Linguistics},
  10:\penalty0 291--306, 2022.
\newblock \doi{10.1162/tacl_a_00461}.
\newblock URL \url{https://aclanthology.org/2022.tacl-1.17/}.

\bibitem[Yergeau(2003)]{rfc3629}
François Yergeau.
\newblock {UTF-8}, a transformation format of {ISO 10646}.
\newblock RFC 3629, Internet Engineering Task Force, November 2003.
\newblock URL \url{https://www.rfc-editor.org/rfc/rfc3629}.

\bibitem[Ylonen(2022)]{ylonen-2022-wiktextract}
Tatu Ylonen.
\newblock Wiktextract: {W}iktionary as machine-readable structured data.
\newblock In Nicoletta Calzolari, Fr{\'e}d{\'e}ric B{\'e}chet, Philippe Blache,
  Khalid Choukri, Christopher Cieri, Thierry Declerck, Sara Goggi, Hitoshi
  Isahara, Bente Maegaard, Joseph Mariani, H{\'e}l{\`e}ne Mazo, Jan Odijk, and
  Stelios Piperidis (eds.), \emph{Proceedings of the Thirteenth Language
  Resources and Evaluation Conference}, pp.\  1317--1325, Marseille, France,
  June 2022. European Language Resources Association.
\newblock URL \url{https://aclanthology.org/2022.lrec-1.140/}.

\bibitem[Zipf(1949)]{zipf1949human}
George~Kingsley Zipf.
\newblock \emph{Human Behavior and the Principle of Least Effort: An
  Introduction to Human Ecology}.
\newblock Addison-Wesley Press, Cambridge, MA, 1949.

\end{thebibliography}
\bibliographystyle{iclr2027_conference}

\appendix
\clearpage

\section{Notation}
\label{appendix:notation}

Table~\ref{tab:notation} summarises the notation used throughout this paper grouped by section.

\begin{table}[h]
\centering
\small
\caption{Notation used throughout this paper.}
\label{tab:notation}
\begin{tabular}{@{}p{0.3\linewidth}p{0.66\linewidth}@{}}
\toprule
Symbol & Meaning \\
\midrule
\multicolumn{2}{@{}l}{\textbf{Tokenizers (Section~\ref{sec:bg})}} \\
$\str \in \alphabet^\star$ & A string over the byte alphabet $\alphabet = \{0,\dots,255\}$ \\
$\tok \in \vocab$ & A token in the finite vocabulary $\vocab$ \\
$\seq \in \segs(\str)$ & A segmentation $(\seq_0, \dots, \seq_{N-1})$ of $\str$ into tokens \\
$(\vocab, T)$, $T(\str)$ & Tokenizer with tokenization function $T$; canonical tokenization of $\str$ \\
\midrule
\multicolumn{2}{@{}l}{\textbf{Implicit Neural Tokenizers (Section~\ref{sec:ints})}} \\
$(\intF, \intG)$ & An INT with neural network parameters $\theta$ \\
$(\vocab_i, T_i)$ & Reference tokenizers, $i \in \{0, \dots, \Nref - 1\}$ \\
$\embs$, $\emb$ & Tokenizer embedding table in $\mathbb{R}^{\Nref \times k}$; a tokenizer embedding \\
$\backbone$, $h_\theta(\node, \emb)$ & Backbone shared by all coloured quantities; its state at the last byte of $\node$ \\
\midrule
\multicolumn{2}{@{}l}{\textbf{Vocabulary Representation (Section~\ref{ssec:representation})}} \\
$\node \in \pref(\vocab)$ & A node of the prefix trie of $\vocab$ \\
$\Fedge$, $\Ftoken$ & Predictors of the outgoing edges of a node and of whether an interior node is a token \\
\midrule
\multicolumn{2}{@{}l}{\textbf{Tokenization Function Representation (Section~\ref{ssec:representation})}} \\
$\sint$, $\ktokI$, $\kctxI$ & Uni-context-gram token score; token and context feature vectors in $\mathbb{R}^{c}$ \\
$\psi_\theta$ & Uni-context-gram potential of a candidate token, $\sint + \ktokI^\top \kctxI$ \\
$p_\theta(\seq \mid \str, \emb)$, $\intG(\emb)(\str)$ & Distribution over tokenizations; its mode \\
\midrule
\multicolumn{2}{@{}l}{\textbf{Training (Sections~\ref{ssec:int_conversion} and~\ref{ssec:e2e})}} \\
$\Lint$ & Overall INT loss, combining $\Lvocab$, $\Ltok$ and a normaliser term \\
$\theta_0$ & INT parameters after training on the reference tokenizers \\
$(\theta, \emb)$ & A point in the tokenizer space; the embedding space fixes $\theta = \theta_0$ \\
$\mathcal{N}(\bm{\mu}, \Sigma)$ & Gaussian distribution over the embedding space \\
$\muref$; $\vocabref$, $\tauref$ & Embedding of the LLM's original tokenizer; its vocabulary and baseline tokenization \\
$R$, $\Llm(\seq, \vocab)$ & Reward; language model negative log-likelihood \\
$f_\phi$ & Embedding prediction hypernetwork \\
$\intF^\beta(\emb)$, $p_\theta^\beta$ & Distributions over vocabularies and tokenizations at temperature $\beta$ \\
\bottomrule
\end{tabular}
\end{table}

\section{Performance as Drop-In Replacement for Subword Tokenizers}
\label{appendix:drop_in}

We test performance of INTs as replacement for the original subword tokenizer across held-out text on the 300 natural languages and the 50 coding languages in the INT training corpus, plus English text and the Paloma corpus~\citep{paloma} consisting of English and code text across a diverse set of domains. We report the agreement of the token sequence boundaries as well as difference in bits-per-byte of the language model when used with its original subword tokenizer vs. the corresponding INT in Table~\ref{tab:dropin} to verify that INTs can serve as an effective drop-in replacement for the original non-neural subword tokenizer. Across the two models we primarily investigate (Llama-3.2-1B and Qwen3-1.7B), the INT achieves an average boundary F1 of 99.6\% and the INT LLM's bits-per-byte are on average 0.6\% higher than the original LLM's. The gap is largest on code; we identify the main causes of these gaps in Section~\ref{ssec:dropin_limitations}.

\begin{table}[p]
\centering
\caption{Negative log-likelihood in bits per byte of the unmodified LLM with its original tokenizer (Orig.) and with the INT as drop-in replacement, with the relative increase $\Delta$ in percent in parentheses, and F1 (in \%) of the token boundaries placed by the INT against the original ones, on held-out text of all 351 languages (ordered as in Table~\ref{tab:corpus}) and 16 Paloma sources. Rows in bold are unweighted (macro) averages over the languages or sources of a data source, and over all 367 of them (All); their $\Delta$ is the average of the per-row increases. Increases above 1\% and F1 below 99\% are shown in red.}
\label{tab:dropin}
\fontsize{5}{6}\selectfont\setlength{\tabcolsep}{2pt}\renewcommand{\arraystretch}{0.94}
\begin{tabular}{@{}lrrr@{\hspace{2pt}}rrrr@{\hspace{2pt}}r@{\hspace{1.2em}}lrrr@{\hspace{2pt}}rrrr@{\hspace{2pt}}r@{}}
\toprule
& \multicolumn{4}{c}{Llama-3.2-1B} & \multicolumn{4}{c}{Qwen3-1.7B} & & \multicolumn{4}{c}{Llama-3.2-1B} & \multicolumn{4}{c}{Qwen3-1.7B} \\
\cmidrule(lr){2-5}\cmidrule(lr){6-9}\cmidrule(lr){11-14}\cmidrule(lr){15-18}
 & F1 & Orig. & \multicolumn{2}{c}{INT ($\Delta$)} & F1 & Orig. & \multicolumn{2}{c}{INT ($\Delta$)} &  & F1 & Orig. & \multicolumn{2}{c}{INT ($\Delta$)} & F1 & Orig. & \multicolumn{2}{c}{INT ($\Delta$)} \\
\midrule
\textbf{All} & \textbf{99.57} & \textbf{1.38} & \textbf{1.38} & \textbf{(+0.65)} & \textbf{99.62} & \textbf{1.42} & \textbf{1.43} & \textbf{(+0.62)} & Esperanto & 99.33 & 1.30 & 1.31 & (+0.8) & 99.36 & 1.42 & 1.43 & (+0.6) \\
\textbf{English (FineWeb-HQ)} & \textbf{99.90} & \textbf{0.55} & \textbf{0.55} & \textbf{(+0.33)} & \textbf{99.93} & \textbf{0.52} & \textbf{0.52} & \textbf{(+0.23)} & Lao & 99.99 & 0.96 & 0.96 & (+0.0) & 99.99 & 0.75 & 0.75 & (+0.0) \\
\textbf{FineWeb-2} & \textbf{99.62} & \textbf{1.54} & \textbf{1.54} & \textbf{(+0.32)} & \textbf{99.66} & \textbf{1.60} & \textbf{1.60} & \textbf{(+0.25)} & Hausa & 99.65 & 1.72 & 1.73 & (+0.5) & 99.67 & 2.43 & 2.43 & (+0.1) \\
Russian & 99.87 & 0.61 & 0.61 & (+0.2) & 99.91 & 0.57 & 0.57 & (+0.2) & Northern Kurdish & 99.55 & 2.00 & 2.01 & (+0.3) & 99.53 & 2.22 & 2.22 & (+0.2) \\
Mandarin Chinese & 99.93 & 1.63 & 1.64 & (+0.1) & 99.84 & 1.40 & 1.40 & (+0.1) & Tatar (Cyrl) & 99.94 & 0.97 & 0.97 & (+0.1) & 99.96 & 1.10 & 1.10 & (+0.0) \\
German & 99.55 & 1.02 & 1.02 & (+0.7) & 99.58 & 0.99 & 1.00 & (+0.7) & Luxembourgish & 99.37 & 1.72 & 1.73 & (+0.4) & 99.42 & 2.04 & 2.05 & (+0.2) \\
Japanese & 99.91 & 1.12 & 1.12 & (+0.1) & 99.85 & 1.00 & 1.00 & (+0.2) & Fiji Hindi & 99.72 & 1.36 & 1.37 & (+0.3) & 99.74 & 1.37 & 1.37 & (+0.3) \\
Spanish & 99.76 & 0.90 & 0.90 & (+0.5) & 99.76 & 0.88 & 0.88 & (+0.5) & Yue Chinese & 99.97 & 1.80 & 1.80 & (+0.0) & 99.94 & 1.66 & 1.66 & (+0.0) \\
French & 99.82 & 0.88 & 0.89 & (+0.3) & 99.83 & 0.85 & 0.85 & (+0.4) & Tibetan & 99.96 & 0.68 & 0.68 & (+0.3) & 99.95 & 0.74 & 0.74 & (+0.4) \\
Italian & 99.72 & 1.00 & 1.01 & (+0.7) & 99.70 & 0.97 & 0.97 & (+0.6) & Sindhi & 99.96 & 1.33 & 1.33 & (+0.0) & 99.95 & 1.22 & 1.22 & (+0.1) \\
Portuguese & 99.84 & 1.02 & 1.02 & (+0.3) & 99.85 & 0.98 & 0.98 & (+0.3) & Assamese & 100.00 & 0.83 & 0.83 & (+0.0) & 99.99 & 0.77 & 0.77 & (+0.0) \\
Polish & 99.67 & 1.19 & 1.20 & (+0.7) & 99.67 & 1.21 & 1.21 & (+0.5) & Plateau Malagasy & 99.30 & 1.87 & 1.88 & (+0.4) & 99.35 & 2.02 & 2.02 & (+0.3) \\
Dutch & 99.74 & 1.03 & 1.03 & (+0.5) & 99.76 & 1.09 & 1.09 & (+0.4) & Dhivehi & 100.00 & 1.05 & 1.05 & (+0.0) & 100.00 & 1.30 & 1.30 & (+0.0) \\
Indonesian & 99.78 & 0.88 & 0.88 & (+0.4) & 99.83 & 0.82 & 0.83 & (+0.4) & Kinyarwanda & 99.36 & 2.02 & 2.03 & (+0.4) & 99.33 & 2.48 & 2.49 & (+0.3) \\
Turkish & 99.35 & 1.09 & 1.09 & (+0.8) & 99.58 & 1.08 & 1.08 & (+0.7) & Scottish Gaelic & 99.61 & 1.62 & 1.63 & (+0.6) & 99.60 & 2.04 & 2.05 & (+0.2) \\
Vietnamese & 99.97 & 0.83 & 0.83 & (+0.0) & 99.99 & 0.76 & 0.76 & (+0.0) & Western Frisian & 99.40 & 1.65 & 1.67 & (+0.8) & 99.43 & 2.09 & 2.10 & (+0.4) \\
Czech & 99.43 & 1.15 & 1.16 & (+1.0) & 99.69 & 1.20 & 1.21 & (+0.7) & Javanese & 99.42 & 1.64 & 1.65 & (+0.6) & 99.40 & 1.60 & 1.61 & (+0.6) \\
Standard Arabic & 99.92 & 0.86 & 0.86 & (+0.1) & 99.83 & 0.75 & 0.75 & (+0.3) & Uighur (Arab) & 99.98 & 1.12 & 1.13 & (+0.0) & 99.97 & 1.23 & 1.23 & (+0.0) \\
Korean & 99.96 & 1.11 & 1.11 & (+0.0) & 99.98 & 0.99 & 0.99 & (+0.0) & Turkmen (Latn) & 99.28 & 1.93 & 1.93 & (+0.4) & 99.47 & 2.30 & 2.30 & (+0.2) \\
Persian & 99.83 & 0.88 & 0.88 & (+0.0) & 99.96 & 0.91 & 0.91 & (+0.0) & Haitian & 99.71 & 2.00 & 2.00 & (+0.2) & 99.72 & 2.12 & 2.12 & (+0.1) \\
Hungarian & 99.56 & 1.17 & 1.18 & (+1.0) & 99.58 & 1.23 & 1.24 & (+0.9) & Bashkir & 99.94 & 0.80 & 0.80 & (+0.2) & 99.99 & 0.97 & 0.97 & (+0.1) \\
Swedish & 99.67 & 1.15 & 1.16 & (+0.6) & 99.68 & 1.26 & 1.27 & (+0.5) & Xhosa & 99.26 & 2.16 & 2.17 & (+0.3) & 99.30 & 2.28 & 2.28 & (+0.3) \\
Romanian (Latn) & 99.70 & 1.18 & 1.19 & (+0.6) & 99.73 & 1.15 & 1.16 & (+0.5) & Faroese & 99.51 & 1.92 & 1.93 & (+0.4) & 99.55 & 2.15 & 2.15 & (+0.3) \\
Ukrainian & 99.82 & 0.64 & 0.64 & (+0.3) & 99.96 & 0.63 & 0.63 & (+0.3) & Cebuano & 99.44 & 1.60 & 1.61 & (+0.5) & 99.48 & 1.32 & 1.34 & (+0.8) \\
Norwegian Bokmål & 99.71 & 1.28 & 1.28 & (+0.3) & 99.72 & 1.32 & 1.32 & (+0.3) & Eastern Yiddish & 100.00 & 1.21 & 1.21 & (+0.0) & 99.94 & 1.34 & 1.34 & (+0.1) \\
Modern Greek & 99.94 & 0.75 & 0.75 & (+0.1) & 100.00 & 0.75 & 0.75 & (+0.0) & Western Armenian & 99.99 & 0.98 & 0.98 & (+0.1) & 100.00 & 1.06 & 1.06 & (+0.0) \\
Thai & 99.91 & 0.61 & 0.61 & (+0.1) & 99.97 & 0.54 & 0.54 & (+0.0) & Papiamento & 99.65 & 1.74 & 1.74 & (+0.1) & 99.69 & 1.80 & 1.80 & (+0.1) \\
Danish & 99.59 & 1.17 & 1.18 & (+0.4) & 99.61 & 1.19 & 1.20 & (+0.5) & Hmong Daw & 99.89 & 2.09 & 2.09 & (+0.1) & 99.93 & 2.01 & 2.01 & (+0.0) \\
Finnish & 99.24 & 1.27 & 1.29 & \textcolor{red}{(+1.3)} & 99.32 & 1.36 & 1.37 & (+0.8) & Zulu & 99.29 & 2.00 & 2.01 & (+0.4) & 99.40 & 2.19 & 2.20 & (+0.3) \\
Bulgarian & 99.87 & 0.72 & 0.72 & (+0.2) & 99.92 & 0.70 & 0.70 & (+0.2) & Maori & 99.61 & 1.62 & 1.63 & (+0.6) & 99.61 & 1.66 & 1.67 & (+0.6) \\
Slovak & 99.48 & 1.37 & 1.38 & (+0.5) & 99.65 & 1.30 & 1.30 & (+0.5) & Undet. (Mong) & 99.99 & 1.07 & 1.07 & (+0.1) & 99.99 & 1.03 & 1.03 & (+0.0) \\
Hindi (Deva) & 100.00 & 0.49 & 0.49 & (+0.0) & 99.99 & 0.53 & 0.53 & (+0.1) & Hindi (Latn) & 99.47 & 1.76 & 1.77 & (+0.3) & 99.42 & 1.75 & 1.76 & (+0.3) \\
Lithuanian & 99.45 & 1.57 & 1.58 & (+0.8) & 99.49 & 1.34 & 1.36 & (+0.8) & Sundanese & 99.59 & 1.78 & 1.79 & (+0.3) & 99.59 & 1.70 & 1.71 & (+0.4) \\
Bosnian & 99.64 & 1.38 & 1.39 & (+0.5) & 99.73 & 1.36 & 1.37 & (+0.4) & Corsican & 99.41 & 1.63 & 1.63 & (+0.3) & 99.49 & 1.67 & 1.67 & (+0.3) \\
Hebrew & 99.99 & 1.01 & 1.01 & (+0.0) & 99.79 & 1.00 & 1.00 & (+0.2) & Nyanja & 99.52 & 2.08 & 2.09 & (+0.3) & 99.57 & 2.24 & 2.24 & (+0.1) \\
Bengali (Beng) & 100.00 & 0.62 & 0.62 & (+0.0) & 100.00 & 0.59 & 0.59 & (+0.0) & Yakut & 99.88 & 1.11 & 1.11 & (+0.3) & 99.92 & 1.51 & 1.51 & (+0.0) \\
Slovenian & 99.53 & 1.31 & 1.32 & (+0.7) & 99.61 & 1.27 & 1.28 & (+0.7) & Samoan & 99.62 & 1.80 & 1.81 & (+0.4) & 99.67 & 2.08 & 2.08 & (+0.1) \\
Catalan & 99.77 & 1.16 & 1.16 & (+0.4) & 99.76 & 1.18 & 1.18 & (+0.3) & Undet. (Thai) & 99.93 & 1.32 & 1.32 & (+0.0) & 99.94 & 1.23 & 1.23 & (+0.0) \\
Standard Estonian & 99.39 & 1.71 & 1.73 & (+0.8) & 99.43 & 1.72 & 1.74 & (+0.7) & Shona & 99.35 & 2.19 & 2.19 & (+0.3) & 99.54 & 2.42 & 2.42 & (+0.2) \\
Croatian & 99.55 & 1.37 & 1.38 & (+0.6) & 99.63 & 1.35 & 1.36 & (+0.4) & Igbo & 99.70 & 1.52 & 1.53 & (+0.5) & 99.71 & 1.92 & 1.92 & (+0.2) \\
Standard Latvian & 99.56 & 1.50 & 1.51 & (+0.7) & 99.60 & 1.30 & 1.31 & (+0.8) & Southern Sotho & 99.18 & 2.04 & 2.05 & (+0.4) & 99.31 & 2.19 & 2.20 & (+0.3) \\
Standard Malay & 99.71 & 1.11 & 1.12 & (+0.5) & 99.75 & 1.05 & 1.06 & (+0.7) & Southern Kurdish & 99.86 & 1.29 & 1.30 & (+0.2) & 99.93 & 1.38 & 1.38 & (+0.0) \\
N. Azerbaijani (Latn) & 99.65 & 1.26 & 1.27 & (+0.7) & 99.67 & 1.32 & 1.32 & (+0.5) & Chuvash & 99.87 & 1.23 & 1.23 & (+0.1) & 99.93 & 1.66 & 1.66 & (+0.0) \\
Tamil (Taml) & 99.99 & 0.60 & 0.60 & (+0.0) & 99.99 & 0.55 & 0.55 & (+0.0) & Tigrinya & 100.00 & 1.57 & 1.57 & (+0.0) & 99.99 & 1.50 & 1.50 & (+0.0) \\
Serbian (Cyrl) & 99.83 & 0.79 & 0.79 & (+0.2) & 99.93 & 0.82 & 0.82 & (+0.1) & Urdu (Latn) & 99.45 & 1.73 & 1.74 & (+0.5) & 99.50 & 1.75 & 1.76 & (+0.3) \\
Tosk Albanian & 99.60 & 1.49 & 1.49 & (+0.6) & 99.62 & 1.52 & 1.53 & (+0.5) & Hawaiian & 99.81 & 1.77 & 1.77 & (+0.2) & 99.81 & 1.84 & 1.84 & (+0.1) \\
Urdu (Arab) & 99.94 & 0.85 & 0.86 & (+0.2) & 99.93 & 0.81 & 0.81 & (+0.2) & Asturian & 99.44 & 1.20 & 1.22 & (+1.0) & 99.50 & 1.42 & 1.42 & (+0.5) \\
Kazakh & 99.84 & 0.94 & 0.94 & (+0.3) & 99.95 & 0.84 & 0.84 & (+0.1) & Yoruba & 99.78 & 1.91 & 1.91 & (+0.1) & 99.79 & 2.02 & 2.02 & (+0.1) \\
Georgian & 100.00 & 0.65 & 0.65 & (+0.0) & 100.00 & 0.65 & 0.65 & (+0.0) & Ancient Hebrew & 99.98 & 1.03 & 1.03 & (+0.4) & 99.97 & 0.99 & 0.99 & (+0.1) \\
Nepali & 100.00 & 0.70 & 0.70 & (+0.0) & 100.00 & 0.66 & 0.66 & (+0.0) & South Azerbaijani & 99.71 & 1.25 & 1.25 & (+0.2) & 99.85 & 1.42 & 1.42 & (+0.1) \\
Marathi & 99.99 & 0.65 & 0.65 & (+0.0) & 100.00 & 0.63 & 0.63 & (+0.0) & Ancient Greek & 99.91 & 0.96 & 0.97 & (+0.1) & 100.00 & 0.97 & 0.97 & (+0.0) \\
Malayalam (Mlym) & 100.00 & 0.65 & 0.65 & (+0.0) & 99.99 & 0.58 & 0.58 & (+0.0) & Lushai & 99.45 & 1.97 & 1.98 & (+0.4) & 99.46 & 2.43 & 2.43 & (+0.2) \\
Macedonian & 99.90 & 0.78 & 0.78 & (+0.1) & 99.87 & 0.82 & 0.83 & (+0.1) & Occitan & 99.56 & 1.61 & 1.62 & (+0.4) & 99.60 & 1.82 & 1.82 & (+0.1) \\
Icelandic & 99.63 & 1.81 & 1.82 & (+0.4) & 99.66 & 1.92 & 1.93 & (+0.3) & Swiss German & 99.29 & 1.72 & 1.73 & (+0.6) & 99.34 & 1.96 & 1.97 & (+0.4) \\
Belarusian & 99.82 & 0.79 & 0.79 & (+0.3) & 99.95 & 0.89 & 0.89 & (+0.1) & Low German & 99.45 & 1.64 & 1.65 & (+0.6) & 99.46 & 1.96 & 1.96 & (+0.3) \\
Telugu (Telu) & 100.00 & 0.68 & 0.68 & (+0.0) & 100.00 & 0.60 & 0.60 & (+0.0) & Sanskrit (Deva) & 99.97 & 0.80 & 0.80 & (+0.2) & 100.00 & 0.81 & 0.81 & (+0.0) \\
Undet. (Kana) & 99.96 & 0.95 & 0.95 & (+0.1) & 99.99 & 0.84 & 0.84 & (+0.1) & Ossetian & 99.90 & 1.46 & 1.46 & (+0.1) & 99.92 & 1.64 & 1.64 & (+0.1) \\
Afrikaans & 99.58 & 1.40 & 1.41 & (+0.5) & 99.58 & 1.41 & 1.42 & (+0.4) & Angika & 99.99 & 0.45 & 0.45 & (+0.1) & 100.00 & 0.49 & 0.49 & (+0.0) \\
Filipino & 99.69 & 1.33 & 1.34 & (+0.5) & 99.70 & 1.32 & 1.33 & (+0.5) & Northern Sami & \textcolor{red}{98.61} & 2.20 & 2.21 & (+0.5) & \textcolor{red}{98.86} & 2.36 & 2.38 & (+0.5) \\
Kannada & 99.99 & 0.73 & 0.74 & (+0.1) & 99.99 & 0.68 & 0.68 & (+0.1) & Neapolitan & 99.28 & 1.83 & 1.84 & (+0.6) & 99.27 & 1.82 & 1.83 & (+0.5) \\
Gujarati & 99.99 & 0.83 & 0.83 & (+0.2) & 99.99 & 0.68 & 0.68 & (+0.1) & Rusyn & 99.56 & 1.30 & 1.30 & (+0.2) & 99.87 & 1.32 & 1.32 & (+0.1) \\
Galician & 99.76 & 1.14 & 1.15 & (+0.3) & 99.77 & 1.15 & 1.15 & (+0.3) & Rundi & 99.39 & 2.14 & 2.15 & (+0.4) & 99.45 & 2.44 & 2.45 & (+0.2) \\
Burmese & 99.92 & 0.90 & 0.90 & (+0.6) & 99.80 & 0.63 & 0.64 & \textcolor{red}{(+2.4)} & N. Levantine Arabic & 99.81 & 1.36 & 1.36 & (+0.1) & 99.73 & 1.29 & 1.30 & (+0.2) \\
Moroccan Arabic & 99.87 & 0.99 & 0.99 & (+0.1) & 99.75 & 0.88 & 0.88 & (+0.1) & Breton & 99.22 & 1.88 & 1.90 & (+0.9) & 99.26 & 2.61 & 2.62 & (+0.2) \\
Halh Mongolian & 99.95 & 1.07 & 1.07 & (+0.0) & 99.97 & 1.01 & 1.01 & (+0.0) & Hakha Chin & 99.47 & 2.25 & 2.26 & (+0.2) & 99.56 & 2.34 & 2.34 & (+0.1) \\
Undet. (Grek) & 99.92 & 1.47 & 1.47 & (+0.1) & 99.98 & 0.93 & 0.93 & (+0.1) & Bavarian & 99.27 & 1.92 & 1.93 & (+0.5) & 99.30 & 2.04 & 2.05 & (+0.3) \\
Armenian & 100.00 & 0.82 & 0.82 & (+0.1) & 100.00 & 0.83 & 0.83 & (+0.0) & West Central Oromo & \textcolor{red}{98.94} & 2.21 & 2.22 & (+0.5) & 99.04 & 2.37 & 2.38 & (+0.4) \\
Khmer & 99.93 & 0.78 & 0.78 & (+0.9) & 99.95 & 0.65 & 0.66 & (+0.9) & Romansh & 99.54 & 2.03 & 2.04 & (+0.3) & 99.49 & 2.30 & 2.30 & (+0.2) \\
Undet. (Cyrl) & 99.92 & 1.22 & 1.22 & (+0.1) & 99.95 & 1.15 & 1.15 & (+0.1) & Kalaallisut & 99.01 & 2.21 & 2.22 & (+0.5) & 99.08 & 2.30 & 2.31 & (+0.3) \\
N. Uzbek (Latn) & 99.43 & 1.34 & 1.35 & (+1.0) & 99.48 & 1.43 & 1.44 & (+0.6) & Hiligaynon & 99.47 & 1.64 & 1.65 & (+0.5) & 99.51 & 1.45 & 1.45 & (+0.4) \\
Basque & 99.23 & 1.50 & 1.52 & \textcolor{red}{(+1.2)} & 99.32 & 1.64 & 1.66 & (+0.9) & Udmurt & 99.80 & 1.56 & 1.56 & (+0.1) & 99.94 & 1.73 & 1.73 & (+0.0) \\
Sinhala & 100.00 & 0.85 & 0.85 & (+0.0) & 100.00 & 0.92 & 0.92 & (+0.0) & Upper Sorbian & 99.36 & 2.28 & 2.29 & (+0.4) & 99.47 & 2.66 & 2.66 & (+0.2) \\
N. Uzbek (Cyrl) & 99.89 & 1.28 & 1.28 & (+0.1) & 99.96 & 1.12 & 1.12 & (+0.0) & Maithili & 99.99 & 0.85 & 0.85 & (+0.0) & 100.00 & 0.91 & 0.91 & (+0.0) \\
Latin & 99.40 & 1.44 & 1.45 & (+0.9) & 99.45 & 1.50 & 1.51 & (+0.7) & Eastern Mari & 99.82 & 1.35 & 1.35 & (+0.1) & 99.89 & 1.60 & 1.60 & (+0.0) \\
Panjabi (Guru) & 99.97 & 0.73 & 0.73 & (+0.4) & 99.96 & 0.65 & 0.66 & (+0.4) & Telugu (Latn) & 99.22 & 2.07 & 2.08 & (+0.4) & 99.27 & 2.19 & 2.19 & (+0.2) \\
Kirghiz & 99.86 & 0.98 & 0.98 & (+0.2) & 99.95 & 1.07 & 1.07 & (+0.0) & Limburgan & 99.37 & 1.99 & 2.00 & (+0.5) & 99.41 & 2.24 & 2.25 & (+0.2) \\
Swahili & 99.53 & 1.56 & 1.57 & (+0.7) & 99.55 & 1.94 & 1.95 & (+0.3) & Uighur (Latn) & \textcolor{red}{98.89} & 2.29 & 2.30 & (+0.5) & 99.11 & 2.28 & 2.29 & (+0.4) \\
Norwegian Nynorsk & 99.56 & 1.44 & 1.45 & (+0.5) & 99.60 & 1.52 & 1.52 & (+0.3) & Kirmanjki & 99.46 & 1.62 & 1.62 & (+0.4) & 99.57 & 1.70 & 1.70 & (+0.2) \\
Middle High German & 99.58 & 1.99 & 1.99 & (+0.1) & 99.55 & 2.13 & 2.13 & (+0.1) & Tatar (Latn) & 99.27 & 2.30 & 2.30 & (+0.1) & 99.38 & 2.46 & 2.46 & (+0.1) \\
Odia & 99.94 & 0.78 & 0.79 & (+0.9) & 99.92 & 0.67 & 0.68 & \textcolor{red}{(+2.0)} & Crimean Tatar (Latn) & 99.27 & 1.82 & 1.83 & (+0.5) & 99.43 & 1.96 & 1.96 & (+0.3) \\
Tajik & 99.80 & 1.07 & 1.07 & (+0.3) & 99.93 & 1.21 & 1.21 & (+0.1) & Chechen & 99.88 & 1.50 & 1.50 & (+0.0) & 99.93 & 1.76 & 1.76 & (+0.0) \\
Welsh & 99.34 & 1.60 & 1.63 & \textcolor{red}{(+1.5)} & 99.35 & 1.87 & 1.89 & (+0.9) & Ganda & 99.04 & 2.21 & 2.23 & (+0.8) & 99.11 & 2.50 & 2.51 & (+0.5) \\
Egyptian Arabic & 99.82 & 0.96 & 0.96 & (+0.2) & 99.71 & 0.86 & 0.86 & (+0.4) & Gurani & 99.91 & 1.29 & 1.30 & (+0.1) & 99.96 & 1.38 & 1.38 & (+0.0) \\
Serbian (Latn) & 99.62 & 1.60 & 1.61 & (+0.4) & 99.71 & 1.53 & 1.53 & (+0.3) & Undet. (Deva) & 99.96 & 1.03 & 1.03 & (+0.1) & 100.00 & 0.99 & 0.99 & (+0.0) \\
Somali & 99.15 & 2.00 & 2.01 & (+0.6) & 99.19 & 2.52 & 2.53 & (+0.2) & Western Panjabi & 99.93 & 1.11 & 1.11 & (+0.1) & 99.97 & 1.22 & 1.22 & (+0.0) \\
Irish & 99.33 & 1.53 & 1.55 & (+1.0) & 99.31 & 1.93 & 1.94 & (+0.6) & Sardinian & 99.10 & 1.95 & 1.96 & (+0.5) & 99.31 & 2.06 & 2.07 & (+0.3) \\
Amharic & 100.00 & 1.24 & 1.24 & (+0.0) & 99.99 & 1.21 & 1.21 & (+0.0) & Bengali (Latn) & 99.27 & 2.28 & 2.29 & (+0.3) & 99.26 & 2.32 & 2.32 & (+0.4) \\
Southern Pashto & 99.92 & 1.15 & 1.15 & (+0.1) & 99.93 & 1.28 & 1.28 & (+0.1) & Tunisian Arabic & 99.74 & 1.41 & 1.41 & (+0.2) & 99.70 & 1.35 & 1.36 & (+0.2) \\
Narom & 99.49 & 1.16 & 1.17 & (+0.9) & 99.57 & 1.15 & 1.15 & (+0.8) & Seselwa Creole & 99.59 & 2.04 & 2.04 & (+0.3) & 99.63 & 2.07 & 2.07 & (+0.2) \\
Central Kurdish & 99.87 & 1.43 & 1.44 & (+0.2) & 99.95 & 1.51 & 1.51 & (+0.0) & Tuvinian & 99.87 & 1.25 & 1.25 & (+0.1) & 99.90 & 1.47 & 1.47 & (+0.0) \\
Najdi Arabic & 99.75 & 1.40 & 1.40 & (+0.1) & 99.82 & 1.32 & 1.32 & (+0.1) & Friulian & 99.58 & 1.98 & 1.98 & (+0.3) & 99.57 & 2.17 & 2.18 & (+0.3) \\
Betawi & 99.65 & 1.51 & 1.51 & (+0.3) & 99.65 & 1.40 & 1.41 & (+0.4) & Dzongkha & 99.96 & 0.70 & 0.70 & (+0.3) & 99.93 & 0.77 & 0.77 & (+0.4) \\
Maltese & 99.55 & 1.57 & 1.58 & (+0.6) & 99.58 & 1.98 & 1.99 & (+0.2) & Newari & 99.99 & 0.98 & 0.98 & (+0.0) & 100.00 & 1.02 & 1.02 & (+0.0) \\
Undet. (Hira) & 99.98 & 1.05 & 1.05 & (+0.0) & 99.97 & 0.94 & 0.94 & (+0.0) & Zeeuws & 99.47 & 1.92 & 1.93 & (+0.4) & 99.50 & 2.00 & 2.01 & (+0.3) \\
\bottomrule
\end{tabular}
\end{table}

\begin{table}[p]
\centering
{\small Table~\ref{tab:dropin} (continued).}\\[4pt]
\fontsize{5}{6}\selectfont\setlength{\tabcolsep}{2pt}\renewcommand{\arraystretch}{0.94}
\begin{tabular}{@{}lrrr@{\hspace{2pt}}rrrr@{\hspace{2pt}}r@{\hspace{1.2em}}lrrr@{\hspace{2pt}}rrrr@{\hspace{2pt}}r@{}}
\toprule
& \multicolumn{4}{c}{Llama-3.2-1B} & \multicolumn{4}{c}{Qwen3-1.7B} & & \multicolumn{4}{c}{Llama-3.2-1B} & \multicolumn{4}{c}{Qwen3-1.7B} \\
\cmidrule(lr){2-5}\cmidrule(lr){6-9}\cmidrule(lr){11-14}\cmidrule(lr){15-18}
 & F1 & Orig. & \multicolumn{2}{c}{INT ($\Delta$)} & F1 & Orig. & \multicolumn{2}{c}{INT ($\Delta$)} &  & F1 & Orig. & \multicolumn{2}{c}{INT ($\Delta$)} & F1 & Orig. & \multicolumn{2}{c}{INT ($\Delta$)} \\
\midrule
Lombard & 99.42 & 2.03 & 2.04 & (+0.3) & 99.34 & 2.12 & 2.13 & (+0.3) & Arpitan & 99.43 & 1.50 & 1.51 & (+0.4) & 99.60 & 1.48 & 1.49 & (+0.3) \\
Lingala & 99.57 & 1.97 & 1.98 & (+0.2) & 99.60 & 1.95 & 1.95 & (+0.2) & Livvi & \textcolor{red}{98.89} & 2.40 & 2.42 & (+0.4) & 99.02 & 2.56 & 2.56 & (+0.3) \\
Aragonese & 99.58 & 1.48 & 1.49 & (+0.4) & 99.60 & 1.62 & 1.63 & (+0.2) & Karelian & 99.37 & 2.26 & 2.27 & (+0.3) & 99.51 & 2.26 & 2.27 & (+0.3) \\
Uighur (Cyrl) & 99.84 & 1.46 & 1.46 & (+0.0) & 99.90 & 1.43 & 1.43 & (+0.1) & Sranan Tongo & 99.64 & 2.16 & 2.16 & (+0.1) & 99.65 & 2.15 & 2.15 & (+0.1) \\
Bhojpuri & 99.99 & 0.87 & 0.87 & (+0.0) & 100.00 & 0.94 & 0.94 & (+0.0) & Picard & 99.28 & 2.19 & 2.19 & (+0.3) & 99.35 & 2.14 & 2.15 & (+0.3) \\
Sanskrit (Latn) & 99.69 & 1.32 & 1.33 & (+0.3) & 99.78 & 1.35 & 1.35 & (+0.2) & Venda & 99.27 & 2.25 & 2.25 & (+0.2) & 99.30 & 2.28 & 2.29 & (+0.2) \\
Khasi & 99.25 & 2.24 & 2.25 & (+0.5) & 99.32 & 2.35 & 2.36 & (+0.3) & Lozi & 99.29 & 2.32 & 2.33 & (+0.3) & 99.37 & 2.30 & 2.30 & (+0.1) \\
Shan & 100.00 & 0.81 & 0.81 & (+0.1) & 99.99 & 0.97 & 0.97 & (+0.1) & Mon & 99.92 & 0.86 & 0.87 & (+0.6) & 99.81 & 1.12 & 1.13 & (+0.5) \\
Russia Buriat & 99.91 & 1.34 & 1.34 & (+0.1) & 99.95 & 1.42 & 1.42 & (+0.0) & Paite Chin & 99.32 & 2.36 & 2.36 & (+0.2) & 99.34 & 2.46 & 2.46 & (+0.2) \\
Old Norse & 99.50 & 2.17 & 2.17 & (+0.3) & 99.53 & 2.25 & 2.26 & (+0.3) & Bislama & 99.68 & 1.86 & 1.87 & (+0.3) & 99.67 & 1.92 & 1.92 & (+0.2) \\
Komi-Zyrian & 99.83 & 1.49 & 1.49 & (+0.1) & 99.91 & 1.63 & 1.63 & (+0.0) & Veps & \textcolor{red}{98.93} & 1.96 & 2.00 & \textcolor{red}{(+1.5)} & 99.27 & 2.44 & 2.45 & (+0.3) \\
Iloko & 99.39 & 1.91 & 1.91 & (+0.3) & 99.46 & 1.87 & 1.88 & (+0.3) & Ligurian & 99.40 & 1.76 & 1.76 & (+0.3) & 99.57 & 1.72 & 1.73 & (+0.4) \\
Chhattisgarhi & 99.96 & 1.03 & 1.03 & (+0.1) & 99.98 & 1.03 & 1.03 & (+0.0) & Venetian & 99.40 & 1.85 & 1.86 & (+0.6) & 99.46 & 1.93 & 1.94 & (+0.4) \\
Balinese & 99.51 & 1.77 & 1.77 & (+0.3) & 99.55 & 1.81 & 1.82 & (+0.3) & Goan Konkani (Latn) & \textcolor{red}{98.72} & 2.38 & 2.39 & (+0.4) & \textcolor{red}{98.86} & 2.43 & 2.44 & (+0.4) \\
Vlax Romani & 99.12 & 2.12 & 2.13 & (+0.2) & 99.18 & 2.12 & 2.12 & (+0.2) & Kuanyama & 99.09 & 2.46 & 2.46 & (+0.3) & 99.09 & 2.46 & 2.47 & (+0.3) \\
North Ndebele & 99.08 & 2.13 & 2.15 & (+0.5) & 99.19 & 2.31 & 2.32 & (+0.5) & Romanian (Cyrl) & 99.50 & 1.70 & 1.70 & (+0.2) & 99.71 & 1.67 & 1.68 & (+0.1) \\
Old French & 99.30 & 1.74 & 1.75 & (+0.5) & 99.34 & 1.77 & 1.78 & (+0.4) & Abkhazian & 99.87 & 1.66 & 1.66 & (+0.1) & 99.95 & 1.70 & 1.70 & (+0.0) \\
Balkan Romani & 99.22 & 2.38 & 2.39 & (+0.3) & 99.25 & 2.25 & 2.26 & (+0.4) & Undet. (Syrc) & 100.00 & 1.56 & 1.56 & (+0.0) & 100.00 & 1.44 & 1.44 & (+0.0) \\
Fijian & 99.89 & 1.96 & 1.96 & (+0.1) & 99.87 & 2.08 & 2.08 & (+0.0) & Interlingua & 99.63 & 1.37 & 1.37 & (+0.3) & 99.66 & 1.51 & 1.51 & (+0.2) \\
Iban & 99.69 & 2.11 & 2.12 & (+0.2) & 99.71 & 2.12 & 2.12 & (+0.2) & Tzotzil & 99.53 & 2.32 & 2.32 & (+0.1) & 99.63 & 2.25 & 2.26 & (+0.1) \\
Paraguayan Guaraní & 99.28 & 1.89 & 1.90 & (+0.5) & 99.31 & 2.05 & 2.06 & (+0.3) & Kaqchikel & 99.52 & 2.27 & 2.27 & (+0.1) & 99.56 & 2.21 & 2.21 & (+0.1) \\
Undet. (Brai) & 99.99 & 0.94 & 0.95 & (+0.1) & 99.97 & 0.91 & 0.91 & (+0.1) & \textbf{Code (The Stack)} & \textbf{99.23} & \textbf{0.57} & \textbf{0.59} & \textbf{(+2.61)} & \textbf{99.47} & \textbf{0.51} & \textbf{0.52} & \textbf{(+2.46)} \\
Avaric & 99.82 & 1.45 & 1.45 & (+0.2) & 99.89 & 1.59 & 1.59 & (+0.0) & JavaScript & 99.78 & 0.59 & 0.60 & (+0.8) & 99.80 & 0.51 & 0.52 & \textcolor{red}{(+1.1)} \\
Walloon & 99.44 & 2.40 & 2.41 & (+0.4) & 99.43 & 2.69 & 2.69 & (+0.2) & HTML & 99.66 & 0.49 & 0.50 & \textcolor{red}{(+1.5)} & 99.72 & 0.46 & 0.46 & \textcolor{red}{(+2.1)} \\
Ewe & 99.74 & 2.46 & 2.46 & (+0.1) & 99.67 & 2.45 & 2.45 & (+0.1) & Java & \textcolor{red}{98.97} & 0.39 & 0.41 & \textcolor{red}{(+4.6)} & 99.28 & 0.33 & 0.35 & \textcolor{red}{(+5.4)} \\
Gilaki & 99.41 & 1.20 & 1.20 & (+0.1) & 99.87 & 1.23 & 1.23 & (+0.1) & Python & 99.57 & 0.43 & 0.44 & \textcolor{red}{(+1.4)} & 99.58 & 0.38 & 0.39 & \textcolor{red}{(+1.5)} \\
Kabardian & 99.94 & 1.61 & 1.62 & (+0.0) & 99.95 & 1.70 & 1.71 & (+0.0) & PHP & 99.30 & 0.32 & 0.34 & \textcolor{red}{(+6.2)} & 99.30 & 0.29 & 0.32 & \textcolor{red}{(+8.6)} \\
Latgalian & 99.13 & 2.55 & 2.56 & (+0.3) & 99.24 & 2.55 & 2.56 & (+0.3) & C & \textcolor{red}{98.81} & 0.51 & 0.52 & \textcolor{red}{(+3.1)} & 99.17 & 0.43 & 0.44 & \textcolor{red}{(+4.0)} \\
Lezghian & 99.82 & 1.43 & 1.43 & (+0.1) & 99.85 & 1.59 & 1.59 & (+0.1) & C++ & 99.20 & 0.54 & 0.55 & \textcolor{red}{(+2.4)} & 99.27 & 0.45 & 0.47 & \textcolor{red}{(+3.9)} \\
Sicilian & 99.08 & 1.75 & 1.76 & (+0.6) & 99.17 & 1.85 & 1.85 & (+0.4) & C\# & 99.50 & 0.30 & 0.31 & \textcolor{red}{(+1.7)} & 99.57 & 0.28 & 0.28 & \textcolor{red}{(+2.8)} \\
Scots & 99.31 & 1.40 & 1.41 & (+0.8) & 99.33 & 1.60 & 1.61 & (+0.5) & TypeScript & 99.47 & 0.39 & 0.40 & \textcolor{red}{(+3.8)} & 99.47 & 0.36 & 0.37 & \textcolor{red}{(+4.9)} \\
Piemontese & 99.59 & 1.90 & 1.91 & (+0.3) & 99.63 & 2.06 & 2.06 & (+0.2) & Go & 99.27 & 0.43 & 0.46 & \textcolor{red}{(+7.3)} & 99.32 & 0.38 & 0.41 & \textcolor{red}{(+8.7)} \\
Erzya & 99.57 & 1.41 & 1.41 & (+0.3) & 99.80 & 1.55 & 1.55 & (+0.1) & YAML & 99.31 & 0.65 & 0.67 & \textcolor{red}{(+2.0)} & 99.73 & 0.63 & 0.64 & (+0.9) \\
Twi & 99.49 & 1.72 & 1.73 & (+0.4) & 99.43 & 1.82 & 1.83 & (+0.3) & CSS & 99.60 & 0.45 & 0.46 & \textcolor{red}{(+1.8)} & 99.70 & 0.42 & 0.42 & \textcolor{red}{(+1.7)} \\
Kabyle & \textcolor{red}{98.88} & 2.60 & 2.62 & (+0.4) & \textcolor{red}{98.88} & 2.75 & 2.76 & (+0.3) & SQL & \textcolor{red}{98.99} & 0.58 & 0.59 & \textcolor{red}{(+2.1)} & 99.63 & 0.51 & 0.52 & \textcolor{red}{(+1.6)} \\
Ingush & 99.87 & 1.30 & 1.30 & (+0.1) & 99.93 & 1.35 & 1.35 & (+0.1) & Ruby & 99.57 & 0.38 & 0.38 & \textcolor{red}{(+1.2)} & 99.57 & 0.34 & 0.35 & \textcolor{red}{(+1.6)} \\
Kara-Kalpak & 99.88 & 1.27 & 1.27 & (+0.1) & 99.94 & 1.18 & 1.18 & (+0.1) & Rust & 99.29 & 0.38 & 0.40 & \textcolor{red}{(+3.6)} & 99.44 & 0.32 & 0.34 & \textcolor{red}{(+6.1)} \\
Mirandese & 99.48 & 1.74 & 1.75 & (+0.3) & 99.50 & 1.83 & 1.84 & (+0.3) & Vue & 99.82 & 0.31 & 0.31 & (+0.6) & 99.84 & 0.29 & 0.29 & (+0.5) \\
Batak Toba & 99.57 & 2.23 & 2.23 & (+0.2) & 99.58 & 2.20 & 2.20 & (+0.2) & Kotlin & 99.88 & 0.32 & 0.33 & (+0.4) & 99.88 & 0.27 & 0.27 & (+0.9) \\
Tamil (Latn) & \textcolor{red}{98.86} & 2.34 & 2.35 & (+0.7) & \textcolor{red}{98.95} & 2.39 & 2.40 & (+0.5) & Swift & 99.66 & 0.33 & 0.34 & \textcolor{red}{(+1.2)} & 99.64 & 0.29 & 0.30 & \textcolor{red}{(+1.3)} \\
Võro & 99.34 & 2.49 & 2.50 & (+0.4) & 99.36 & 2.58 & 2.59 & (+0.2) & TeX & 99.24 & 0.96 & 0.97 & \textcolor{red}{(+1.1)} & 99.41 & 0.86 & 0.88 & \textcolor{red}{(+1.6)} \\
Morisyen & 99.60 & 2.16 & 2.17 & (+0.2) & 99.60 & 2.14 & 2.14 & (+0.2) & SCSS & 99.51 & 0.41 & 0.42 & \textcolor{red}{(+3.9)} & 99.54 & 0.39 & 0.41 & \textcolor{red}{(+5.4)} \\
Tsonga & 99.51 & 2.23 & 2.24 & (+0.2) & 99.53 & 2.30 & 2.31 & (+0.2) & Shell & 99.17 & 0.64 & 0.65 & \textcolor{red}{(+1.6)} & 99.22 & 0.58 & 0.59 & \textcolor{red}{(+2.1)} \\
Gagauz & \textcolor{red}{98.72} & 1.91 & 1.92 & (+0.9) & 99.16 & 1.82 & 1.83 & (+0.5) & Scala & 99.62 & 0.52 & 0.53 & \textcolor{red}{(+1.5)} & 99.66 & 0.45 & 0.46 & \textcolor{red}{(+1.8)} \\
Undet. (Hebr) & 99.97 & 1.00 & 1.01 & (+0.1) & 99.68 & 1.42 & 1.41 & ($-$0.8) & reStructuredText & 99.36 & 0.67 & 0.68 & \textcolor{red}{(+1.3)} & 99.56 & 0.59 & 0.60 & \textcolor{red}{(+1.6)} \\
Southern Uzbek & 99.74 & 1.19 & 1.19 & (+0.0) & 99.94 & 1.22 & 1.22 & (+0.0) & Unity3D asset & \textcolor{red}{98.18} & 0.63 & 0.65 & \textcolor{red}{(+3.1)} & \textcolor{red}{98.85} & 0.60 & 0.60 & (+0.7) \\
Adyghe & 99.88 & 1.57 & 1.57 & (+0.1) & 99.94 & 1.63 & 1.63 & (+0.0) & Gettext catalog & 99.79 & 0.47 & 0.47 & (+0.5) & 99.78 & 0.41 & 0.41 & (+0.6) \\
N. Azerbaijani (Cyrl) & 99.93 & 1.70 & 1.70 & (+0.1) & 99.98 & 1.65 & 1.65 & (+0.0) & Dart & 99.55 & 0.58 & 0.58 & (+0.9) & 99.63 & 0.52 & 0.53 & (+0.6) \\
Pedi & 99.46 & 1.98 & 1.98 & (+0.4) & 99.56 & 2.15 & 2.16 & (+0.2) & INI & \textcolor{red}{98.85} & 0.80 & 0.82 & \textcolor{red}{(+1.7)} & 99.04 & 0.71 & 0.73 & \textcolor{red}{(+2.5)} \\
Tedim Chin & 99.43 & 2.31 & 2.31 & (+0.2) & 99.46 & 2.36 & 2.36 & (+0.2) & Lua & 99.56 & 0.50 & 0.51 & \textcolor{red}{(+2.7)} & 99.59 & 0.44 & 0.45 & \textcolor{red}{(+3.7)} \\
E. Canadian Inuktitut & 100.00 & 1.25 & 1.25 & (+0.0) & 100.00 & 1.42 & 1.42 & (+0.0) & JSX & 99.59 & 0.39 & 0.41 & \textcolor{red}{(+4.2)} & 99.59 & 0.36 & 0.38 & \textcolor{red}{(+4.9)} \\
Panjabi (Latn) & 99.13 & 2.01 & 2.02 & (+0.4) & 99.21 & 2.10 & 2.11 & (+0.3) & Perl & 99.70 & 0.87 & 0.88 & \textcolor{red}{(+1.2)} & 99.81 & 0.81 & 0.82 & (+1.0) \\
Kashubian & 99.46 & 2.07 & 2.08 & (+0.4) & 99.45 & 2.20 & 2.21 & (+0.3) & Haskell & 99.55 & 0.64 & 0.64 & (+0.8) & 99.60 & 0.56 & 0.56 & (+1.0) \\
Tswana & 99.29 & 2.03 & 2.04 & (+0.5) & 99.25 & 2.27 & 2.27 & (+0.3) & Gnuplot & \textcolor{red}{97.57} & 0.64 & 0.81 & \textcolor{red}{(+25.5)} & 99.99 & 0.47 & 0.47 & (+0.2) \\
Silesian & 99.26 & 2.19 & 2.20 & (+0.4) & 99.33 & 2.27 & 2.27 & (+0.3) & Groff & \textcolor{red}{98.14} & 0.90 & 0.92 & \textcolor{red}{(+2.4)} & \textcolor{red}{98.76} & 0.84 & 0.85 & \textcolor{red}{(+1.4)} \\
Goan Konkani (Deva) & 99.99 & 0.89 & 0.89 & (+0.0) & 99.99 & 0.98 & 0.98 & (+0.0) & Diff & 99.35 & 0.68 & 0.70 & \textcolor{red}{(+2.8)} & 99.49 & 0.58 & 0.61 & \textcolor{red}{(+3.7)} \\
Congo Swahili & 99.69 & 1.57 & 1.58 & (+0.4) & 99.72 & 1.89 & 1.89 & (+0.2) & KiCad & 99.84 & 0.71 & 0.71 & (+0.3) & 99.89 & 0.53 & 0.53 & (+0.6) \\
Mesopotamian Arabic & 99.36 & 1.48 & 1.48 & (+0.2) & 99.61 & 1.42 & 1.42 & (+0.2) & Mathematica & \textcolor{red}{98.55} & 0.89 & 0.92 & \textcolor{red}{(+3.9)} & 99.68 & 0.79 & 0.82 & \textcolor{red}{(+3.3)} \\
Ido & 99.33 & 1.52 & 1.53 & (+0.6) & 99.36 & 1.86 & 1.87 & (+0.3) & PostScript & \textcolor{red}{98.93} & 1.27 & 1.29 & \textcolor{red}{(+1.6)} & 99.44 & 0.86 & 0.88 & \textcolor{red}{(+2.3)} \\
Falam Chin & 99.43 & 2.33 & 2.34 & (+0.3) & 99.38 & 2.43 & 2.44 & (+0.3) & Makefile & 99.08 & 0.68 & 0.69 & \textcolor{red}{(+2.1)} & 99.10 & 0.62 & 0.64 & \textcolor{red}{(+2.8)} \\
Ndonga & 99.34 & 2.38 & 2.38 & (+0.2) & 99.32 & 2.41 & 2.42 & (+0.2) & Eagle & \textcolor{red}{98.58} & 0.83 & 0.84 & \textcolor{red}{(+1.1)} & \textcolor{red}{98.86} & 0.77 & 0.78 & \textcolor{red}{(+1.5)} \\
Kumyk & 99.90 & 1.36 & 1.36 & (+0.1) & 99.96 & 1.37 & 1.37 & (+0.0) & Julia & \textcolor{red}{98.85} & 0.60 & 0.61 & \textcolor{red}{(+2.3)} & 99.01 & 0.55 & 0.56 & \textcolor{red}{(+2.3)} \\
Wu Chinese & 99.95 & 1.41 & 1.41 & (+0.1) & 99.89 & 1.24 & 1.24 & (+0.1) & Fortran & \textcolor{red}{98.92} & 0.62 & 0.63 & \textcolor{red}{(+2.4)} & \textcolor{red}{98.96} & 0.56 & 0.58 & \textcolor{red}{(+3.3)} \\
Western Mari & 99.92 & 1.53 & 1.53 & (+0.0) & 99.95 & 1.72 & 1.72 & (+0.0) & Pascal & 99.33 & 0.51 & 0.51 & \textcolor{red}{(+1.2)} & 99.43 & 0.44 & 0.44 & \textcolor{red}{(+1.8)} \\
Central Bikol & 99.31 & 1.67 & 1.68 & (+0.7) & 99.24 & 1.79 & 1.80 & (+0.5) & Assembly & \textcolor{red}{96.88} & 0.63 & 0.65 & \textcolor{red}{(+3.4)} & \textcolor{red}{98.55} & 0.54 & 0.55 & \textcolor{red}{(+2.7)} \\
Pfaelzisch & 99.13 & 2.00 & 2.00 & (+0.4) & 99.09 & 1.98 & 1.99 & (+0.4) & PowerShell & 99.16 & 0.81 & 0.82 & \textcolor{red}{(+1.3)} & 99.25 & 0.73 & 0.75 & \textcolor{red}{(+1.4)} \\
Manipuri & 99.99 & 1.15 & 1.15 & (+0.0) & 99.99 & 1.11 & 1.11 & (+0.0) & Smali & 99.67 & 0.15 & 0.16 & \textcolor{red}{(+3.0)} & 99.68 & 0.28 & 0.28 & (+0.9) \\
Tonga & 99.70 & 1.83 & 1.83 & (+0.1) & 99.60 & 1.95 & 1.96 & (+0.2) & HTML+ERB & 99.74 & 0.48 & 0.48 & \textcolor{red}{(+1.2)} & 99.74 & 0.44 & 0.45 & \textcolor{red}{(+1.8)} \\
Karachay-Balkar & 99.88 & 1.17 & 1.17 & (+0.1) & 99.91 & 1.22 & 1.22 & (+0.1) & Turtle & 99.70 & 0.52 & 0.52 & (+1.0) & 99.79 & 0.48 & 0.48 & (+0.7) \\
Wolof & 99.50 & 2.47 & 2.48 & (+0.2) & 99.53 & 2.48 & 2.48 & (+0.2) & AsciiDoc & 99.65 & 0.73 & 0.74 & (+0.8) & 99.72 & 0.72 & 0.73 & (+0.8) \\
Emilian-Romagnol & 99.34 & 2.24 & 2.25 & (+0.4) & 99.37 & 2.33 & 2.34 & (+0.4) & Smalltalk & \textcolor{red}{98.73} & 0.75 & 0.75 & (+0.6) & 99.45 & 0.61 & 0.62 & \textcolor{red}{(+2.0)} \\
Brahui & 99.81 & 1.37 & 1.37 & (+0.2) & 99.93 & 1.35 & 1.35 & (+0.1) & Twig & 99.57 & 0.35 & 0.36 & \textcolor{red}{(+3.3)} & 99.54 & 0.31 & 0.32 & \textcolor{red}{(+4.7)} \\
Classical Syriac & 100.00 & 1.69 & 1.69 & (+0.0) & 100.00 & 1.59 & 1.59 & (+0.0) & \textbf{Paloma} & \textbf{99.67} & \textbf{0.96} & \textbf{0.96} & \textbf{(+0.67)} & \textbf{99.28} & \textbf{0.98} & \textbf{1.00} & \textbf{(+1.82)} \\
Crimean Tatar (Cyrl) & 99.83 & 1.21 & 1.21 & (+0.1) & 99.87 & 1.26 & 1.26 & (+0.0) & 100 PLs & \textcolor{red}{98.71} & 0.56 & 0.59 & \textcolor{red}{(+4.5)} & 99.17 & 0.50 & 0.52 & \textcolor{red}{(+3.6)} \\
Tahitian & 99.53 & 2.01 & 2.01 & (+0.1) & 99.56 & 2.01 & 2.02 & (+0.1) & 100 Subreddits & 99.85 & 1.01 & 1.01 & (+0.2) & 99.91 & 1.02 & 1.02 & (+0.1) \\
Turkmen (Cyrl) & 99.72 & 1.77 & 1.77 & (+0.1) & 99.90 & 1.57 & 1.57 & (+0.1) & 4chan & 99.62 & 1.02 & 1.03 & (+0.5) & 99.89 & 1.03 & 1.03 & (+0.2) \\
Kachin & 99.70 & 2.15 & 2.15 & (+0.2) & 99.73 & 2.16 & 2.16 & (+0.2) & C4 & 99.89 & 0.82 & 0.82 & (+0.2) & 99.90 & 0.89 & 0.89 & (+0.1) \\
Vlaams & 99.20 & 1.99 & 2.00 & (+0.5) & 99.24 & 2.19 & 2.20 & (+0.4) & C4 100 Domains & 99.88 & 0.77 & 0.77 & (+0.3) & 99.89 & 0.81 & 0.81 & (+0.2) \\
Thado Chin & 99.12 & 2.36 & 2.37 & (+0.4) & 99.15 & 2.41 & 2.42 & (+0.4) & Dolma V1.5 & 99.76 & 0.75 & 0.76 & (+0.5) & 99.78 & 0.75 & 0.76 & (+0.5) \\
Dimli & \textcolor{red}{98.52} & 2.30 & 2.32 & \textcolor{red}{(+1.1)} & \textcolor{red}{98.92} & 2.44 & 2.45 & (+0.6) & Falcon RefinedWeb & 99.86 & 0.88 & 0.88 & (+0.2) & 99.88 & 0.92 & 0.92 & (+0.1) \\
Gronings & 99.38 & 2.34 & 2.34 & (+0.2) & 99.41 & 2.41 & 2.41 & (+0.2) & Gab & 99.26 & 1.48 & 1.50 & \textcolor{red}{(+1.4)} & 99.47 & 1.59 & 1.60 & (+0.6) \\
Southern Altai & 99.72 & 1.21 & 1.21 & (+0.3) & 99.88 & 1.32 & 1.32 & (+0.1) & M2D2 S2ORC & 99.92 & 0.79 & 0.79 & (+0.2) & 99.92 & 0.75 & 0.75 & (+0.3) \\
Ladino & 99.37 & 1.80 & 1.81 & (+0.3) & 99.41 & 1.79 & 1.80 & (+0.3) & M2D2 Wikipedia & 99.87 & 0.78 & 0.78 & (+0.3) & 99.88 & 0.80 & 0.80 & (+0.3) \\
Tornedalen Finnish & 99.21 & 2.09 & 2.10 & (+0.5) & 99.26 & 2.12 & 2.13 & (+0.5) & Manosphere & 99.62 & 1.07 & 1.08 & (+0.5) & 99.61 & 1.09 & 1.10 & (+0.6) \\
Lak & 99.71 & 1.62 & 1.62 & (+0.1) & 99.85 & 1.63 & 1.63 & (+0.1) & mC4 & 99.76 & 0.84 & 0.84 & (+0.4) & 99.83 & 0.92 & 0.92 & (+0.2) \\
Undet. (Newa) & 99.95 & 1.21 & 1.21 & ($-$0.2) & 100.00 & 1.20 & 1.20 & (+0.0) & Penn Treebank & 99.93 & 0.91 & 0.91 & (+0.1) & \textcolor{red}{92.49} & 0.92 & 1.11 & \textcolor{red}{(+20.7)} \\
Malayalam (Latn) & \textcolor{red}{98.92} & 1.90 & 1.91 & (+0.6) & 99.10 & 1.98 & 1.99 & (+0.5) & RedPajama & 99.69 & 0.63 & 0.64 & (+0.9) & 99.71 & 0.64 & 0.64 & \textcolor{red}{(+1.1)} \\
Efik & 99.68 & 2.12 & 2.12 & (+0.2) & 99.67 & 2.12 & 2.12 & (+0.2) & Twitter AAE & 99.22 & 2.21 & 2.22 & (+0.4) & 99.24 & 2.34 & 2.35 & (+0.3) \\
Kölsch & 99.42 & 2.20 & 2.20 & (+0.3) & 99.37 & 2.21 & 2.22 & (+0.3) & WikiText-103 & 99.89 & 0.78 & 0.78 & (+0.2) & 99.88 & 0.79 & 0.79 & (+0.2) \\
Ga & 99.66 & 2.24 & 2.24 & (+0.1) & 99.62 & 2.18 & 2.19 & (+0.1) & &&&&&&&& \\
Yucateco & 99.64 & 1.88 & 1.88 & (+0.3) & 99.70 & 1.83 & 1.83 & (+0.1) & &&&&&&&& \\
Lower Sorbian & 99.50 & 2.03 & 2.04 & (+0.2) & 99.48 & 2.19 & 2.19 & (+0.2) & &&&&&&&& \\
Sango & 99.85 & 2.01 & 2.01 & (+0.1) & 99.86 & 1.97 & 1.98 & (+0.1) & &&&&&&&& \\
Chimborazo Quichua & 99.65 & 1.81 & 1.81 & (+0.2) & 99.62 & 1.79 & 1.79 & (+0.2) & &&&&&&&& \\
\bottomrule
\end{tabular}
\end{table}

\subsection{Limitations}
\label{ssec:dropin_limitations}

\paragraph{Pre-tokenization with lookahead.} Uni-context-gram can only express prefix-consistent tokenization functions (Theorem~\ref{thm:converse}). BPE, WordPiece and Unigram are prefix-consistent in their basic form (Section~\ref{ssec:prefix_consistency}), but the pre-tokenization of some tokenizers is not. The pre-tokenizers of Llama~3 and Qwen~3 contain the pattern \verb/\s+(?!\S)/: a run of whitespace which is followed by non-whitespace leaves its last character to the following pre-token. If this character is not merged into a longer token, for example since a digit follows, or punctuation follows a tab, it becomes a token of its own. Whether the same bytes are segmented into one or two tokens thus depends on what follows them. For example, in tab-indented code such as Go, after a newline (with \tabchar{} denoting a tab):
\begin{center}
\begin{tabular}{@{}ll@{}}
\verb/\t\t\t\tif x {/ & $(\texttt{\tabchar\tabchar\tabchar}, \texttt{\tabchar{}if}, \dots)$ \\
\verb/\t\t\t},/ & $(\texttt{\tabchar\tabchar}, \texttt{\tabchar}, \texttt{\},}, \dots)$ \\
\end{tabular}
\end{center}
The potentials of the tokens after the whitespace only depend on the bytes preceding them, not on their segmentation, so the INT must segment the whitespace in the same way in both cases. In practice, it merges it: across code documents, the number of such sites predicts how many tokens fewer the INT produces than the reference tokenizer almost exactly (Pearson $r = 0.99$). Such merges are costly, since the LLM has never seen a multi-character token of spaces or tabs followed by a token which does not start with whitespace. Merging only these sites in the reference tokenization increases the negative log-likelihood of Llama-3.2-1B by 6.1\% on Go, 84\% of the gap of the INT (7.3\%); similarly, it accounts for 82\% of the gap on PHP and 76\% on SCSS. Outside of code, these sites are rare: we found none in 25k tokens of English text. Llama~3 additionally keeps a pre-token whole if it is in the vocabulary instead of applying the BPE merges, which also violates prefix consistency, but rarely.

\paragraph{Restricted context.} The INT reads the context feature $\kctxI$ only at the longest suffix of the preceding bytes which is in the vocabulary (Section~\ref{ssec:representation}). Llama~3 splits runs of digits into chunks of three from the left, e.g.\ \texttt{8421376} into $(\texttt{842}, \texttt{137}, \texttt{6})$. This is prefix-consistent, but where a chunk ends depends on the number of digits since the start of the run, whereas the longest preceding suffix in the vocabulary spans at most three digits. This causes the largest gap in Table~\ref{tab:dropin}, on Gnuplot (+25.5\%), whose files here mostly consist of tables of long numbers. Qwen~3 splits digits individually and its INT has a gap of only 0.2\% on Gnuplot.

\paragraph{Unreachable tokens.} Qwen~3's vocabulary contains the token \texttt{<unk>}, but its pre-tokenizer always splits this string (here into \texttt{<}, \texttt{unk}, \texttt{>}), so the original tokenizer never produces it. The INT does, presumably because the string is too rare in its training data for it to learn the split. This is why Penn Treebank, where rare words are replaced by a literal \texttt{<unk>}, is an outlier for Qwen3-1.7B in Table~\ref{tab:dropin}. Llama~3 has no such token and is unaffected.

\section{Data Curation for Implicit Neural Tokenizer Training}
\label{appendix:int_data}

\subsection{Tokenizers}
\label{ssec:data_tokenizers}

We obtain tokenizers from the HuggingFace Hub (\href{https://huggingface.co/models}{https://huggingface.co/models}). As a first step, we download the index of 2.95M models,\footnote{Accessed on 31 July 2026.} and filter to exclude models which have not been liked or downloaded to make the subsequent steps faster; this reduces size to 1.65M models. For every model, we then download its tokenizer (if existent), and apply a multi-step filtering pipeline to avoid duplicates and degenerate tokenizers. This pipeline results in 7624 tokenizers in total after filtering and deduplication. From this set, we create training sets of 10, 100, and 1000 tokenizers, as well as an evaluation set of 10 held-out tokenizers. The 10 and 100 tokenizer sets consist of the top 10 and top 100 tokenizers according to the number of likes of the corresponding model, where we choose likes as a proxy for popularity. The 1000 tokenizer set uses the same ordering, but is additionally augmented with the 228 monolingual tokenizers from the Goldfish suite~\citep{chang-etal-2026-goldfish} which cover languages which intersect with our text corpus languages (Section~\ref{ssec:data_texts}) to increase the diversity of the tokenizer mix; the Goldfish augmentation leaves space for the top 772 like-ordered tokenizers in this set. Finally, the 10 held-out tokenizers are chosen to be the top 10 like-ordered tokenizers which do not appear in the training sets.

\paragraph{Tokenizer filtering \& deduplication.} 

Deduplication is not trivial since tokenizers obtained from HuggingFace often vary in surface level details (e.g. truncation behaviour, special tokens, chat template) while being otherwise identical; these should not take up multiple slots in our training and evaluation sets. Furthermore, some tokenizers are not designed for text (e.g., designed for DNA sequences, transcribed audio), while we want to restrict ourselves to tokenization of text. To check adherence of the tokenizers to these desiderata, we collect a small sample of 2000 bytes for every language covered by our text dataset (Section~\ref{ssec:data_texts}). We make substantial use of \textit{normalised bytes}, i.e., the bytes resulting from applying the tokenizers' normaliser (such as NFKC) to the raw text bytes. We first drop BPE tokenizers that use an end-of-word suffix, and then apply the following sequence of filters to remove degenerate tokenizers: (i) can the tokenizer encode the sample texts without error? (ii) do the bytes after normalisation by the tokenizer retain at least 90\% of the length of the original unnormalised bytes (to remove highly destructive normalisation schemes)? (iii) is the sequence of strings resulting from decoding the token IDs back to bytes alignable with the normalised bytes (to remove tokenizers where normalisation and decoding are not consistent)? (iv) do less than 25\% of normalised bytes result in UNK tokens (to remove tokenizers which cannot represent a substantial fraction of the texts).\footnote{Filter (iv) was designed with the intuition that most desirable (even monolingual) tokenizers will avoid UNKs by falling back to the byte-level; this may not always be true and the filter may be stricter than necessary. The 228 Goldfish tokenizers are exempt from filters (ii) and (iv) since they are monolingual by construction.} For tokenizers that survive these filters, we compute a \textit{behavioural fingerprint} by computing a hash of tokenization of the sample corpus. If this hash is a duplicate (if the sample corpus is tokenized in exactly the same way by an already-stored tokenizer), we skip the tokenizer. If not, we retain it.

\subsection{Texts}
\label{ssec:data_texts}

\begin{table}[p]
\centering
\caption{Composition of the training text corpus: share of the total corpus (\%) and whether a Wiktionary word list is available (W.) for every language. 257 languages use external word lists; the remaining languages fall back to word lists naively approximated from the corpus.}
\label{tab:corpus}
\fontsize{5}{6}\selectfont\setlength{\tabcolsep}{1pt}
\begin{tabular}{@{}lrc@{\hspace{0.5em}}lrc@{\hspace{0.5em}}lrc@{\hspace{0.5em}}lrc@{}}
\toprule
Language & \% & W. & Language & \% & W. & Language & \% & W. & Language & \% & W. \\
\midrule
\multicolumn{3}{@{}l}{\textbf{English (FineWeb-HQ)}} & Central Kurdish & 0.21 & \checkmark & Western Panjabi & 0.08 & -- & Dimli & 0.05 & -- \\
English & 20.00 & \checkmark & Najdi Arabic & 0.21 & \checkmark & Sardinian & 0.08 & \checkmark & Gronings & 0.05 & -- \\
\multicolumn{3}{@{}l}{\textbf{FineWeb-2}} & Betawi & 0.21 & \checkmark & Bengali (Latn) & 0.08 & \checkmark & Southern Altai & 0.05 & \checkmark \\
Russian & 2.16 & \checkmark & Maltese & 0.20 & \checkmark & Tunisian Arabic & 0.08 & \checkmark & Ladino & 0.05 & \checkmark \\
Mandarin Chinese & 2.03 & \checkmark & Undet. (Hira) & 0.20 & \checkmark & Seselwa Creole & 0.08 & \checkmark & Tornedalen Finnish & 0.05 & \checkmark \\
German & 1.63 & \checkmark & Esperanto & 0.19 & \checkmark & Tuvinian & 0.08 & \checkmark & Lak & 0.05 & \checkmark \\
Japanese & 1.59 & \checkmark & Lao & 0.19 & \checkmark & Friulian & 0.08 & \checkmark & Undet. (Newa) & 0.05 & \checkmark \\
Spanish & 1.53 & \checkmark & Hausa & 0.19 & \checkmark & Dzongkha & 0.08 & \checkmark & Malayalam (Latn) & 0.05 & \checkmark \\
French & 1.46 & \checkmark & Northern Kurdish & 0.19 & \checkmark & Newari & 0.08 & \checkmark & Efik & 0.05 & \checkmark \\
Italian & 1.29 & \checkmark & Tatar (Cyrl) & 0.18 & \checkmark & Zeeuws & 0.08 & \checkmark & Kölsch & 0.05 & -- \\
Portuguese & 1.19 & \checkmark & Luxembourgish & 0.18 & \checkmark & Lombard & 0.08 & \checkmark & Ga & 0.05 & \checkmark \\
Polish & 1.12 & \checkmark & Fiji Hindi & 0.17 & \checkmark & Lingala & 0.07 & \checkmark & Yucateco & 0.05 & \checkmark \\
Dutch & 1.07 & \checkmark & Yue Chinese & 0.17 & \checkmark & Aragonese & 0.07 & \checkmark & Lower Sorbian & 0.05 & \checkmark \\
Indonesian & 1.00 & \checkmark & Tibetan & 0.17 & \checkmark & Uighur (Cyrl) & 0.07 & \checkmark & Sango & 0.05 & \checkmark \\
Turkish & 0.96 & \checkmark & Sindhi & 0.17 & \checkmark & Bhojpuri & 0.07 & -- & Chimborazo Quichua & 0.05 & -- \\
Vietnamese & 0.95 & \checkmark & Assamese & 0.17 & \checkmark & Sanskrit (Latn) & 0.07 & \checkmark & Arpitan & 0.05 & \checkmark \\
Czech & 0.91 & \checkmark & Plateau Malagasy & 0.17 & -- & Khasi & 0.07 & \checkmark & Livvi & 0.05 & \checkmark \\
Standard Arabic & 0.90 & -- & Dhivehi & 0.17 & \checkmark & Shan & 0.07 & \checkmark & Karelian & 0.05 & \checkmark \\
Korean & 0.90 & \checkmark & Kinyarwanda & 0.16 & \checkmark & Russia Buriat & 0.07 & -- & Sranan Tongo & 0.05 & \checkmark \\
Persian & 0.89 & \checkmark & Scottish Gaelic & 0.16 & \checkmark & Old Norse & 0.07 & \checkmark & Picard & 0.05 & \checkmark \\
Hungarian & 0.88 & \checkmark & Western Frisian & 0.16 & \checkmark & Komi-Zyrian & 0.07 & \checkmark & Venda & 0.05 & \checkmark \\
Swedish & 0.87 & \checkmark & Javanese & 0.16 & \checkmark & Iloko & 0.07 & \checkmark & Lozi & 0.05 & \checkmark \\
Romanian (Latn) & 0.86 & \checkmark & Uighur (Arab) & 0.16 & \checkmark & Chhattisgarhi & 0.07 & \checkmark & Mon & 0.05 & \checkmark \\
Ukrainian & 0.86 & \checkmark & Turkmen (Latn) & 0.16 & \checkmark & Balinese & 0.07 & \checkmark & Paite Chin & 0.05 & \checkmark \\
Norwegian Bokmål & 0.84 & \checkmark & Haitian & 0.15 & \checkmark & Vlax Romani & 0.07 & \checkmark & Bislama & 0.05 & \checkmark \\
Modern Greek & 0.82 & \checkmark & Bashkir & 0.15 & \checkmark & North Ndebele & 0.07 & \checkmark & Veps & 0.05 & \checkmark \\
Thai & 0.81 & \checkmark & Xhosa & 0.15 & \checkmark & Old French & 0.07 & \checkmark & Ligurian & 0.05 & \checkmark \\
Danish & 0.79 & \checkmark & Faroese & 0.15 & \checkmark & Balkan Romani & 0.07 & \checkmark & Venetian & 0.05 & \checkmark \\
Finnish & 0.78 & \checkmark & Cebuano & 0.15 & \checkmark & Fijian & 0.07 & \checkmark & Goan Konkani (Latn) & 0.05 & -- \\
Bulgarian & 0.71 & \checkmark & Eastern Yiddish & 0.15 & -- & Iban & 0.07 & \checkmark & Kuanyama & 0.05 & \checkmark \\
Slovak & 0.70 & \checkmark & Western Armenian & 0.15 & -- & Paraguayan Guaraní & 0.07 & \checkmark & Romanian (Cyrl) & 0.05 & \checkmark \\
Hindi (Deva) & 0.64 & \checkmark & Papiamento & 0.14 & \checkmark & Undet. (Brai) & 0.07 & \checkmark & Abkhazian & 0.05 & \checkmark \\
Lithuanian & 0.60 & \checkmark & Hmong Daw & 0.14 & \checkmark & Avaric & 0.06 & \checkmark & Undet. (Syrc) & 0.05 & \checkmark \\
Bosnian & 0.59 & -- & Zulu & 0.14 & \checkmark & Walloon & 0.06 & \checkmark & Interlingua & 0.05 & \checkmark \\
Hebrew & 0.58 & \checkmark & Maori & 0.14 & \checkmark & Ewe & 0.06 & \checkmark & Tzotzil & 0.05 & \checkmark \\
Bengali (Beng) & 0.57 & \checkmark & Undet. (Mong) & 0.14 & \checkmark & Gilaki & 0.06 & \checkmark & Kaqchikel & 0.05 & \checkmark \\
Slovenian & 0.55 & \checkmark & Hindi (Latn) & 0.14 & \checkmark & Kabardian & 0.06 & \checkmark & \multicolumn{3}{@{}l}{\textbf{Code (The Stack)}} \\
Catalan & 0.54 & \checkmark & Sundanese & 0.13 & \checkmark & Latgalian & 0.06 & \checkmark & JavaScript & 1.34 & -- \\
Standard Estonian & 0.54 & -- & Corsican & 0.13 & \checkmark & Lezghian & 0.06 & \checkmark & HTML & 1.12 & -- \\
Croatian & 0.52 & -- & Nyanja & 0.13 & \checkmark & Sicilian & 0.06 & \checkmark & Java & 0.88 & -- \\
Standard Latvian & 0.51 & -- & Yakut & 0.13 & \checkmark & Scots & 0.06 & \checkmark & Python & 0.70 & -- \\
Standard Malay & 0.49 & -- & Samoan & 0.13 & \checkmark & Piemontese & 0.06 & \checkmark & PHP & 0.68 & -- \\
N. Azerbaijani (Latn) & 0.46 & -- & Undet. (Thai) & 0.13 & \checkmark & Erzya & 0.06 & \checkmark & C & 0.59 & -- \\
Tamil (Taml) & 0.43 & \checkmark & Shona & 0.13 & \checkmark & Twi & 0.06 & -- & C++ & 0.51 & -- \\
Serbian (Cyrl) & 0.43 & -- & Igbo & 0.13 & \checkmark & Kabyle & 0.06 & \checkmark & C\# & 0.48 & -- \\
Tosk Albanian & 0.43 & -- & Southern Sotho & 0.12 & \checkmark & Ingush & 0.06 & \checkmark & TypeScript & 0.42 & -- \\
Urdu (Arab) & 0.39 & \checkmark & Southern Kurdish & 0.12 & \checkmark & Kara-Kalpak & 0.06 & \checkmark & Go & 0.31 & -- \\
Kazakh & 0.39 & \checkmark & Chuvash & 0.12 & \checkmark & Mirandese & 0.06 & \checkmark & YAML & 0.30 & -- \\
Georgian & 0.39 & \checkmark & Tigrinya & 0.12 & \checkmark & Batak Toba & 0.06 & \checkmark & CSS & 0.27 & -- \\
Nepali & 0.39 & -- & Urdu (Latn) & 0.12 & \checkmark & Tamil (Latn) & 0.06 & \checkmark & SQL & 0.15 & -- \\
Marathi & 0.38 & \checkmark & Hawaiian & 0.12 & \checkmark & Võro & 0.06 & \checkmark & Ruby & 0.15 & -- \\
Malayalam (Mlym) & 0.38 & \checkmark & Asturian & 0.12 & \checkmark & Morisyen & 0.06 & \checkmark & Rust & 0.13 & -- \\
Macedonian & 0.36 & \checkmark & Yoruba & 0.12 & \checkmark & Tsonga & 0.06 & \checkmark & Vue & 0.12 & -- \\
Icelandic & 0.36 & \checkmark & Ancient Hebrew & 0.12 & -- & Gagauz & 0.06 & \checkmark & Kotlin & 0.12 & -- \\
Belarusian & 0.34 & \checkmark & South Azerbaijani & 0.12 & -- & Undet. (Hebr) & 0.06 & \checkmark & Swift & 0.11 & -- \\
Telugu (Telu) & 0.33 & \checkmark & Ancient Greek & 0.11 & \checkmark & Southern Uzbek & 0.06 & -- & TeX & 0.10 & -- \\
Undet. (Kana) & 0.33 & \checkmark & Lushai & 0.11 & \checkmark & Adyghe & 0.06 & \checkmark & SCSS & 0.10 & -- \\
Afrikaans & 0.33 & \checkmark & Occitan & 0.11 & \checkmark & N. Azerbaijani (Cyrl) & 0.06 & -- & Shell & 0.09 & -- \\
Filipino & 0.32 & -- & Swiss German & 0.11 & \checkmark & Pedi & 0.06 & \checkmark & Scala & 0.09 & -- \\
Kannada & 0.32 & \checkmark & Low German & 0.11 & \checkmark & Tedim Chin & 0.06 & \checkmark & reStructuredText & 0.08 & -- \\
Gujarati & 0.32 & \checkmark & Sanskrit (Deva) & 0.11 & \checkmark & E. Canadian Inuktitut & 0.06 & -- & Unity3D asset & 0.07 & -- \\
Galician & 0.31 & \checkmark & Ossetian & 0.11 & \checkmark & Panjabi (Latn) & 0.06 & \checkmark & Gettext catalog & 0.07 & -- \\
Burmese & 0.31 & \checkmark & Angika & 0.11 & \checkmark & Kashubian & 0.06 & \checkmark & Dart & 0.07 & -- \\
Moroccan Arabic & 0.30 & \checkmark & Northern Sami & 0.10 & \checkmark & Tswana & 0.06 & \checkmark & INI & 0.07 & -- \\
Halh Mongolian & 0.30 & -- & Neapolitan & 0.10 & \checkmark & Silesian & 0.06 & \checkmark & Lua & 0.06 & -- \\
Undet. (Grek) & 0.29 & \checkmark & Rusyn & 0.10 & \checkmark & Goan Konkani (Deva) & 0.06 & -- & JSX & 0.06 & -- \\
Armenian & 0.29 & \checkmark & Rundi & 0.10 & -- & Congo Swahili & 0.06 & -- & Perl & 0.05 & -- \\
Khmer & 0.28 & \checkmark & N. Levantine Arabic & 0.10 & \checkmark & Mesopotamian Arabic & 0.06 & \checkmark & Haskell & 0.05 & -- \\
Undet. (Cyrl) & 0.28 & \checkmark & Breton & 0.10 & \checkmark & Ido & 0.06 & \checkmark & Gnuplot & 0.05 & -- \\
N. Uzbek (Latn) & 0.27 & -- & Hakha Chin & 0.10 & \checkmark & Falam Chin & 0.06 & \checkmark & Groff & 0.05 & -- \\
Basque & 0.27 & \checkmark & Bavarian & 0.09 & \checkmark & Ndonga & 0.06 & \checkmark & Diff & 0.04 & -- \\
Sinhala & 0.27 & \checkmark & West Central Oromo & 0.09 & -- & Kumyk & 0.06 & \checkmark & KiCad & 0.04 & -- \\
N. Uzbek (Cyrl) & 0.27 & -- & Romansh & 0.09 & \checkmark & Wu Chinese & 0.06 & -- & Mathematica & 0.04 & -- \\
Latin & 0.26 & \checkmark & Kalaallisut & 0.09 & \checkmark & Western Mari & 0.06 & \checkmark & PostScript & 0.04 & -- \\
Panjabi (Guru) & 0.25 & \checkmark & Hiligaynon & 0.09 & \checkmark & Central Bikol & 0.06 & \checkmark & Makefile & 0.04 & -- \\
Kirghiz & 0.25 & \checkmark & Udmurt & 0.09 & \checkmark & Pfaelzisch & 0.06 & -- & Eagle & 0.04 & -- \\
Swahili & 0.25 & -- & Upper Sorbian & 0.09 & \checkmark & Manipuri & 0.06 & \checkmark & Julia & 0.04 & -- \\
Norwegian Nynorsk & 0.24 & \checkmark & Maithili & 0.09 & \checkmark & Tonga & 0.06 & \checkmark & Fortran & 0.04 & -- \\
Middle High German & 0.24 & \checkmark & Eastern Mari & 0.09 & \checkmark & Karachay-Balkar & 0.05 & \checkmark & Pascal & 0.03 & -- \\
Odia & 0.24 & -- & Telugu (Latn) & 0.09 & \checkmark & Wolof & 0.05 & \checkmark & Assembly & 0.03 & -- \\
Tajik & 0.24 & \checkmark & Limburgan & 0.09 & \checkmark & Emilian-Romagnol & 0.05 & -- & PowerShell & 0.03 & -- \\
Welsh & 0.23 & \checkmark & Uighur (Latn) & 0.09 & \checkmark & Brahui & 0.05 & \checkmark & Smali & 0.03 & -- \\
Egyptian Arabic & 0.23 & \checkmark & Kirmanjki & 0.09 & -- & Classical Syriac & 0.05 & \checkmark & HTML+ERB & 0.03 & -- \\
Serbian (Latn) & 0.23 & -- & Tatar (Latn) & 0.09 & \checkmark & Crimean Tatar (Cyrl) & 0.05 & \checkmark & Turtle & 0.03 & -- \\
Somali & 0.22 & \checkmark & Crimean Tatar (Latn) & 0.08 & \checkmark & Tahitian & 0.05 & \checkmark & AsciiDoc & 0.03 & -- \\
Irish & 0.22 & \checkmark & Chechen & 0.08 & \checkmark & Turkmen (Cyrl) & 0.05 & \checkmark & Smalltalk & 0.03 & -- \\
Amharic & 0.21 & \checkmark & Ganda & 0.08 & \checkmark & Kachin & 0.05 & \checkmark & Twig & 0.03 & -- \\
Southern Pashto & 0.21 & -- & Gurani & 0.08 & \checkmark & Vlaams & 0.05 & \checkmark & & & \\
Narom & 0.21 & \checkmark & Undet. (Deva) & 0.08 & \checkmark & Thado Chin & 0.05 & -- & & & \\
\bottomrule
\end{tabular}
\end{table}

We train the INTs to emulate the reference tokenization functions on a collection of 22B bytes total, covering English (20\%), 300 non-English natural languages (70\%) and 50 programming languages (10\%). We select the 300 non-English languages with the largest compressed size\footnote{We believe compressed size is an adequate proxy for language coverage since it to some extent compensates for the differences in information density and encoding efficiency across languages.} in FineWeb-2~\citep{penedo2025fineweb2pipelinescale} and the 50 programming languages with the largest compressed size in the deduplicated version of The Stack~\citep{Kocetkov2022TheStack}. Within the multilingual and code splits, we allocate bytes across languages by exponentially smoothing~\citep[as in XLM-R;][]{conneau-etal-2020-unsupervised} the total compressed sizes per language and rescaling to our byte budget. We smooth with $\alpha_\text{Multilingual}{=}0.3$ for the multilingual data and $\alpha_\text{Code}{=}0.8$ for the programming language data. We then fetch 20B total bytes across FineWeb-HQ~\citep{messmer2025multilingdatacomp} for English, FineWeb-2 for the multilingual split and the deduplicated The Stack data for code.

\paragraph{Breaking Zipf's Law.} We obtain an additional 2B bytes in a separate way. Per Zipf's Law~\citep{zipf1949human}, the distribution of the words in a standard text corpus like the ones above will be heavily skewed towards common words. This is suboptimal for our goal: many tokenizers place boundaries between words as a part of pre-tokenization; distinct occurrences of the same word are then tokenized in the same way. Common words will thus occupy a large fraction of every batch (typically with the same labels) and the long tail of words will be just that --- a long tail --- which we found to cause issues in mimicking the reference tokenization of rare words. We thus augment the text data with words obtained from word lists extracted from Wiktionary via wiktextract~\citep[as distributed by \href{https://kaikki.org}{https://kaikki.org};][]{ylonen-2022-wiktextract}, whenever available for a language. If not, we create an approximate word list ourselves by extracting words from the corresponding text data using a Unicode word regular expression. We then form 2B bytes of synthetic data consisting of words sampled proportional to $(f(\text{word}) + 1)^{\alpha_\text{Word}}$ where $f(\text{word})$ is the frequency of the word in the text corpus of the corresponding language and $\alpha_\text{Word}=0.3$. The word data uses the same language proportions as the text data and leads to a corpus with 22B bytes total. For INT training, we oversample the word data by $10\times$, i.e., the INT tokenization function is trained on 50\% random word sequences and 50\% coherent texts.

\paragraph{Sampling reference tokenizations.} Since the INT tokenization function training data consists of reference token sequences, we need to decide how to pair texts with reference tokenizers to produce these token sequences. Independently sampling a text and a tokenizer would likely lead to many token sequences with low compression (e.g., if the tokenizer does not cover the language well, producing near-byte-level sequences). At the same time, we believe that reference token sequences with longer tokens on average are harder to mimic. We thus sample (tokenizer, language) pairs from a matrix with entries proportional to $\mathop{\mathbb{E}}_{\str \sim \mathcal{D}_i}[\frac{|\str|}{|T_j(\str)|}]^{\alpha_{\text{Tokenizer}}}$, where $\mathcal{D}_i$ is the $i$-th language's text data. The tokenizer marginal is rescaled to the uniform prior, the language marginal is rescaled to the language proportions of the text data, and $\alpha_{\text{Tokenizer}} = 2$. This has the effect of upsampling (tokenizer, language) pairs which achieve high compression while preserving the corpus' language proportions and keeping the total number of training token sequences uniform across tokenizers.

Table~\ref{tab:corpus} shows the composition of the text corpus.

\subsection{Vocabularies}
\label{ssec:data_vocab}

Per Appendix~\ref{appendix:int_objective}, we uniformly sample nodes from the reference vocabulary tries to train on. We achieve this in practice by creating a dataset containing the packed and shuffled byte prefixes of every node across all tokenizers. This assigns higher weight to larger vocabularies since they will take up a larger fraction of the training data. This is desired: larger vocabularies are harder to memorise, so they should be trained on more. However, in the most extreme cases, it can cause problems: for example, a vocabulary of size 256 (only bytes) would take up a fraction of only ${\approx}1{/}1000$ of the training data of a standard subword tokenizer with a node count of the order of ${\approx}260$k. For tokenizers with fewer nodes than $N_{\mathrm{MinNodes}} = 0.2 \times\operatorname{median}(\{|\pref(\vocab_i)| \text{ for $i$ in $\{0,\dots,\Nref-1\}$}\})$, we upsample to $N_{\mathrm{MinNodes}}$ nodes to counteract this effect for the tail of vocabularies with few nodes.

\section{Implicit Neural Tokenizer Details}
\label{appendix:int_details}

This appendix describes the backbone and its heads (Appendix~\ref{appendix:int_backbone}), how an INT reconstructs a tokenizer from them (Appendix~\ref{appendix:reconstruction}), and how we train it on the reference tokenizers (Appendix~\ref{appendix:int_objective}).

\subsection{Architecture}
\label{appendix:int_backbone}

\begin{figure}
    \centering
    \includegraphics[width=1.0\linewidth]{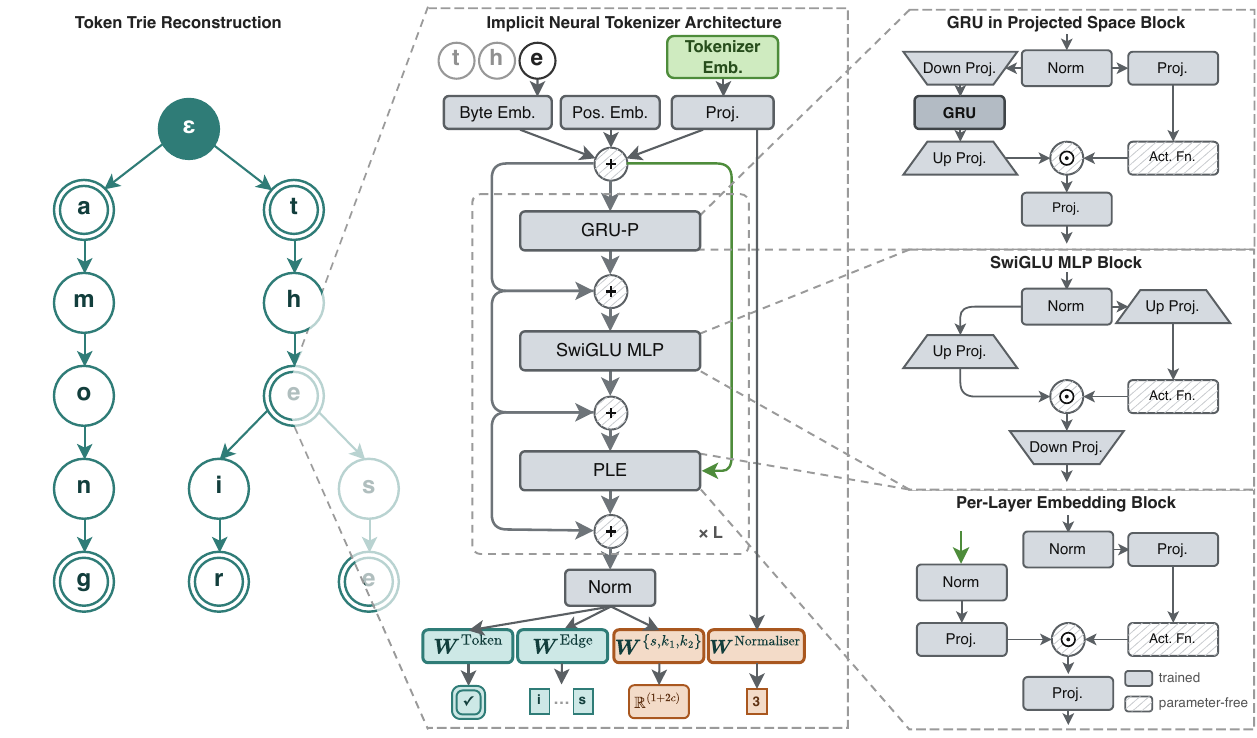}
    \caption{At inference time, an Implicit Neural Tokenizer reconstructs a token trie (\textit{left}) based on predictions for every node from a neural network with specialised architecture (\textit{middle and right}).}
    \label{fig:backbone_arch}
\end{figure}

The backbone $\backbone$ is a stack of residual layers with pre-normalisation~\citep{xiong2020layer}, each consisting of three blocks (Figure~\ref{fig:backbone_arch}). Its input at every position is the sum of a byte embedding, a learned absolute position embedding and a linear projection of the tokenizer embedding $\emb$. Since the backbone largely determines reconstruction speed, we depart from the standard Transformer layer where this makes inference faster.

\paragraph{GRU in projected space.} The first block mixes information across bytes, taking the role of attention. BFS branches out to many continuations of every node, and batching them requires copying each node's cache state, so the cache must be small. We thus use a Gated Recurrent Unit~\citep[GRU;][]{cho2014learning} with a small state size $d_{\mathrm{State}}$, preceded by a linear down-projection from the residual stream and followed by an up-projection back to it, wrapped in a Griffin-style SiLU gate and output projection~\citep{de2024griffin}. The down-projection costs little accuracy but keeps inference from being bottlenecked by memory copies.

\paragraph{SwiGLU MLP.} The second block is a standard SwiGLU MLP~\citep{shazeer2020glu}.

\paragraph{Per-layer embeddings.} The third block is a variant of Per-Layer Embeddings~\citep[PLEs;][]{sanseviero2025gemma3n}: a projection of the byte, position and tokenizer embeddings, gated element-wise by the residual stream. We hypothesise that this helps by reinforcing the conditioning on these inputs in a network of fairly small capacity. Unlike standard PLEs, the embedding tables are shared across layers, since they are too small for per-layer copies to add notable expressivity.

\paragraph{Heads.} After a final normalisation, three linear heads read the backbone state $h_\theta(\node, \emb)$: one with $|\alphabet|$ outputs for $\Fedge$, one with a single output for $\Ftoken$, and one with $1 + 2c$ outputs for $\sint$, $\ktokI$ and the context feature that a token provides to the token following it, so that $\kctxI(\str_{<j}, \emb)$ is this output at $\node^\star_j$. The normaliser head $\Fnorm$ (Appendix~\ref{appendix:int_objective}) reads the projected tokenizer embedding directly.

\subsection{Reconstruction}
\label{appendix:reconstruction}

\paragraph{Vocabulary.} We assume that $\alphabet \subseteq \vocab$, i.e., that all single bytes are tokens, so BFS starts from the 256 single-byte nodes; otherwise, a special state $\backbone(\epsilon, \emb)$ would be needed to predict them. BFS then proceeds depth by depth (up to a maximum depth of 128 bytes): every node extends its parent's GRU cache by one byte, so it costs one step of the backbone, batched over all nodes of the same depth. Each node $\node$ carries a cumulative path score $q(\node)$, defined recursively by $q(\node) = 1$ for $\node \in \alphabet$ and $q(\node a) = q(\node)\,\Fedge(\node, \emb)_a$. Deterministic BFS expands the edge to $\node a$ if $q(\node a) \ge 1/2$, and makes $\node$ a token if $\node$ is a leaf, or if $q(\node)\,\Ftoken(\node, \emb) \ge 1/2$. $\Ftoken$ thus only labels non-root interior nodes: single bytes and leaves are always tokens, so labelling them as well would let several $(\Fedge, \Ftoken)$ assignments describe the same vocabulary. Labelling only non-root interior nodes makes the visited trie equal to $\pref(\vocab)$ and the correspondence to vocabularies one-to-one, so the density of a vocabulary under $\intF^\beta(\emb)$ is well-defined, as needed for the policy gradient with respect to $\theta$ (Section~\ref{ssec:e2e}).

For stochastic reconstruction $\intF^\beta(\emb)$ at temperature $\beta > 0$, we define the reach probability $r_\beta(q) \coloneqq \operatorname{sigmoid}(\operatorname{logit}(q)/\beta)$. Below a visited node $\node$ with path score $q(\node)$, BFS keeps each outgoing edge $a \in \alphabet$ with probability
\begin{equation*}
p_\beta(\node \to \node a) = \frac{r_\beta\big(q(\node)\,\Fedge(\node, \emb)_a\big)}{r_\beta\big(q(\node)\big)},
\end{equation*}
and, if $\node$ is a non-root interior node (having at least one sampled child), emits $\node$ as a token with probability $r_\beta\big(q(\node)\,\Ftoken(\node, \emb)\big) / r_\beta\big(q(\node)\big)$; leaves of the sampled trie are always emitted as tokens. The marginal probability of reaching any node $\node$ is $r_\beta(q(\node))$: as $\beta \to 0$, $r_\beta(q) \to \mathbbm{1}[q > 1/2]$, recovering the deterministic path-score BFS exactly (whereas tempering individual edge logits independently would converge to per-edge thresholding $\Fedge(\node, \emb)_a > 1/2$). At $\beta = 1$, $r_1(q) = q$, so the parent score cancels and every edge and interior-node decision reduces to an independent Bernoulli draw with its local probability $\Fedge(\node, \emb)_a$ or $\Ftoken(\node, \emb)$. We analyse training with stochastic vocabulary reconstructions in Appendix~\ref{appendix:pg_ablation} but use deterministic reconstructions for our main experiments.

\paragraph{Tokenization function.} At every token, BFS also stores the outputs of the score head, which gives a $|\vocab| \times (1 + 2c)$ table alongside the vocabulary. To tokenize a string $\str$, we look up $\sint$ and $\ktokI$ of every candidate token and $\kctxI$ of the longest token ending at every position, and maximise the \ref{eq:unicontextgram} objective with the Viterbi algorithm~\citep{viterbi1967error}; no neural network runs at tokenization time. For stochastic tokenization at temperature $\beta > 0$ (Section~\ref{ssec:e2e}), we sample from $p_\theta^\beta(\cdot \mid \str, \emb, \vocab)$ using forward-filtering backward-sampling~\citep{scott2002bayesian}, and compute its exact log-likelihood via the forward algorithm.

There is no separate pre-tokenizer in our tokenization function: many tokenizers first split the text into coarse segments, often with a regular expression, and tokenize each segment separately~\citep[see][]{mielke2021between}. We treat this \textit{pre-tokenization} as part of the tokenization function, so $\intG$ learns to approximate both. This is not always exactly possible (Appendix~\ref{ssec:dropin_limitations}).

\subsection{Training}
\label{appendix:int_objective}

\paragraph{Vocabulary loss.} We train the vocabulary heads with teacher forcing along paths through the reference trie, computing the per-label mean binary cross-entropy across the $|\alphabet|$ outgoing-edge labels and the interior-node token label:
\begin{equation*}
\begin{split}
\Lvocab_i = \frac{1}{|\alphabet| + 1} \Bigg( &\mathop{\mathbb{E}}_{\node \sim q_i,\, \bm{v} \preceq \node} \bigg[ \sum_{a \in \alphabet}\ell_{\text{BCE}}\big(\Fedge(\bm{v}, \embs_i)_a, \mathbbm{1}[\bm{v}a \in \pref(\vocab_i)]\big) \bigg] \\
&+ \mathop{\mathbb{E}}_{\node \sim q_i,\, \bm{v} \preceq \node} \Big[ \ell_\text{BCE}\big(\Ftoken(\bm{v}, \embs_i), \mathbbm{1}[\bm{v} \in \vocab_i]\big) \cdot w(\bm{v}) \Big] \Bigg),
\end{split}
\end{equation*}
where the expectations average uniformly over path positions $\bm{v} \preceq \node$, and $w(\bm{v})$ zeros out the token loss at single-byte roots and leaves (Appendix~\ref{appendix:reconstruction}) and is otherwise set to a constant such that $\mathop{\mathbb{E}}[w(\bm{v})] = 1$ (so the second term is the mean BCE over non-root interior nodes). $q_i$ draws a node uniformly from the trie $\pref(\vocab_i)$ and appends an absorbing \textit{dead state}: a byte $a$ drawn uniformly from those with $\node a \notin \pref(\vocab_i)$, if there is one. Without dead states, a single wrong edge prediction at inference time would lead to a prefix never seen in training, which could grow a large spurious subtree; with them, the backbone learns to predict no edges for off-trie prefixes.

\paragraph{Tokenization function loss.} We maximise the likelihood of the reference tokenization $T_i(\str)$ under $p_\theta$ (Section~\ref{ssec:representation}), computing its normaliser with the forward algorithm. Since every segmentation of $\str$ covers the same bytes, $p_\theta$ is invariant to shifts $\psi_\theta(\tok, j \mid \str, \emb) \to \psi_\theta(\tok, j \mid \str, \emb) + y |\tok|$ for any $y \in \mathbb{R}$, so the potentials can drift along this direction during training.\footnote{This can be thought of as invariance to adding a constant extra cost to traversing any byte, i.e. a segment covering $|\tok|$ bytes would have an extra cost $y |\tok|$ ($y$ for every byte). A constant cost for every byte does not change the optimum since the same cost has to be paid by every segmentation that reaches from the first to the last byte since every byte is covered and no byte is repeated.} Large potentials cause failures due to floating-point rounding, so we remove the invariance with a small $\ell_2$ penalty,
\begin{equation*}
\Ltok_i = \mathop{\mathbb{E}}_{\str}\left[
-\frac{1}{|T_i(\str)|}\log p_\theta(T_i(\str) \mid \str, \embs_i)
\;+\; \frac{w_\Omega}{|C_i(\str)|} \sum_{(\tok, j) \in C_i(\str)} \psi_\theta(\tok, j \mid \str, \embs_i)^2
\right],
\end{equation*}
where $C_i(\str)$ is the set of candidate tokens, i.e., all $(\tok, j)$ such that $\tok \in \vocab_i$ occurs in $\str$ at position $j$, and $w_\Omega = 10^{-3}$ (in mini-batches, both terms are normalised by the total number of reference tokens and candidate tokens across the batch, respectively).

\paragraph{Normaliser loss.} Many subword tokenizers normalise the text before tokenizing it~\citep[e.g., using NFKC;][]{unicode-normalization}. So that $\emb$ fully characterises a tokenizer, a classification head $\Fnorm(\emb) \in \mathbb{R}^{N_{\mathrm{Normaliser}}}$ outputs logits over the normalisers from the tokenizer embedding, trained with a cross-entropy loss $\mathcal{L}^\text{Normaliser}_i$. $N_{\mathrm{Normaliser}}$ is small, since many tokenizers share a normaliser.

\paragraph{Overall objective.} The overall loss is
\begin{equation*}
\Lint = \mathop{\mathbb{E}}_{i}\left[w_\text{Vocab} \Lvocab_i + w_\text{Tok Fun.} \Ltok_i + \mathcal{L}^\text{Normaliser}_i\right],
\end{equation*}
which we estimate from mini-batches packing many paths and texts across tokenizers into fixed-length chunks. We set $w_\text{Vocab} = 20$ and $w_\text{Tok Fun.} = 1$ (Appendix~\ref{appendix:hparams}).

\section{Uni-context-gram Expresses Exactly the Prefix-Consistent Tokenization Functions}
\label{appendix:prefix_consistent_approx}

Here, we prove that Uni-context-gram with $c \geq |\vocab|$ can express all common tokenization functions in their basic form (e.g., BPE, Unigram, WordPiece; but see Appendix~\ref{ssec:dropin_limitations} for pre-tokenization) since it can express the broader class of \textit{prefix-consistent} tokenization functions (Theorem~\ref{thm:local_unigram_prefix_consistent}). We also prove the converse: every tokenization function which Uni-context-gram can express is prefix-consistent since Uni-context-gram is itself prefix-consistent (Theorem~\ref{thm:converse}).

\begin{notation}
We recall the objects from Sections~\ref{sec:bg} and~\ref{ssec:representation} which this appendix relies on (\textit{top}) and introduce the additional notation it needs (\textit{bottom}).

\smallskip
\begin{tabular}{@{}p{0.16\linewidth}p{0.80\linewidth}@{}}
$\str \in \alphabet^\star$, $\str_{<j}$ & A string of bytes; the bytes of $\str$ preceding position $j$. \\
$\tok \in \vocab$ & A token, i.e., a non-empty string of bytes in the finite vocabulary $\vocab \subseteq \alphabet^+$. \\
$\oplus$ & Concatenation of strings. \\
$\seq \in \segs(\str)$ & A segmentation of $\str$: a sequence of tokens $(\seq_0, \dots, \seq_{N-1})$ which concatenate to $\str$. \\
$T$, $T(\str)$ & The tokenization function; the one segmentation of $\str$ it selects, called the \textit{canonical} tokenization of $\str$. \\
$s$, $\ktok$, $\kctx$ & The Uni-context-gram token score $s(\tok) \in \mathbb{R}$, token feature $\ktok(\tok) \in \mathbb{R}^c$ and context feature $\kctx(\str_{<j}) \in \mathbb{R}^c$ of the bytes preceding a token which starts at position $j$. Here, they are arbitrary functions rather than backbone outputs, so we drop $\emb$ and the colour. \\
\midrule
$\epsilon$, $()$ & The empty string and the empty token sequence. Since tokens are non-empty, $T(\epsilon) = ()$. \\
$\seq \mathbin{\Vert} \tok$ & The token sequence $\seq$ with the token $\tok$ appended, i.e., $(\seq_0, \dots, \seq_{N-1}, \tok)$. \\
$\bm{p}_k$ & The bytes preceding the token $\seq_k$ in a segmentation $\seq$ of $\str$, i.e., $\bm{p}_k \coloneqq \seq_0 \oplus \dots \oplus \seq_{k-1}$ for $0 \leq k \leq N$. In particular, $\bm{p}_0 = \epsilon$, $\bm{p}_{k+1} = \bm{p}_k \oplus \seq_k$ and $\bm{p}_N = \str$. If $\seq_k$ starts at position $j$, then $\bm{p}_k = \str_{<j}$ is the context of $\seq_k$. \\
$\operatorname{score}(\seq)$ & $\sum_{k=0}^{N-1} \big( s(\seq_k) + \ktok(\seq_k)^\top \kctx(\bm{p}_k) \big)$, the \ref{eq:unicontextgram} objective of a segmentation $\seq$: every token is scored given its context. Uni-context-gram tokenizes $\str$ as the segmentation in $\segs(\str)$ with the highest score. \\
\end{tabular}
\end{notation}

\begin{definition}[Prefix Consistency]
\label{def:prefix_consistency}
A tokenization function $T: \alphabet^\star \to \vocab^\star$ is \emph{prefix-consistent} if for every string $\str \in \alphabet^\star$ with canonical tokenization $T(\str) = (\seq_0, \dots, \seq_{N-1})$ and every $0 \leq m < N$,
\begin{equation*}
T(\seq_0 \oplus \dots \oplus \seq_m) = (\seq_0, \dots, \seq_m).
\end{equation*}
\end{definition}

That is, truncating a canonical tokenization after any of its tokens yields the canonical tokenization of the truncated string. Prefix consistency only concerns truncation at boundaries of the \textit{canonical} tokenization: it does not require $T(\str_{<i})$ to be a prefix of $T(\str)$ for arbitrary $i$. This stronger property has been referred to as \textit{incrementality}~\citep{pagnoni-etal-2025-byte} and typically does not hold for subword tokenizers.

We now show that Uni-context-gram can express any prefix-consistent tokenization function.

\begin{theorem}
\label{thm:local_unigram_prefix_consistent}
Let $(\vocab, T)$ be a tokenizer with a prefix-consistent tokenization function $T$. Then, for $c = |\vocab|$, there exist $s: \vocab \to \mathbb{R}$, $\ktok: \vocab \to \mathbb{R}^c$ and $\kctx: \alphabet^\star \to \mathbb{R}^c$ such that for every $\str \in \alphabet^\star$, the canonical tokenization $T(\str)$ is the unique maximiser of the \ref{eq:unicontextgram} objective.
\end{theorem}

The proof is constructive and rests on a single local test, which we define first (Definition~\ref{def:canonical_extension}). We then state our choice of $s$, $\ktok$ and $\kctx$ (Construction~\ref{con:canonical_extension}), illustrate it (Example~\ref{ex:baaa}), and finally prove that it has the property claimed by Theorem~\ref{thm:local_unigram_prefix_consistent}. Notably, we do not make a claim on the \textit{learnability} of this construction (i.e., whether there exists a training dataset through which some learning procedure would arrive at it).

\begin{definition}[Canonical Extension, Violation]
\label{def:canonical_extension}
A token $\tok \in \vocab$ \emph{canonically extends} a string $\bm{p} \in \alphabet^\star$ if appending $\tok$ to the canonical tokenization of $\bm{p}$ yields the canonical tokenization of $\bm{p} \oplus \tok$, i.e., if
\begin{equation*}
T(\bm{p} \oplus \tok) = T(\bm{p}) \mathbin{\Vert} \tok.
\end{equation*}
A token $\seq_k$ of a segmentation $\seq$ is a \emph{violation} if it does not canonically extend the bytes $\bm{p}_k$ preceding it.
\end{definition}

\begin{construction}
\label{con:canonical_extension}
Enumerate the vocabulary as $\vocab = \{\tok^{(1)}, \dots, \tok^{(c)}\}$, so that $c = |\vocab|$. We set the token score to zero, let $\ktok$ be the one-hot encoding of the token's index, and let $\kctx$ record, with one entry per token, whether the token canonically extends the context:
\begin{align*}
s(\tok^{(i)}) &\coloneqq 0,\\[2pt]
\ktok(\tok^{(i)})_\ell &\coloneqq
\begin{cases}
1 & \text{if } \ell = i,\\
0 & \text{otherwise},
\end{cases}\\[2pt]
\kctx(\bm{p})_i &\coloneqq
\begin{cases}
0 & \text{if } \tok^{(i)} \text{ canonically extends } \bm{p},\\
-1 & \text{otherwise},
\end{cases}
\end{align*}
for all $i, \ell \in \{1, \dots, c\}$ and all strings $\bm{p} \in \alphabet^\star$.
\end{construction}

The one-hot vector $\ktok(\tok^{(i)})$ selects entry $i$ of $\kctx(\bm{p})$. A token $\tok$ with context $\bm{p}$ thus contributes
\begin{equation*}
s(\tok) + \ktok(\tok)^\top \kctx(\bm{p}) =
\begin{cases}
0 & \text{if } \tok \text{ canonically extends } \bm{p},\\
-1 & \text{otherwise}
\end{cases}
\end{equation*}
to the score, and the score of a segmentation is minus its number of violations:
\begin{equation*}
\operatorname{score}(\seq) = \sum_{k=0}^{N-1} \ktok(\seq_k)^\top \kctx(\bm{p}_k)
= -\left|\left\{k : \seq_k \text{ is a violation}\right\}\right|.
\end{equation*}

\begin{example}
\label{ex:baaa}
Consider a BPE tokenizer with the vocabulary $\{\texttt{a}, \texttt{b}, \texttt{aa}, \texttt{ba}\}$ which merges $(\texttt{a}, \texttt{a})$ before $(\texttt{b}, \texttt{a})$. An $\texttt{a}$ after a $\texttt{b}$ is then only merged with the $\texttt{b}$ if no further $\texttt{a}$ follows: $T(\texttt{ba}) = (\texttt{ba})$, but $T(\texttt{baa}) = (\texttt{b}, \texttt{aa})$ and $T(\texttt{baaa}) = (\texttt{b}, \texttt{aa}, \texttt{a})$. The string $\texttt{baaa}$ has five segmentations. For each of their violations, we state the test of Definition~\ref{def:canonical_extension} which fails:
\begin{center}
\begin{tabular}{@{}lll@{}}
Segmentation & Violations & Score \\
\midrule
$(\texttt{b}, \texttt{aa}, \texttt{a})$ & none & $\phantom{-}0$ \\
$(\texttt{ba}, \texttt{aa})$ & $T(\texttt{baaa}) \neq T(\texttt{ba}) \mathbin{\Vert} \texttt{aa}$ & $-1$ \\
$(\texttt{ba}, \texttt{a}, \texttt{a})$ & $T(\texttt{baa}) \neq T(\texttt{ba}) \mathbin{\Vert} \texttt{a}$ & $-1$ \\
$(\texttt{b}, \texttt{a}, \texttt{aa})$ & $T(\texttt{ba}) \neq T(\texttt{b}) \mathbin{\Vert} \texttt{a}$ and $T(\texttt{baaa}) \neq T(\texttt{ba}) \mathbin{\Vert} \texttt{aa}$ & $-2$ \\
$(\texttt{b}, \texttt{a}, \texttt{a}, \texttt{a})$ & $T(\texttt{ba}) \neq T(\texttt{b}) \mathbin{\Vert} \texttt{a}$ and $T(\texttt{baa}) \neq T(\texttt{ba}) \mathbin{\Vert} \texttt{a}$ & $-2$ \\
\end{tabular}
\end{center}
The canonical tokenization $(\texttt{b}, \texttt{aa}, \texttt{a})$ is the only segmentation without violations and thus the unique maximiser. Unigram cannot express this tokenizer, since its token scores $s$ would have to satisfy
\begin{align*}
s(\texttt{ba}) &> s(\texttt{b}) + s(\texttt{a}) && \text{so that } (\texttt{ba}) \text{ scores higher than } (\texttt{b}, \texttt{a}),\\
s(\texttt{b}) + s(\texttt{aa}) + s(\texttt{a}) &> s(\texttt{ba}) + s(\texttt{aa}) && \text{so that } (\texttt{b}, \texttt{aa}, \texttt{a}) \text{ scores higher than } (\texttt{ba}, \texttt{aa}).
\end{align*}
Cancelling $s(\texttt{aa})$ in the second inequality leaves $s(\texttt{b}) + s(\texttt{a}) > s(\texttt{ba})$, which contradicts the first. Uni-context-gram can express it because the score of a token may depend on the bytes preceding it: in $(\texttt{ba}, \texttt{aa})$, the token $\texttt{ba}$ is not a violation, since $T(\texttt{ba}) = (\texttt{ba})$, but the following token $\texttt{aa}$ is.
\end{example}

\begin{proof}[Proof of Theorem~\ref{thm:local_unigram_prefix_consistent}]
Fix a string $\str$. No segmentation of $\str$ scores above $0$, and a segmentation scores $0$ exactly if it has no violations. It therefore suffices to show that $T(\str)$ is the only segmentation of $\str$ without violations: $T(\str)$ then scores $0$ while every other segmentation scores at most ${-}1$, so $T(\str)$ is the unique maximiser. We show the two halves of this claim separately:
\begin{enumerate}
\item[(i)] the canonical tokenization $T(\str)$ has no violations, and
\item[(ii)] every segmentation of $\str$ without violations is the canonical tokenization $T(\str)$.
\end{enumerate}
Both halves revolve around the same property of a segmentation $\seq = (\seq_0, \dots, \seq_{N-1})$ of $\str$, namely that its first $k$ tokens are the canonical tokenization of the bytes they cover:
\begin{equation}
\tag{$\star$}
\label{eq:canonical_prefixes}
T(\bm{p}_k) = (\seq_0, \dots, \seq_{k-1}) \quad \text{for all } 0 \leq k \leq N.
\end{equation}

\textit{(i) The canonical tokenization has no violations.} Let $\seq = T(\str)$. Then (\ref{eq:canonical_prefixes}) holds: for $k = 0$ it reads $T(\epsilon) = ()$, and for $k \geq 1$ it is precisely prefix consistency (Definition~\ref{def:prefix_consistency} with $m = k - 1$). Now consider any token $\seq_k$. By (\ref{eq:canonical_prefixes}), the bytes $\bm{p}_k$ preceding it are canonically tokenized as $(\seq_0, \dots, \seq_{k-1})$, and the bytes up to and including it, $\bm{p}_{k+1} = \bm{p}_k \oplus \seq_k$, as $(\seq_0, \dots, \seq_k)$. The latter is the former with $\seq_k$ appended, so
\begin{equation*}
T(\bm{p}_k \oplus \seq_k) = (\seq_0, \dots, \seq_k) = T(\bm{p}_k) \mathbin{\Vert} \seq_k.
\end{equation*}
That is, $\seq_k$ canonically extends $\bm{p}_k$ and is not a violation.

\textit{(ii) A segmentation without violations is the canonical tokenization.} Let $\seq \in \segs(\str)$ have no violations, so that every token $\seq_k$ canonically extends $\bm{p}_k$. This lets us build up the canonical tokenization of $\str$ one token at a time. Formally, we show (\ref{eq:canonical_prefixes}) by induction on $k$. For $k = 0$, it again reads $T(\epsilon) = ()$. If it holds for some $k < N$, then
\begin{equation*}
T(\bm{p}_{k+1}) = T(\bm{p}_k \oplus \seq_k) = T(\bm{p}_k) \mathbin{\Vert} \seq_k = (\seq_0, \dots, \seq_k),
\end{equation*}
where the second equality holds because $\seq_k$ is not a violation and the third by the induction hypothesis; so it also holds for $k + 1$. For $k = N$, (\ref{eq:canonical_prefixes}) states that $T(\str) = T(\bm{p}_N) = \seq$. Note that this half does not use prefix consistency.
\end{proof}

\paragraph{Why no lookahead is needed.} The potential of a token depends only on the token itself and on the bytes preceding it, never on the bytes following it. Yet for common tokenization functions, whether a token belongs to the canonical tokenization does depend on the bytes following it (this is why they are not incremental). The construction resolves this tension by deferring the penalty for a wrong token until the mistake has become visible in the context. In Example~\ref{ex:baaa}, whether a string starting with $\texttt{ba}$ should start with the token $\texttt{ba}$ or with the token $\texttt{b}$ depends on whether another $\texttt{a}$ follows, which the potential of the first token cannot see. Accordingly, the token $\texttt{ba}$ is not penalised at the start of $\texttt{baaa}$; the wrong segmentation $(\texttt{ba}, \texttt{aa})$ is instead penalised at its next token $\texttt{aa}$, whose context reveals the mistake. In general, a segmentation which deviates from the canonical tokenization is not necessarily penalised at the token where it deviates, but possibly only at a later one. This is sufficient because the score is maximised over entire segmentations instead of token by token: it only matters \textit{that} every wrong segmentation is penalised, not \textit{where}. Prefix consistency in turn guarantees that the canonical tokenization itself is never penalised (half (i) of the proof).

\paragraph{Converse.} Theorem~\ref{thm:local_unigram_prefix_consistent} has a converse: Uni-context-gram cannot express any tokenization function which is not prefix-consistent, whatever the choice of $c$, $s$, $\ktok$ and $\kctx$.

\begin{theorem}
\label{thm:converse}
Let $(\vocab, T)$ be a tokenizer. Suppose that, for some $c$, there exist $s: \vocab \to \mathbb{R}$, $\ktok: \vocab \to \mathbb{R}^c$ and $\kctx: \alphabet^\star \to \mathbb{R}^c$ such that for every $\str \in \alphabet^\star$, the canonical tokenization $T(\str)$ is the unique maximiser of the \ref{eq:unicontextgram} objective. Then $T$ is prefix-consistent.
\end{theorem}

\begin{proof}
The idea is that the score of a token depends on the token and on the bytes preceding it, but not on how these bytes are segmented. Let $T(\str) = (\seq_0, \dots, \seq_{N-1})$ and \textit{cut} $\str$ after $\bm{p}_k$ for some $1 \leq k \leq N$, i.e., directly after the token $\seq_{k-1}$. We need to show that $T(\bm{p}_k) = (\seq_0, \dots, \seq_{k-1})$. To this end, we split the score of $T(\str)$ at the cut:
\begin{equation*}
\operatorname{score}(T(\str)) =
\underbrace{\sum_{i=0}^{k-1} \big( s(\seq_i) + \ktok(\seq_i)^\top \kctx(\bm{p}_i) \big)}_{=\, \operatorname{score}((\seq_0, \dots, \seq_{k-1}))}
+ \underbrace{\sum_{i=k}^{N-1} \big( s(\seq_i) + \ktok(\seq_i)^\top \kctx(\bm{p}_i) \big)}_{\eqqcolon\, R}.
\end{equation*}
The first sum is the score of $(\seq_0, \dots, \seq_{k-1})$ as a segmentation of $\bm{p}_k$, and $R$ is the contribution of the tokens after the cut.

Now let $\bm{\sigma}$ be any other segmentation of $\bm{p}_k$. Replacing the tokens before the cut by $\bm{\sigma}$ gives another segmentation of $\str$, namely $\bm{\sigma}$ followed by $\seq_k, \dots, \seq_{N-1}$. The tokens after the cut and the bytes preceding each of them are the same as before, so they still contribute $R$, and the new segmentation has the score $\operatorname{score}(\bm{\sigma}) + R$. Since $T(\str)$ is the unique maximiser for $\str$,
\begin{equation*}
\operatorname{score}(\bm{\sigma}) + R < \operatorname{score}((\seq_0, \dots, \seq_{k-1})) + R,
\end{equation*}
and thus $\operatorname{score}(\bm{\sigma}) < \operatorname{score}((\seq_0, \dots, \seq_{k-1}))$. Hence $(\seq_0, \dots, \seq_{k-1})$ is the unique maximiser for $\bm{p}_k$, which is $T(\bm{p}_k)$ by assumption.\footnote{\label{fn:ties}If a string can have several maximisers, $T$ must also specify which of them is chosen, and the argument above only shows that $(\seq_0, \dots, \seq_{k-1})$ is \textit{one of} the maximisers for $\bm{p}_k$. The theorem still holds if the choice is made by the Viterbi algorithm, which is how the tokenization is computed in practice. Viterbi goes through $\str$ from left to right, fixes the tokenization of every prefix of $\str$ before it reads the bytes after this prefix, and obtains $T(\str)$ by extending such a tokenization one token at a time. The tokens of $T(\str)$ before the cut are thus the tokenization which Viterbi has fixed for $\bm{p}_k$, and this is $T(\bm{p}_k)$.}
\end{proof}

Together, Theorems~\ref{thm:local_unigram_prefix_consistent} and~\ref{thm:converse} show that Uni-context-gram with $c \geq |\vocab|$ expresses exactly the prefix-consistent tokenization functions (for $c > |\vocab|$, the features of Construction~\ref{con:canonical_extension} can be padded with zeros).

\paragraph{Tightness and relation to practice.} Theorem~\ref{thm:local_unigram_prefix_consistent} is an upper bound: $c = |\vocab|$ is sufficient to express \textit{any} prefix-consistent tokenization function, given a context feature $\kctx$ which may depend on all preceding bytes. We do not know how tight this bound is, neither in theory, i.e., for the hardest prefix-consistent tokenization function, nor for the tokenization functions in common use such as BPE, which have considerably more structure and may be expressible with a much smaller $c$. The INTs we train depart from the construction in two ways (Section~\ref{ssec:representation}, Appendix~\ref{appendix:reconstruction}): $\kctx$ does not read all preceding bytes $\str_{<j}$ but only their longest suffix which is in the vocabulary, and we choose $c \ll |\vocab|$. Theorem~\ref{thm:local_unigram_prefix_consistent} thus does not guarantee that they can express a given tokenizer. Despite this fact, and although we have not proven learnability, we find that our trained INTs approximate existing tokenizers well in practice (Appendix~\ref{appendix:drop_in}). This suggests that a restricted context and far fewer than $|\vocab|$ features are mostly sufficient; Appendix~\ref{ssec:dropin_limitations} discusses a case where the restricted context is not.

\paragraph{Prefix consistency of common tokenization functions.} It remains to establish prefix consistency of the tokenization functions in common use. For BPE, it is known: \citet[Remark~3]{berglund2023formalizing} observe that a BPE tokenization can be freely truncated at token boundaries, \citet[Lemma~3.1]{jiang2026incrementalbpetokenization} prove this under the name of prefix consistency, and \citet[Lemma~3]{vieira2025language} show that the set of token sequences which BPE can produce is prefix closed. For WordPiece and Unigram, it follows near-trivially. For completeness, we give self-contained proofs for BPE, WordPiece and Unigram in Section~\ref{ssec:prefix_consistency}.

\subsection{Proving Prefix Consistency of Existing Tokenization Functions}
\label{ssec:prefix_consistency}

We consider BPE, WordPiece and Unigram in their basic form, i.e., applied directly to a string without normalisation or pre-tokenization, and assume that all single bytes are in the vocabulary ($\alphabet \subseteq \vocab$, see Appendix~\ref{appendix:reconstruction}), so that every string has a segmentation. For each of them, we first recall how it tokenizes and then prove that it is prefix-consistent. Pre-tokenization can break prefix consistency (Appendix~\ref{ssec:dropin_limitations}).

Throughout, $T(\str) = (\seq_0, \dots, \seq_{N-1})$ is the canonical tokenization of a string $\str$ and $\bm{p}_k = \seq_0 \oplus \dots \oplus \seq_{k-1}$ are the bytes covered by its first $k$ tokens. Prefix consistency (Definition~\ref{def:prefix_consistency}) states that if we \textit{cut} $\str$ after any of its tokens and tokenize only the part before the cut, we get the tokens before the cut back:
\begin{equation*}
T(\bm{p}_k) = (\seq_0, \dots, \seq_{k-1}) \quad \text{for all } 1 \leq k \leq N.
\end{equation*}
We show this for BPE and for WordPiece with the same argument about the cut. For Unigram, it follows from Theorem~\ref{thm:converse}.

\paragraph{BPE.} A BPE tokenizer~\citep{sennrich-etal-2016-neural} is specified by an ordered list of \textit{merges}. A merge is a pair of tokens $(\tok, \tok')$ whose concatenation $\tok \oplus \tok'$ is also a token, and merges earlier in the list have higher priority. BPE tokenizes a string $\str$ as follows:
\begin{enumerate}
\item Start with the sequence of the individual bytes of $\str$.
\item Among all pairs of adjacent tokens in the current sequence which are in the merge list, select the pair with the highest priority. If this pair occurs several times, select its leftmost occurrence. Replace the two selected tokens by their concatenation.
\item Repeat step 2 until no pair of adjacent tokens is in the merge list. The final sequence is $T(\str)$.
\end{enumerate}
We call one execution of step 2 a \textit{merge step}. This procedure is the SentencePiece semantics in the formalisation of \citet[Definition~3]{berglund2023formalizing}.

\begin{example}
\label{ex:bpe}
Consider the merge list $(\texttt{a}, \texttt{a}), (\texttt{b}, \texttt{a})$ of the tokenizer from Example~\ref{ex:baaa}. BPE tokenizes the string $\texttt{babaa}$ in two merge steps, and its prefix $\texttt{bab}$ in one:
\begin{center}
\begin{tabular}{@{}lll@{}}
& Tokenizing $\texttt{babaa}$ & Tokenizing $\texttt{bab}$ \\
\midrule
Start & $(\texttt{b}, \texttt{a}, \texttt{b} \mid \texttt{a}, \texttt{a})$ & $(\texttt{b}, \texttt{a}, \texttt{b})$ \\
Merge step with $(\texttt{a}, \texttt{a})$ & $(\texttt{b}, \texttt{a}, \texttt{b} \mid \texttt{aa})$ & \\
Merge step with $(\texttt{b}, \texttt{a})$ & $(\texttt{ba}, \texttt{b} \mid \texttt{aa})$ & $(\texttt{ba}, \texttt{b})$ \\
\end{tabular}
\end{center}
Hence $T(\texttt{babaa}) = (\texttt{ba}, \texttt{b}, \texttt{aa})$ and $T(\texttt{bab}) = (\texttt{ba}, \texttt{b})$. The bar marks the cut after the second token of $T(\texttt{babaa})$. The part before the cut goes through the same sequences in both columns; when tokenizing $\texttt{babaa}$, it merely waits while $(\texttt{a}, \texttt{a})$ is merged after the cut.
\end{example}

\begin{lemma}[BPE; \citealp{berglund2023formalizing}; \citealp{jiang2026incrementalbpetokenization}]
\label{lemma:bpe}
The BPE tokenization function is prefix-consistent.
\end{lemma}

\begin{proof}
The idea is that BPE never merges across the cut, so the part before the cut is tokenized as if the part after the cut were not there (see Example~\ref{ex:bpe}). Like the proof of \citet[Appendix~B]{jiang2026incrementalbpetokenization}, it rests on the observation that merge steps only ever remove token boundaries. Fix $1 \leq k \leq N$ and cut $\str$ after $\bm{p}_k$, i.e., between the tokens $\seq_{k-1}$ and $\seq_k$ of $T(\str)$. We compare how BPE tokenizes $\str$ with how it tokenizes $\bm{p}_k$ alone.

\textit{Step 1: No merge step crosses the cut.} A merge step removes the boundary between two adjacent tokens, and boundaries are never created. Since the final sequence $T(\str)$ has a token boundary at the cut, there is a token boundary at the cut at every point while tokenizing $\str$. We can therefore always split the current sequence at the cut into a \textit{left part}, which covers $\bm{p}_k$, and a \textit{right part}. Every merge step merges either two tokens of the left part or two tokens of the right part.

\textit{Step 2: The left part changes as if the right part were not there.} Consider a merge step which merges two tokens of the left part. The selected pair has the highest priority among all pairs of the entire sequence which are in the merge list, hence also among those of the left part. It is selected at its leftmost occurrence in the entire sequence, which is then also its leftmost occurrence in the left part. BPE would thus perform exactly the same merge step if the left part were the entire sequence.

\textit{Step 3: Tokenizing $\bm{p}_k$ alone yields the final left part.} While tokenizing $\str$, the left part starts as the individual bytes of $\bm{p}_k$, changes only through merge steps within the left part, and ends as $(\seq_0, \dots, \seq_{k-1})$. When tokenizing $\bm{p}_k$ alone, BPE starts from the same sequence and, by Step 2, performs the same merge steps in the same order. It then stops, since no pair of adjacent tokens of $T(\str)$ is in the merge list. Hence $T(\bm{p}_k) = (\seq_0, \dots, \seq_{k-1})$.
\end{proof}

\paragraph{WordPiece.} WordPiece~\citep{devlin-etal-2019-bert} tokenizes greedily from left to right: it repeatedly selects the longest token with which the remaining, not yet tokenized part of $\str$ starts, until nothing remains.

\begin{lemma}[WordPiece]
\label{lemma:wordpiece}
The WordPiece tokenization function is prefix-consistent.
\end{lemma}

\begin{proof}
As for BPE, we cut $\str$ after $\bm{p}_k$ for some $1 \leq k \leq N$, i.e., between the tokens $\seq_{k-1}$ and $\seq_k$ of $T(\str)$, and compare how WordPiece tokenizes $\str$ with how it tokenizes $\bm{p}_k$ alone. We show by induction over the tokens before the cut that it selects the same tokens in both cases.

\textit{Base case: the first token is the same.} For $\str$, WordPiece first selects $\seq_0$, the longest token with which $\str$ starts. For $\bm{p}_k$, it first selects the longest token with which $\bm{p}_k$ starts. This is $\seq_0$ as well. On the one hand, $\bm{p}_k$ starts with $\seq_0$, because $\seq_0$ ends before or at the cut. On the other hand, $\bm{p}_k$ cannot start with a longer token: $\str$ would then start with this longer token too, and WordPiece would have selected it instead of $\seq_0$.

\textit{Inductive step: the following tokens are the same.} After selecting $\seq_0$ for both strings, WordPiece continues in the same way with the remainder of each string. The remainder of $\bm{p}_k$ is again what remains of $\str$ up to the cut. The base case argument therefore applies again and shows that the second token is $\seq_1$ for both strings. Repeating it for every further token before the cut shows that WordPiece selects $\seq_0, \dots, \seq_{k-1}$ for $\bm{p}_k$. After that, nothing remains of $\bm{p}_k$, so $T(\bm{p}_k) = (\seq_0, \dots, \seq_{k-1})$.
\end{proof}

\paragraph{Unigram.} Unigram~\citep{kudo-2018-subword} tokenizes a string as a segmentation with the highest total token score, i.e., as a maximiser of the \ref{eq:unigram} objective. This is the special case of Uni-context-gram without the context term, e.g., with $\ktok(\tok) = \bm{0}$ for all tokens. Theorem~\ref{thm:converse} thus implies the following.

\begin{corollary}[Unigram]
\label{cor:unigram}
The Unigram tokenization function is prefix-consistent.
\end{corollary}

\section{Embedding Prediction Hypernetworks}
\label{appendix:ephn}

A language model with static tokenizer needs a $d_{\mathrm{LM}}$-dimensional embedding vector\footnote{A language model needs \textit{two} embedding vectors instead of one per token if the input embeddings and the parameters of the language modelling head are not tied. Here, we assume the single-embedding case for simplicity since our discussion trivially extends to the two-embedding case by either viewing the two embeddings as separate (e.g., two separate embedding tables) or concatenating them into a single embedding vector of size $2d_{\mathrm{LM}}$ per token.} for every token in the tokenizer's vocabulary. Typically, this is achieved by training an \textit{embedding table} of size $\mathbb{R}^{|\vocab|\times d_{\mathrm{LM}}}$ alongside the language model, where

\begin{equation*}
\operatorname{Emb}(\tok) = \bm{E}_{\mathrm{LM}}[i] \text{ s.t. } \tok^{(i)} = \tok.
\end{equation*}

Unfortunately, the existence of dedicated parameters for every token makes it nontrivial to use a language model with a vocabulary it was not pretrained with, since it is not clear what values to assign to the embeddings of the tokens in the new vocabulary~\citep[research on embedding initialisation aims to, typically heuristically, find the best values to initialise the embeddings with in this case;][]{tran2020english,minixhofer-etal-2022-wechsel,dobler-de-melo-2023-focus}. The idea behind Embedding Prediction Hypernetworks (EPHNs; originally introduced by \citet{minixhofer2024zeroshot} and later refined by \citet{minixhofer2025universal}) is to replace the table lookup with a function,
\begin{equation*}
\operatorname{Emb}(\tok) = f_\phi(\tok, \bm{E}_{\mathrm{LM}}),
\end{equation*}
with learnable parameters $\phi$. With the right choice of $f$, we can add an EPHN to an existing language model, initially reproducing the table assignment on the original vocabulary, while also allowing effective use of any other desired vocabulary by learning the parameters $\phi$. \citet{minixhofer2024zeroshot} predict the embedding directly as the output of a separate language model over the constituent embeddings, which requires a warmup stage and an auxiliary loss to stay close to the original embeddings. \citet{minixhofer2025universal} remove both by switching to a residual on the first constituent,
\begin{align*}
f^\text{Prior}_\phi(\tok, \bm{E}_{\mathrm{LM}}) \coloneqq& \bm{X} + \bm{W}\operatorname{LM}_{\phi}(\{\operatorname{Emb}_{\text{Orig}}(\tok') \text{ for $\tok'$ in }T_{\text{Orig}}(\tok)\})\\
\text{ where } \bm{X} \coloneqq& \operatorname{Emb}_{\text{Orig}}(T_{\text{Orig}}(\tok)_1),
\end{align*}
and $\operatorname{Emb}_{\text{Orig}}$ is the original embedding lookup, $T_\text{Orig}$ the original tokenization function and $\bm{W}$ a learned linear map initialised to zero. Here, $\operatorname{LM}_\phi$ is a \textit{separate language model} that adds a residual correction to the first constituent's embedding. Although the EPHN language model is typically very small, we find this hypernetwork architecture to cause significant overhead in our case due to the fact that we draw multiple tokenizers per step, and every token in the vocabulary of every tokenizer needs an embedding prediction. We thus opt for a much more lightweight hypernetwork architecture based on Hash Embeddings~\citep{NIPS2017_f0f6ba4b} as recently used by \citet{cheng-etal-2026-conditional} and \citet{liu2026scalingembeddingsoutperformsscaling}. We instead let $\bm{\upsilon} = T_{\text{Orig}}(\tok)$ be the constituent tokens of $\tok$ under the original tokenizer (truncated to at most $L_{\max}$ pieces),\footnote{In practice, we use the original vocabulary but set $T_\text{Orig} \coloneqq T_\text{MaxMatch}$~\citep[i.e., greedily taking the longest prefix as in WordPiece;][]{devlin-etal-2019-bert} to simplify the implementation.} and anchor on the mean of their embeddings, $\bm{X} \coloneqq \operatorname{Mean}(\{\operatorname{Emb}_{\text{Orig}}(\upsilon_j)\})$, as in Fast Vocabulary Transfer~\citep{gee-etal-2022-fast}. We then set

\begin{align*}
    f^\text{Ours}_\phi(\tok, \emb, \bm{E}_{\mathrm{LM}}) \coloneqq{}& \bm{X} + \sigma_{\mathrm{LM}}\, \bm{g}(\emb) \odot \bm{W}_{\mathrm{d}}\bigl(\operatorname{SiLU}(\bm{W}_{\mathrm{g}}\bm{z}) \odot \bm{W}_{\mathrm{u}}\bm{z}\bigr)\\
    \text{ where } \bm{z} \coloneqq{}& \bm{h} \oplus \bm{p} \oplus \bm{X}/\sigma_{\mathrm{LM}}, \quad \bm{g}(\emb) \coloneqq \bm{W}_{\emb}(\emb - \muref)/\sigma_{\emb},\\
    \bm{h} \coloneqq{}& \bm{F}_1[\mathcal{H}_1(\bm{\upsilon})] \oplus \dots \oplus \bm{F}_{N_{\mathrm{Hash}}}[\mathcal{H}_{N_{\mathrm{Hash}}}(\bm{\upsilon})],\\
    \bm{p} \coloneqq{}& \bm{P}[\upsilon_1] \oplus \dots \oplus \bm{P}[\upsilon_{L_{\max}}].
\end{align*}

Here, $\mathcal{H}_i(\bm{\upsilon}) \in \{1, 2, \dots, N_{\mathrm{Bucket}}\}$ hash prefixes of $\bm{\upsilon}$ into $N_{\mathrm{Hash}}$ newly initialised hash embedding lookup tables $\bm{F}_i \in \mathbb{R}^{N_{\mathrm{Bucket}} \times d_{\mathrm{LM}}/N_{\mathrm{Hash}}}$, and $\bm{P} \in \mathbb{R}^{|\vocab_{\mathrm{Orig}}| \times d_{\mathrm{LM}}/N_{\mathrm{Hash}}}$ is a per-piece lookup table over the original vocabulary with positions beyond $|\bm{\upsilon}|$ zeroed. $\sigma_{\mathrm{LM}}$ is the standard deviation of the initial $\bm{E}_{\mathrm{LM}}$, while the anchor table $\bm{E}_{\mathrm{LM}}$ itself is trained alongside the hypernetwork (Table~\ref{tab:hparams_rl}); $\sigma_{\emb}$ normalises the latent offset, and the SwiGLU MLP has hidden size $d_{\mathrm{LM}}$. We initialise $\bm{W}_{\mathrm{d}}$ to zero so that $f^\text{Ours}_\phi = \bm{X}$ at the start of training, and also initialise $\bm{F}_i$ and $\bm{P}$ to zero. The fixed-tokenizer (no INT) runs have no tokenizer embedding $\emb$, so they do not use the gate, i.e.\ $\bm{g} \coloneqq \bm{1}$; the hypernetwork is otherwise identical. In practice, we use $L_{\max} = 9$, $N_{\mathrm{Hash}} = 16$ and $N_{\mathrm{Bucket}} = 262144$: the hash functions $\mathcal{H}_i$ hash the first two to $L_{\max}$ tokens in $\bm{\upsilon}$ with two different hash configurations per length, clamping lengths above $|\bm{\upsilon}|$ to $\bm{\upsilon}$ when $|\bm{\upsilon}| \ge 2$ and setting $\bm{h} = \bm{0}$ for single-piece tokens ($|\bm{\upsilon}| = 1$). Using a hash-based EPHN architecture allows retaining a substantial amount of expressivity (now largely via the new $N_{\mathrm{Bucket}} \times d_{\mathrm{LM}}$ hash embedding parameters) while substantially reducing the FLOPs overhead compared to a transformer EPHN. After training, the hypernetwork only needs to run once to predict the embeddings for any given vocabulary; the embeddings can be stored and the hypernetwork skipped for subsequent invocations with the same tokenizer.

\section{Connecting Embedding Space Distance to Task Segmentation Distance}
\label{appendix:latent_to_task_space}

Distance in the embedding space does not necessarily correspond to differences in any particular domain's tokenization: for example, a direction may correlate with the number of tokens in some non-English script; changes in this direction will cause few if any changes in the tokenization of English text. Sampling a tokenizer from the embedding space directly to learn to improve the tokenization of some downstream task can thus be problematic since, depending on the particular task, the embedding space geometry may give rise to many of these irrelevant directions. The corresponding reward landscape would be flat in these directions. We thus initialise the covariance $\Sigma$ of the Gaussian in the embedding space to allocate probability mass along embedding space directions proportional to the amount of change they cause in the task's tokenization. In particular, we define the function $\bm{b}$ computing the vector of boundary bits (1 if the byte is the last byte in a token, 0 otherwise) for the given text $\str$ under some tokenizer. This lets us define the distance

\begin{equation*}
    D_C(\emb, \emb', \str) = \frac{1}{|\str|}\|\bm{b}(\emb, \str) - \bm{b}(\emb', \str)\|_1
\end{equation*}

between the tokenizer embeddings $\emb$ and $\emb'$, i.e., the fraction of bytes whose boundary status differs (the normalised Hamming distance). We further define two radii in the embedding space, $r_{\min} = 5.12$ and $r_{\max} = 8$ such that we expect tokenizers within an embedding space radius $r \in [r_{\min}, r_{\max}]$ of some reference tokenizer to be generally similar but not equivalent to the reference.

\paragraph{Initialising the shape of $\Sigma$.} We fit a ridge regression with $\alpha = 30$ on rows in the tokenizer embedding table that are within radius $r_{\max}$ of the original tokenizer.
The ridge regression fits a linear map $\bm{J}$ from embedding offsets $\embs[i] - \muref$ to task tokenization differences $\bm{b}(\embs[i], \str) - \bm{b}(\muref, \str)$.
As the texts $\str$, we use a small set (32kB) of the task's training texts. For a direction $\bm{\delta}$, $\|\bm{J}\bm{\delta}\|_2$ is the predicted segmentation change per unit step along $\bm{\delta}$. We then initialise

\begin{equation*}
    \Sigma_0 = \sigma (\bm{J}^\top\bm{J} + \lambda \bm{I})
\end{equation*}

with a scalar factor $\sigma$ (discussed below). In practice, we set $\lambda = 0.01 \times a_1$ (here $a_1$ is the largest eigenvalue of $\bm{J}^\top\bm{J}$) to ensure the resulting Gaussian puts some minimum mass in directions in which there is no variation in the measured tokenizations.

\paragraph{Controlling the scale of $\Sigma$.} We initialise $\sigma$ such that $\mathbb{E}_{\emb \sim \mathcal{N}(\muref, \Sigma_0)}[\|\emb - \muref\|_2] \approx r_{\min}$. Throughout training, we adjust the scale $\sigma$ with an Integral controller such that the median distance of the drawn tokenizers to the original tokenizer (as measured with $D_C$) follows a schedule $\kappa(t)$ over training steps $t$ while ensuring that the expected draw radius does not become too small, i.e. $\mathbb{E}_{\emb \sim \mathcal{N}(\bm{\mu}, \Sigma)}[\|\emb - \bm{\mu}\|_2] \gtrsim r_{\min}$.
$\kappa(t)$ is tied to the learning rate schedule: it attains $\kappa_{\max} = 0.1$ after the learning rate warmup, then decays to zero throughout training.
This achieves diverse draws during the period of the largest neural network updates, then allows converging to a narrower set of tokenizers by the end of training. The volume of $\Sigma/\sigma$ is kept fixed throughout training: the learned natural gradient update only adjusts the shape of the covariance while the Integral controller adjusts the scale.

\section{Hyperparameters}
\label{appendix:hparams}

\begin{table}[t]
\centering
\small
\caption{Hyperparameters of the INT trained on $\Nref = 1000$ reference tokenizers, which we use for the drop-in replacement (Appendix~\ref{appendix:drop_in}) and end-to-end training experiments (Section~\ref{sec:results}).}
\label{tab:hparams_int}
\begin{tabular}{@{}p{0.43\linewidth}p{0.53\linewidth}@{}}
\toprule
Hyperparameter & Value \\
\midrule
\multicolumn{2}{@{}l}{\textit{Architecture (Appendix~\ref{appendix:int_backbone})}} \\
Layers & 12 \\
Residual stream width & 768 \\
SwiGLU MLP hidden size & 2048 \\
GRU state size $d_{\mathrm{State}}$ & 64 \\
Tokenizer embedding dimension $k$ & 64, standardised per dimension \\
Context feature dimension $c$ & 8 \\
Position embeddings & learned, one per position (128 positions) \\
Maximum token length & 128 bytes \\
Normalisers $N_{\mathrm{Normaliser}}$ & 105 \\
Parameters & 95.3M \\
\midrule
\multicolumn{2}{@{}l}{\textit{Optimisation}} \\
Batch size: vocabulary & 4096 sequences of 128 bytes of packed trie paths \\
Batch size: tokenization function & up to 1536 texts of ${\leq}\,2048$ bytes and ${\leq}\,512$ ref.\ tokens \\
Optimiser: backbone matrices & Muon~\citep{jordan2024muon} in the formulation of \citet{liu2025muon}: update RMS matched to Adam at 0.2, momentum 0.95 (Nesterov), 5 Newton--Schulz steps \\
Optimiser: embeddings, norms and heads & Adam~\citep{kingma2015adam} with Nesterov momentum~\citep{dozat2016incorporating}: $\beta_1 = 0.9$, $\beta_2 = 0.999$, $\epsilon = 10^{-7}$ \\
Peak learning rate & $10^{-3}$ (both optimisers) \\
Learning rate schedule & linear warmup over 2000 steps, linear decay to 0 \\
Training steps & 400k \\
Weight decay & 0.1, backbone matrices only \\
Gradient clipping & global norm 1.0 \\
Compute precision & bfloat16 \\
\bottomrule
\end{tabular}
\end{table}

\begin{table}[t]
\centering
\small
\caption{Hyperparameters for end-to-end training of the LLM and the tokenizer (Section~\ref{ssec:e2e_results}), shared across tasks and LLMs; task-specific settings are in Table~\ref{tab:hparams_tasks}. Fixed-tokenizer runs use the same settings, without the tokenizer search and without the gate $\bm{g}(\emb)$ of the hypernetwork.}
\label{tab:hparams_rl}
\begin{tabular}{@{}p{0.43\linewidth}p{0.53\linewidth}@{}}
\toprule
Hyperparameter & Value \\
\midrule
Training steps & 2k \\
LLM & full fine-tuning; Adam with Nesterov momentum, peak learning rate $10^{-5}$, no weight decay \\
Hypernetwork dense matrices & Muon, peak learning rate $10^{-3}$, weight decay 0.01 \\
Hash and piece tables $\bm{F}_i$, $\bm{P}$ & Adam with Nesterov momentum, peak learning rate $10^{-2}$ \\
Anchor tables (copy of $\bm{E}_{\mathrm{LM}}$) & Adam with Nesterov momentum, peak learning rate $10^{-4}$ \\
Optimiser constants & as in Table~\ref{tab:hparams_int} \\
xNES learning rates: mean, shape & 0.2, 0.00168 ($1/5$ of \citealp{glasmachers2010exponential}) \\
Learning rate schedule & linear warmup over 100 steps, linear decay to 0; also applied to the xNES learning rates \\
Gradient clipping & global norm 1.0 \\
Compute precision & bfloat16 \\
\bottomrule
\end{tabular}
\end{table}

\begin{table}[t]
\centering
\small
\setlength{\tabcolsep}{4pt}
\caption{Task-specific hyperparameters for end-to-end training (Section~\ref{ssec:e2e_results}); all other hyperparameters are in Table~\ref{tab:hparams_rl}. Every step draws $N_{\mathrm{Batch}} = 16$ tokenizers, each with its own batch of texts. When a tokenization does not fit the sequence length, the context is truncated from the left; we report the fraction of context tokens truncated, averaged over training and taken as the maximum over both LLMs.}
\label{tab:hparams_tasks}
\begin{tabular}{@{}lrrrr@{}}
\toprule
 & Char.\ understanding & Long context & Maths & Code \\
\midrule
Texts per tokenizer & 64 & 2 & 32 & 16 \\
Texts per step & 1024 & 32 & 512 & 256 \\
Sequence length (tokens) & 256 & 16384 & 512 & 2048 \\
\quad Context tokens truncated, fixed (\%) & 0 & 0 & ${<}\,0.01$ & 0 \\
\quad Context tokens truncated, learned (\%) & 0 & 0.4 & ${<}\,0.01$ & 0 \\
Token positions per step & 262k & 524k & 262k & 524k \\
\bottomrule
\end{tabular}

\end{table}

Table~\ref{tab:hparams_int} lists the hyperparameters of the INT, Table~\ref{tab:hparams_rl} those of end-to-end training shared across tasks and LLMs, and Table~\ref{tab:hparams_tasks} the task-specific ones. We discuss the main choices below.

\paragraph{INT training.} We set $w_{\text{Vocab}} = 20$, which approximately equalises the gradient norms the two losses contribute to the shared backbone. We use a linear decay schedule since a warmup-stable-decay schedule, which we tried with multiple learning rates, was substantially worse at the memorisation-heavy vocabulary reconstruction (despite the tokenization function performing similarly well). We optimise the backbone matrices with Muon and, following standard practice, the embeddings, normalisation gains and output heads with Adam. We use the formulation of Muon by \citet{liu2025muon}, which rescales the orthogonalised update of each matrix to an RMS of 0.2, matching the typical update RMS of Adam; this lets both optimisers share one learning rate. We apply weight decay only to the backbone matrices, following common practice of not decaying embeddings, normalisation gains and output heads; the output heads in particular are excluded since their scale directly sets the scale of the logits and potentials.

\paragraph{End-to-end training.} We use the same hyperparameters for all tasks and both LLMs, and the fixed-tokenizer runs differ from the learned-tokenizer runs only in the absence of the tokenizer search and of the hypernetwork gate $\bm{g}(\emb)$ (see Appendix~\ref{appendix:ephn}); we did not tune hyperparameters per task. We fully fine-tune the LLMs with Adam; we use Muon only for the dense matrices of the hypernetwork. The gradients of all 16 tokenizers of a step are averaged into a single update of the LLM and the hypernetwork. Tokenizers are sampled from the search distribution of the previous step, which lets us overlap tokenizer reconstruction with the reward computation; we found this not to degrade performance. We set the xNES learning rates to $1/5$ of the defaults recommended by \citet{glasmachers2010exponential} ($\eta_{\bm{\mu}} = 1$ and $\eta_{\bm{B}} = (9 + 3 \ln k) / (5 k \sqrt{k}) \approx 0.0084$ for $k = 64$), yielding $0.2$ and $0.00168$. We do not learn the scale of $\Sigma$ with xNES, since the Integral controller sets it (Appendix~\ref{appendix:latent_to_task_space}). All xNES learning rates and the target distance $\kappa(t)$ follow the learning rate schedule of the LLM, so the search distribution moves most while the network updates are largest and settles by the end of training.

\paragraph{Task-specific settings.} We choose the number of texts per tokenizer such that every tokenizer processes 16k (character understanding, maths) or 32k (long context, code) token positions per step. The answers are allocated their tokens first, and the context is truncated from the left if the tokenization of an example does not fit the sequence length; this is rare, affecting 0.4\% of context tokens on long context and almost none on the other tasks (Table~\ref{tab:hparams_tasks}).

\paragraph{Tokenizer transfer.} The tokenizer transfer experiments (Section~\ref{ssec:subsuming_tokenizer_transfer}) share the setup of Table~\ref{tab:hparams_rl}, with the following changes. Rather than full fine-tuning, we adapt Qwen3-1.7B with LoRA ($r = 64$, $\alpha = 32$ on all attention and MLP projections) at peak learning rate $10^{-4}$. Both arms train the LLM and hypernetwork by pure main-path ALM distillation~\citep[binary cross-entropy loss with binarisation temperature $5.0$;][]{minixhofer2025universal} from the unmodified Qwen3-1.7B model with its original tokenizer. The learned-tokenizer runs use compression weight $\lambda = 2$ and no vocabulary cap beyond the 262k maximum. Each step processes 4096-byte FineWeb-2 chunks with 8 texts per tokenizer (128 texts per step) and sequence length 1536. We evaluate accuracy as the unweighted mean of Belebele, Global-MMLU, and 0-shot INCLUDE (capping size to 1k examples per dataset), and measure tokens per byte on 1k held-out FineWeb-2 documents per language.

\section{Properties of the Implicit Neural Tokenizer Embedding Space}
\label{appendix:intrinsic}

\begin{table}[t]
\centering
\small
\setlength{\tabcolsep}{3.5pt}
\caption{Vocabulary $F_1$ (in \%) of INTs on their own reference tokenizers, by vocabulary size $|\vocab|$ of the reference tokenizer: the vocabulary reconstructed from the tokenizer's learned embedding is compared against its true vocabulary. Columns are INTs trained on $\Nref$ reference tokenizers with embedding dimension $k$; \# is the number of reference tokenizers in a row, and $\pm$ the standard error of the mean over them. Size brackets are bounded at $2^{16}$ and $2^{17}$. Reconstruction stops at $2^{18}$ tokens; the last bracket includes the 1 ($\Nref = 100$) and 3 ($\Nref = 1000$) reference tokenizers with larger vocabularies, whose $F_1$ this bounds.}
\label{tab:reference_f1}
\begin{tabular}{@{}lrrrrrrrrrr@{}}
\toprule
 & \multicolumn{4}{c}{$\Nref = 10$} & \multicolumn{4}{c}{$\Nref = 100$} & \multicolumn{2}{c}{$\Nref = 1000$} \\
\cmidrule(lr){2-5}\cmidrule(lr){6-9}\cmidrule(lr){10-11}
$|\vocab|$ & \# & \multicolumn{1}{c}{$k = 4$} & \multicolumn{1}{c}{$k = 64$} & \multicolumn{1}{c}{$k = 192$} & \# & \multicolumn{1}{c}{$k = 4$} & \multicolumn{1}{c}{$k = 64$} & \multicolumn{1}{c}{$k = 384$} & \# & \multicolumn{1}{c@{}}{$k = 64$} \\
\midrule
$\leq$64k & 4 & 98.1{\scriptsize$\,\pm$0.5} & 98.1{\scriptsize$\,\pm$0.5} & 98.2{\scriptsize$\,\pm$0.4} & 34 & 99.3{\scriptsize$\,\pm$0.1} & 99.7{\scriptsize$\,\pm$0.1} & 99.7{\scriptsize$\,\pm$0.1} & 727 & 93.2{\scriptsize$\,\pm$0.2} \\
64k--128k & 3 & 98.7{\scriptsize$\,\pm$0.1} & 98.7{\scriptsize$\,\pm$0.1} & 98.7{\scriptsize$\,\pm$0.1} & 33 & 99.4{\scriptsize$\,\pm$0.1} & 99.7{\scriptsize$\,\pm$0.1} & 99.7{\scriptsize$\,\pm$0.1} & 142 & 97.8{\scriptsize$\,\pm$0.2} \\
$>$128k & 3 & 98.0{\scriptsize$\,\pm$0.6} & 98.0{\scriptsize$\,\pm$0.6} & 97.8{\scriptsize$\,\pm$0.8} & 33 & 97.7{\scriptsize$\,\pm$1.3} & 97.9{\scriptsize$\,\pm$1.3} & 97.9{\scriptsize$\,\pm$1.3} & 131 & 96.9{\scriptsize$\,\pm$0.6} \\
\midrule
All & 10 & 98.2{\scriptsize$\,\pm$0.3} & 98.3{\scriptsize$\,\pm$0.3} & 98.3{\scriptsize$\,\pm$0.3} & 100 & 98.8{\scriptsize$\,\pm$0.4} & 99.1{\scriptsize$\,\pm$0.4} & 99.1{\scriptsize$\,\pm$0.4} & 1000 & 94.3{\scriptsize$\,\pm$0.2} \\
\bottomrule
\end{tabular}
\end{table}

Here, we investigate the properties of the embedding space that a trained INT gives rise to. To do so, we analyse a total of 15 INTs trained over $\Nref = 10$ and $\Nref = 100$ reference tokenizers, with embedding dimensions from $k = 4$ to $k = 384$ in addition to the $\Nref = 1000$ and $k = 64$ INT used for our main experiments. We scale the INT hidden size proportionally to $\Nref^{\log_{10} 2}$ (doubling with every order of magnitude) and the number of training steps proportionally to $\Nref$, so that every tokenizer is seen equally often during training across all INTs. We only analyse the vocabulary, since it depends on the embedding alone, whereas the tokenization function can only be compared on a given text corpus. To compare two vocabularies, we use the F1 score
\begin{equation*}
    F_1(\vocab_1, \vocab_2) = \frac{2\,|\vocab_1 \cap \vocab_2|}{|\vocab_1| + |\vocab_2|}.
\end{equation*}

As Table~\ref{tab:reference_f1} shows, the INTs reconstruct the vocabularies of their reference tokenizers with very high F1 throughout, largely independent of the embedding dimension $k$.

We then analyse \textit{interpolation}, i.e., how the vocabulary changes along the line $\emb(\lambda) = (1 - \lambda)\, \emb_{\text{Source}} + \lambda\, \emb_{\text{Target}}$ between two reference tokenizer embeddings, and \textit{generalisation}, i.e., whether points in the embedding space can represent subword tokenizers outside the reference set.

\begin{figure}[t]
    \centering
    \includegraphics[width=\linewidth]{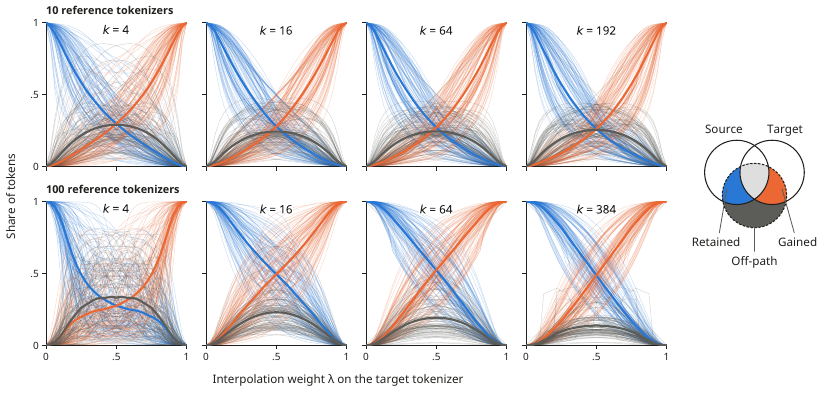}
    \caption{Interpolating between the embeddings of two reference tokenizers, with weight $\lambda$ on the target, for INTs trained on $\Nref = 10$ (\textit{top}) and $\Nref = 100$ (\textit{bottom}) reference tokenizers at four embedding dimensions $k$. \textit{Retained:} the share of the tokens only in the source vocabulary which the interpolated vocabulary still contains. \textit{Gained:} the share of the tokens only in the target vocabulary which it contains. \textit{Off-path:} the share of the interpolated vocabulary which is in neither the source nor the target vocabulary.}
    \label{fig:tokenizer_interpolation}
\end{figure}

\paragraph{Interpolation between pairs of tokenizers.} Linearly interpolating between the embeddings of two reference tokenizers smoothly transforms the source vocabulary into the target vocabulary: the interpolated vocabularies steadily gain tokens from the target vocabulary and lose tokens from the source vocabulary (Figure~\ref{fig:tokenizer_interpolation}). This is not a given, since the INT training objective leaves the behaviour at points other than the $\Nref$ reference embeddings in $\embs$ entirely unspecified. The interpolated vocabularies also contain a share of \textit{off-path} tokens, which are in neither the source nor the target vocabulary. The transition becomes more linear and uniform as the number of reference tokenizers $\Nref$ and the embedding dimension $k$ increase, and the share of off-path tokens decreases accordingly.

\paragraph{Generalisation.} We test whether the embedding space can represent new tokenizers using the 10 held-out tokenizers (cf.\ Section~\ref{ssec:data_tokenizers}). For each held-out tokenizer, we start from the mean of the reference tokenizer embeddings and use CMA-ES~\citep{hansen2001completely} to search for the embedding $\emb$ whose vocabulary $\intF(\emb)$ maximises the F1 score with respect to the vocabulary of the held-out tokenizer.\footnote{We use a population size of 24 and run the search for at most 500 generations (i.e., at most 12{,}000 vocabulary reconstructions per held-out tokenizer), stopping early if the best F1 score has not improved for 100 generations.} As the primary baseline, we use the F1 score of the closest reference tokenizer, i.e., the highest F1 score among the reference tokenizers. As an additional baseline, we add 7 evenly spaced interpolations between every pair of reference tokenizers to this set.

\begin{figure}[t]
    \centering
    \includegraphics[width=\linewidth]{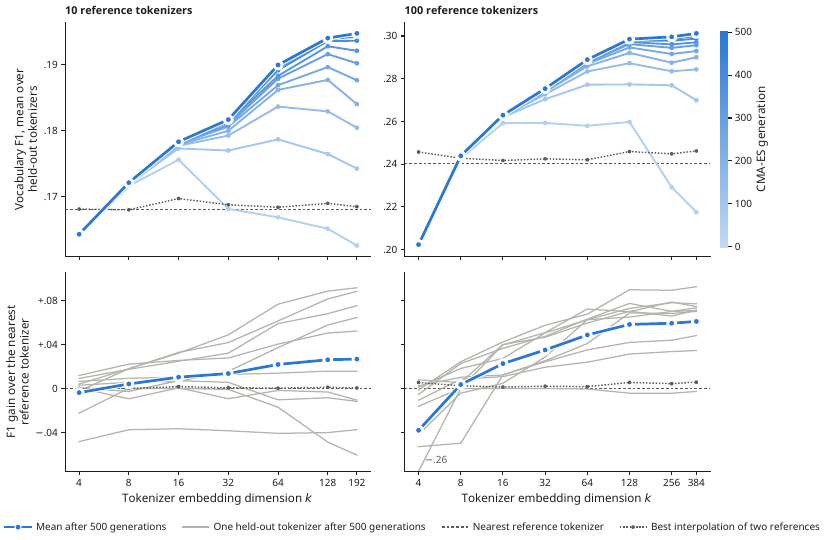}
    \caption{Vocabulary $F_1$ on 10 held-out tokenizers after searching the embedding space with CMA-ES, as a function of the embedding dimension $k$, for INTs trained on $\Nref = 10$ (\textit{left}) and $\Nref = 100$ (\textit{right}) reference tokenizers. Every line shows the best $F_1$ found after a given number of generations, averaged over the held-out tokenizers. \textit{Dashed:} the mean $F_1$ score of the best tokenizer in the reference set w.r.t. each respective held-out tokenizer. \textit{Dotted:} the same, but taking the best of the reference tokenizers and of 7 evenly spaced interpolations between the embeddings of every pair of them.}
    \label{fig:embedding_dim_probe}
\end{figure}

Figure~\ref{fig:embedding_dim_probe} shows that the search finds tokenizers which are substantially closer to the held-out tokenizer than either baseline, and that this improves with the number of reference tokenizers $\Nref$ and the embedding dimension $k$. Larger embedding dimensions require more search steps but reach a higher final score. This motivates our choice of $k = 64$ for the main experiments, which appears to be a good trade-off between search efficiency and final performance. Since the pairwise interpolation baseline is barely better than the closest reference tokenizer, the search does not simply find a point between two reference tokenizers; instead, it appears to combine many reference tokenizers or extrapolate beyond them.

Together, these are the properties that end-to-end training (Section~\ref{ssec:e2e}) makes use of: the space contains tokenizers beyond those the INT was trained on, so the search is not restricted to selecting one of the reference tokenizers, and can gradually improve the tokenization of the target task.

\clearpage
\section{Policy-Gradient Updates of the INT Parameters (\texorpdfstring{$\beta > 0$}{beta > 0})}
\label{appendix:pg_ablation}

\begin{figure}[p]
    \centering
    \includegraphics[width=\linewidth]{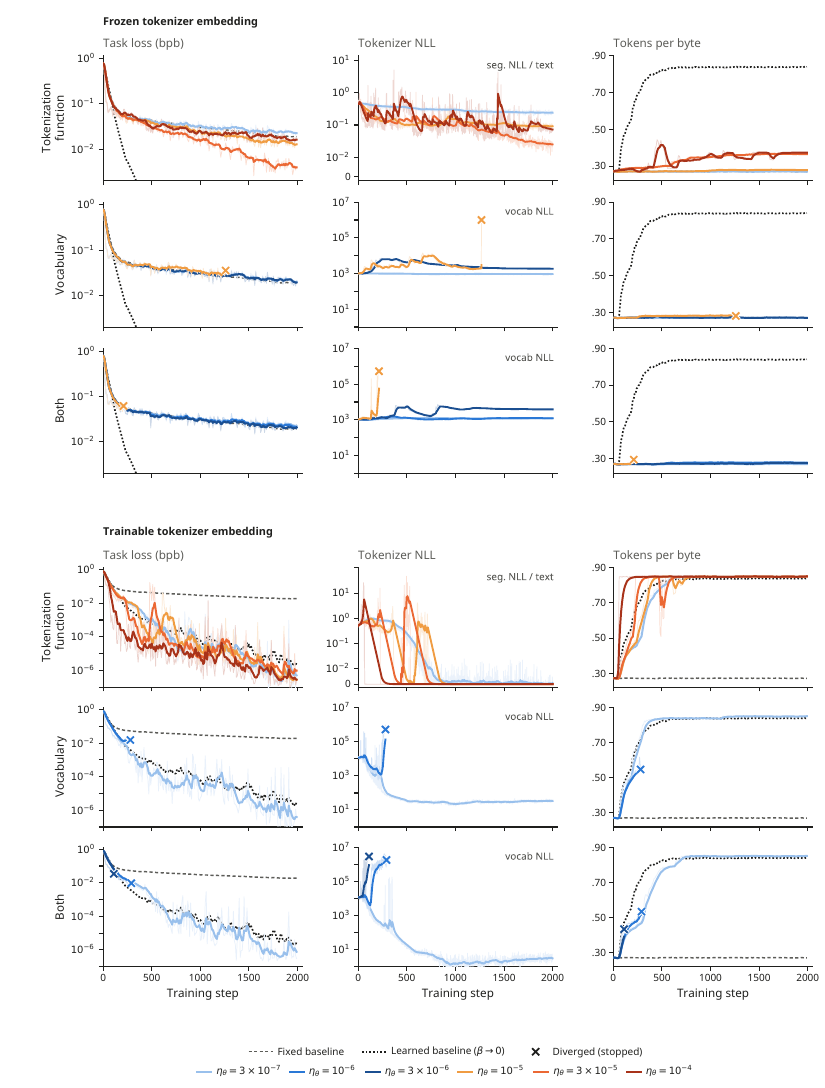}
    \caption{Training trajectories of full policy-gradient updates of the internal INT parameters $\theta$ ($\beta = 1$) on CUTE with Llama-3.2-1B, compared against the three-seed fixed (\textit{dashed grey}) and learned $\beta \to 0$ (\textit{dotted black}) baselines of the main paper. \textit{Top:} tokenizer embedding frozen at $\muref$ (updating $\theta$ only). \textit{Bottom:} tokenizer embedding distribution $(\bm{\mu}, \Sigma)$ trained jointly with xNES. Columns show task loss (bits per byte), tokenizer negative log-likelihood (segmentation NLL per text for tokenization-function runs; vocabulary NLL for vocabulary and combined runs), and tokens per byte at $\bm{\mu}$. Crosses ($\times$) mark runs stopped early after tokenizer NLL divergence.}
    \label{fig:pg_ablation}
\end{figure}

Here, we investigate updating the internal INT parameters (not just the tokenizer embeddings) with policy gradients, by sampling the tokenization and the vocabulary ($\beta > 0$) instead of reconstructing greedily ($\beta \to 0$), using the stochastic reconstruction procedures in Appendix~\ref{appendix:reconstruction}. We experiment with a two-dimensional grid: as the first dimension, we either freeze the tokenizer embedding at $\muref$ and update only the internal parameters $\theta$ of the INT, or we jointly update the tokenizer embedding and the internal parameters. As the second dimension, we either sample only the tokenization function while keeping the vocabulary deterministic ($\beta \to 0$), or vice versa (sampling the vocabulary with deterministic tokenization), or we sample both. Each sampled component updates its own copy of the INT weights initialised at $\theta_0$, so sampling only one component leaves the other fixed. When sampling, we always use $\beta = 1$. Table~\ref{tab:pg_ablation} shows the results of this ablation on CUTE with Llama-3.2-1B, and Figure~\ref{fig:pg_ablation} shows the corresponding training trajectories. As baselines, we report the three-seed fixed and learned ($\beta \to 0$) runs from our primary setting (Table~\ref{tab:results}).

We find that sampling the tokenization function can be effective: even when keeping the tokenizer embedding and the 128k-token Llama vocabulary fixed, updating $\theta$ via tokenization-function policy gradients alone reaches 87.2\% accuracy on CUTE (up from 76.3\%, increasing tokens per byte from 0.27 to 0.37 by learning to split words into shorter existing tokens). With a trainable embedding, tokenization-function policy gradients match or slightly exceed the $\beta \to 0$ baseline (up to 92.6\% vs.\ 92.1\%). In contrast, sampling the vocabulary is much more prone to divergence and fails to improve over the fixed baseline when it is the only component being updated. The difference in stability and effectiveness between sampling the vocabulary and sampling the tokenization function is likely due to harder credit assignment for the vocabulary: $\log \intF^\beta(\vocab \mid \emb)$ sums over every trie edge and interior-node decision across the entire reconstructed vocabulary (tens of millions of binary decisions for a 128k-token vocabulary), the vast majority of which do not appear in the current batch of texts and at most marginally affect the LM's output softmax. In contrast, $\log p_\theta^\beta(\seq \mid \str, \emb, \vocab)$ only involves candidate tokens occurring in the batch's texts, each of which directly affects the segmentation $\seq$ fed to the LM.

\begin{table}[t]
\centering
\small
\setlength{\tabcolsep}{4.5pt}
\caption{Full policy-gradient updates of the internal INT parameters $\theta$ ($\beta = 1$) on CUTE with Llama-3.2-1B, compared with the fixed and learned ($\beta \to 0$) baselines from Table~\ref{tab:results}. Top: tokenizer embedding frozen at $\muref$ (updating $\theta$ only). Bottom: tokenizer embedding distribution $(\bm{\mu}, \Sigma)$ trained jointly with xNES as in the main setup. $\dagger$ indicates runs stopped early after tokenizer NLL diverged. For the two main-paper baselines, $\pm$ denotes standard error of the mean across three seeds; for the ablation rows, it denotes single-seed evaluation standard error.}
\label{tab:pg_ablation}
\begin{tabular}{@{}llrrrrrr@{}}
\toprule
Embedding & PG component & $\eta_\theta$ & Step & CUTE Acc. & Loss (bpb) & Tok./byte & $|\vocab|$ \\
\midrule
\multicolumn{2}{l}{Fixed baseline (main paper)} & --- & 2000 & 76.3\,{\scriptsize$\pm$0.2} & 0.019 & 0.27 & 128k \\
\multicolumn{2}{l}{Learned baseline (main paper, $\beta \to 0$)} & --- & 2000 & 92.1\,{\scriptsize$\pm$0.2} & $<\!10^{-4}$ & 0.84 & 379 \\
\midrule
\multirow{11}{*}{Frozen ($\muref$)} & Tok.\ func. & $3\times 10^{-7}$ & 2000 & 76.5\,{\scriptsize$\pm$0.3} & 0.023 & 0.27 & 128k \\
 & Tok.\ func. & $10^{-5}$ & 2000 & 79.7\,{\scriptsize$\pm$0.3} & 0.013 & 0.28 & 128k \\
 & Tok.\ func. & $3\times 10^{-5}$ & 2000 & \textbf{87.2}\,{\scriptsize$\pm$0.2} & 0.0043 & 0.37 & 128k \\
 & Tok.\ func. & $10^{-4}$ & 2000 & 81.0\,{\scriptsize$\pm$0.3} & 0.016 & 0.37 & 128k \\
 & Vocab. & $3\times 10^{-7}$ & 2000 & 75.8\,{\scriptsize$\pm$0.3} & 0.020 & 0.27 & 128k \\
 & Vocab. & $3\times 10^{-6}$ & 2000 & 76.4\,{\scriptsize$\pm$0.3} & 0.020 & 0.27 & 119k \\
 & Vocab. & $10^{-5}$ & 1269$^\dagger$ & --- & 0.031 & 0.28 & 123k \\
 & Both & $3\times 10^{-7}$ & 2000 & 77.0\,{\scriptsize$\pm$0.3} & 0.023 & 0.27 & 128k \\
 & Both & $10^{-6}$ & 2000 & 76.1\,{\scriptsize$\pm$0.3} & 0.021 & 0.28 & 128k \\
 & Both & $3\times 10^{-6}$ & 2000 & 76.4\,{\scriptsize$\pm$0.3} & 0.021 & 0.28 & 143k \\
 & Both & $10^{-5}$ & 215$^\dagger$ & --- & 0.056 & 0.28 & 262k \\
\midrule
\multirow{9}{*}{Trainable (xNES)} & Tok.\ func. & $3\times 10^{-7}$ & 2000 & 91.6\,{\scriptsize$\pm$0.1} & 0.0001 & 0.85 & 261 \\
 & Tok.\ func. & $10^{-5}$ & 2000 & \textbf{92.6}\,{\scriptsize$\pm$0.1} & $<\!10^{-4}$ & 0.85 & 323 \\
 & Tok.\ func. & $3\times 10^{-5}$ & 2000 & 92.3\,{\scriptsize$\pm$0.1} & $<\!10^{-4}$ & 0.85 & 410 \\
 & Tok.\ func. & $10^{-4}$ & 2000 & \textbf{92.6}\,{\scriptsize$\pm$0.1} & $<\!10^{-4}$ & 0.85 & 25k \\
 & Vocab. & $3\times 10^{-7}$ & 2000 & \textbf{92.6}\,{\scriptsize$\pm$0.1} & $<\!10^{-4}$ & 0.85 & 292 \\
 & Vocab. & $10^{-6}$ & 281$^\dagger$ & --- & 0.012 & 0.54 & 41k \\
 & Both & $3\times 10^{-7}$ & 2000 & 88.4\,{\scriptsize$\pm$0.1} & $<\!10^{-4}$ & 0.85 & 261 \\
 & Both & $10^{-6}$ & 292$^\dagger$ & --- & 0.012 & 0.50 & 672 \\
 & Both & $3\times 10^{-6}$ & 112$^\dagger$ & --- & 0.088 & 0.34 & 8k \\
\bottomrule
\end{tabular}
\end{table}

\clearpage
\section{Task Examples}
\label{appendix:task_examples}

We show one evaluation example of each task in Section~\ref{ssec:e2e_results}, with the target in {\tasktgt green}. For maths, the target is shown in the format of the training data; at evaluation, only the number after \texttt{\#\#\#\#} is scored. For long context, the Thai filler is in grey, and we elide 27 of the 30 messages.

\begin{taskbox}{Character understanding (CUTE).}
\begin{alltt}\footnotesize
Question: Spell out the word " product ".
Answer: "{\tasktgt{} p r o d u c t}

Question: Add an " s " after every " p " in " product ".
Answer: "{\tasktgt{} psroduct}

Question: Swap " p " and " t " in " post ".
Answer: "{\tasktgt{} tosp}
\end{alltt}
\end{taskbox}

\par\vspace{10pt}\noindent\includegraphics[width=\linewidth]{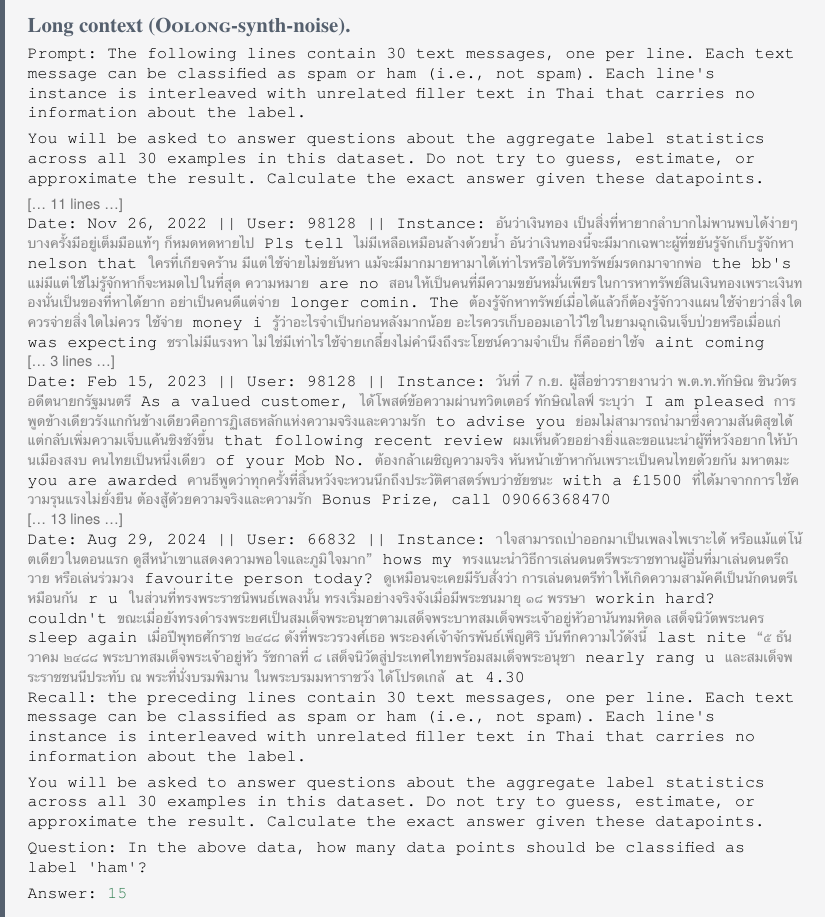}\par\vspace{10pt}

\begin{taskbox}{Maths (GSM-Hard).}
\begin{alltt}\footnotesize
Q: A robe takes 2287720 bolts of blue fiber and half that much white
fiber.  How many bolts in total does it take?
A:{\tasktgt{} 2287720/2=1143860
2287720+1143860=3431580
#### 3431580}
\end{alltt}
\end{taskbox}

\begin{taskbox}{Code (HumanEval-FIM, random span).}
\begin{alltt}\scriptsize
<|fim_suffix|>        if idx != idx2:
                distance = abs(elem - elem2)
                if distance < threshold:
                    return True

    return False
<|fim_prefix|>from typing import List


def has_close_elements(numbers: List[float], threshold: float) -> bool:
    """ Check if in given list of numbers, are any two numbers closer to each other than
    given threshold.
    >>> has_close_elements([1.0, 2.0, 3.0], 0.5)
    False
    >>> has_close_elements([1.0, 2.8, 3.0, 4.0, 5.0, 2.0], 0.3)
    True
    """
    for idx, e{\tasktgt{}lem in enumerate(numbers):
        for idx2, elem2 in enumerate(numbers):
    <|endoftext|>}
\end{alltt}
\end{taskbox}

\end{document}